\documentclass[english]{article}

\usepackage{geometry}
\usepackage[utf8]{inputenc}
\usepackage{amsfonts}
\usepackage{amsgen,amsmath,amstext,amsbsy,amsopn,amssymb}
\usepackage[dvips]{graphicx}
\usepackage{comment}
\usepackage{caption}
\usepackage{subcaption}

\usepackage[shortlabels]{enumitem}
\usepackage{natbib}
\usepackage{bibunits}
\defaultbibliographystyle{apalike}
\defaultbibliography{reference}
\usepackage{booktabs}
\usepackage{placeins}
\usepackage{amsthm}
\usepackage{hyperref}
\usepackage{blkarray}
\usepackage{algorithm}
\usepackage{algorithmic}
\usepackage{url}
\usepackage{longtable}
\usepackage{stmaryrd}
\usepackage{enumitem}
\usepackage{mwe}
\usepackage{lipsum}

\usepackage{hyperref}
\hypersetup{
    colorlinks=true,
    citecolor=blue,
    linkcolor=blue,
    filecolor=magenta,
    urlcolor=magenta, %
    pdftitle={Optimal Regret--Inference Tradeoffs in Bandits: A Geometric Characterization},
    pdfpagemode=FullScreen,
    }
\usepackage{fullpage}
\newtheorem{Definition}{Definition}
\newtheorem{Theorem}{Theorem}
\newtheorem{Assumption}{Assumption}

\newtheorem{Lemma}{Lemma}

\newtheorem{Corollary}{Corollary}

\newtheorem{Proposition}{Proposition}

\theoremstyle{remark}
\newtheorem{Remark}{Remark}

\usepackage{stmaryrd}
\SetSymbolFont{stmry}{bold}{U}{stmry}{m}{n}
\usepackage{bm}

\DeclareMathAlphabet\mathbfcal{OMS}{cmsy}{b}{n} %

\newcommand{\abs}[1]{\left| #1 \right|}

\usepackage[dvipsnames]{xcolor}

\newcommand{\argmin}{\mathop{\rm arg\min}}
\newcommand{\argmax}{\mathop{\rm arg\max}}

\newcommand{\TV}{ { \rm TV}}
\newcommand{\CI}{ { \rm CI}}
\newcommand{\KL}{{\rm KL}} %

\newcommand{\T}{{\rm T} }
\newcommand{\Len}{{\rm L}}
\newcommand{\supp}{{\rm supp}}

\makeatletter
\newcommand*{\rom}[1]{\expandafter\@slowromancap\romannumeral #1@}
\makeatother

\newcommand{\cA}{\mathcal{A}}

\newcommand{\cG}{\mathcal{G}}
\newcommand{\cI}{\mathcal{I}}

\newcommand{\cN}{\mathcal{N}}

\newcommand{\cX}{\mathcal{X}}

\newcommand{\cS}{\mathcal{S}}

\newcommand{\cP}{\mathcal{P}}

\newcommand{\cH}{\mathcal{H}}
\newcommand{\cR}{\mathcal{R}}
\newcommand{\cF}{\mathcal{F}}
\newcommand{\cE}{\mathcal{E}}

\def\bbB{\mathbb{B}}
\def\R{\mathbb{R}}

\def\bbQ{\mathbb{Q}}
\def\bbS{\mathbb{S}}
\newcommand{\bbP}{\mathbb{P}}

\newcommand{\ucb}{{\mathsf{ucb}}}

\newcommand{\Lmax}{ \mathrm{L}_{\max} }
\newcommand{\lin}{\mathsf{lin} }

\newcommand{\PP}{\mathbb{P}}
\newcommand{\E}{\mathbb{E}}

\newcommand{\idc}{\mathbb{I}} %

 \usepackage{tikz}
\usetikzlibrary{decorations.pathreplacing,calc,arrows.meta}

\allowdisplaybreaks

\title{Optimal Regret–Inference Tradeoffs in Bandits: \\ A Geometric Characterization}
\author{Wanteng Ma, T. Tony Cai, and Yuting Wei \\
~ \\
Department of Statistics and Data Science, University of Pennsylvania
}
\date{}
\begin{document}

\begingroup
\renewcommand{\thefootnote}{\fnsymbol{footnote}}
\maketitle
\endgroup
\setcounter{footnote}{0}
\renewcommand{\thefootnote}{\arabic{footnote}}

\begin{abstract}
In online decision-making problems, regret minimization and uncertainty quantification
place competing demands on the same policy: low regret favors
near-optimal actions, whereas short confidence intervals
require information along inferential directions that may incur large regret.
While this tension has been observed in several settings, a general characterization
has remained elusive.
This paper provides the first unified characterization of this
tradeoff under the general stochastic bandit framework.
We establish a geometric lower bound on the product of the square root of expected regret
and the expected length of confidence intervals with specified coverage.
For linear functionals of the reward function, this bound is determined by a
\emph{regret-priced separation coefficient}, which measures how
much the target can vary under local perturbations that are
difficult to distinguish given the policy's regret budget.
We instantiate this lower bound for two-armed
and $K$-armed bandits, fixed-action evaluation, and linear bandits,
and its extension to H\"older-smooth nonparametric bandits yields a
smoothness-dependent power of regret in the corresponding product
bound. In each setting, we construct procedures that attain these lower bounds
over explicit ranges of target interval lengths, up to constants and
confidence-level factors. Together, these results show how  the geometry of the action space,
the reward class, and the inferential target jointly determine the regret
required for valid uncertainty quantification.

\end{abstract}

\setcounter{tocdepth}{2}
\tableofcontents

\begin{sloppypar}
\begin{bibunit}

\section{Introduction}\label{sec:intro}

Sequential decision making and online uncertainty quantification are closely
intertwined in applications ranging from clinical trials and public policy evaluation
to online platforms and recommendation systems
\citep{villar2015multi,hadad2021confidence,zhan2021offpolicy,chen2021statistical}.
Stochastic bandits provide a canonical framework for such problems: at each round,
a policy selects an action based on past observations and receives a noisy reward, which informs subsequent decisions.
This framework spans a hierarchy of models of increasing richness, from classical
$K$-armed bandits with finitely many treatments
\citep{lai1985asymptotically,auer2002finite}, to linear bandits in which the
reward is a linear function over a continuous action set
\citep{dani2008stochastic,rusmevichientong2010linearly,abbasi2011improved},
to continuum-armed or nonparametric bandits in which the expected reward satisfies some
smoothness conditions \citep{kleinberg2008multi}. Across all these models, a
mature body of theory characterizes the best achievable \emph{regret}: the
cumulative loss in
expected reward relative to an oracle that always selects an optimal action
\citep{lattimore2020bandit}.

In practice, however, minimizing regret
is rarely the only objective. An experiment must also support reliable inference:
a clinical trial must estimate treatment effects and quantify their uncertainty, while
an online platform needs a confidence interval for the value of a
candidate policy \citep{villar2015multi,hadad2021confidence}.
A classical benchmark for this inferential objective is a randomized
controlled trial (RCT). Under standard regularity conditions, balanced
randomization between two treatments yields Wald-type confidence intervals
for the average treatment effect (ATE) with length
$O(\sigma/\sqrt{T})$ at a fixed confidence level
\citep{imbens2015causal,wainwright2019high}, where $\sigma$ denotes the
outcome noise scale and $T$ the sample size. Yet when the treatments have
a fixed, nonzero gap in expected reward, this allocation incurs regret
that grows linearly with $T$.

Statistical inference in bandit problems has received considerable
attention in recent years. Inference under UCB-type policies has been
studied by \citet{khamaru2024inference,han2024ucb,fan2025statistical},
while \citet{chen2021statistical} analyze $\epsilon$-greedy policies and
\citet{zhang2020inference} study inference in batched bandits. A parallel
line of work develops estimators and confidence statements from
adaptively collected data
\citep{deshpande2018accurate,hadad2021confidence,zhan2021offpolicy}.
Algorithms with optimal regret can yield
confidence intervals that are substantially wider than those obtained
under balanced randomization, as seen in analyses of UCB-type algorithms
\citep{khamaru2024inference,han2024ucb}. Conversely, analyses of
$\epsilon$-greedy policies show how additional exploration affects both
inferential precision and regret \citep{chen2021statistical,duan2024regret}.
Under a diverse-covariate condition, \citet{duan2024regret} also obtain
low regret and root-$T$ inference simultaneously.
These findings motivate a systematic characterization of the tradeoff:
how much regret must an algorithm incur to achieve a given level of
inferential precision?

\paragraph{A motivating example.} To fix ideas, consider the stylized two-armed Gaussian bandit with arm means
$\mu_1,\mu_2$, common noise variance $\sigma^2$, and gap $\Delta=\abs{\mu_1-\mu_2}$.
Suppose the inferential target is $\T_\xi(\mu)=\langle\xi,\mu\rangle$, for $\xi$ the loading vector.
Two classical paradigms occupy opposite endpoints of the regret--inference
spectrum: a UCB-type algorithm attains the instance-dependent optimal regret
$O(\sigma^2\log T/\Delta)$, but samples the suboptimal arm only
$O(\sigma^2\log T/\Delta^2)$ times, so UCB-based intervals for a
suboptimal-arm mean have length of order $\Delta/\sqrt{\log T}$
\citep{khamaru2024inference}; by contrast, an RCT allocates $T/2$ samples to each arm and
produces intervals of length $O(\sigma/\sqrt T)$, but incurs regret $\Delta T/2$.
Interestingly, for fixed $\Delta$ and a fixed confidence level, the product of the square root of regret and the expected confidence-interval length $\sqrt{\cR_\mu(\cA)}\cdot\Len_\mu(\CI_\alpha)$ (defined in Section~\ref{subsec:general-bandit-formulation})
is of
the same order $\sigma\sqrt\Delta$ at both endpoints. This agreement suggests a more general question:

\medskip
{\centering\emph{What is the optimal tradeoff between regret and confidence-interval length,
and what features of the model determine this tradeoff?}\par}
\medskip

This question has been partially explored. In an important step,
\citet{simchi2023multi} formulate the two-armed experiment as a multi-objective
problem and identify the Pareto frontier between regret and ATE estimation error
under a constant-gap condition; see also
\citet{qin2024optimizing} for joint regret minimization and best-arm identification,
\citet{duan2024regret} for high-dimensional contextual bandits, and
\citet{xie2026adaptive,zhang2025online} for structured experimental designs.
Our work aims to extend this line of inquiry in
two directions.
First, we study confidence intervals with coverage guarantees that
hold uniformly over the instance class. This requirement goes beyond
accurate point estimation: on the coverage event, the midpoint of a
confidence interval yields an estimator of the target quantity with error at most half its length,
whereas point accuracy alone does not provide a uniform coverage
guarantee. Second, we consider targets and models beyond the ATE in a two-armed
trial. These include weighted treatment contrasts and policy values
in $K$-armed bandits, linear functionals $\langle\xi,\theta\rangle$
in linear bandits, and pointwise evaluations $f(x_0)$ of a smooth
reward function in continuum-armed problems.
We seek a common characterization of how the sampling decisions determine both the
regret and the information available about the target.

Throughout, coverage is guaranteed for each fixed inferential target, uniformly
over the instance class of reward functions. When the loading is not specified before sampling, a
single policy must support a valid interval for every fixed loading.%

\subsection{Our main contributions}

Our main contributions are twofold.

\paragraph{A general lower bound.}
We first establish a general, instance-dependent lower
bound for the regret--inference product (Theorem~\ref{thm:geometric-local}),
which is determined by a single geometric quantity that depends on the action space,
the reward class, and the inferential target.
More specifically,  given a base reward function $f_0$
and a family $\cG$ of perturbations supported on suboptimal actions, we
introduce three quantities: (i) $M(\cG)$, the number of perturbations in $\cG$; (ii) the
\emph{separation} quantity $\Lambda(\cG)$, that is, the smallest change in the inferential target caused by
perturbations in $\cG$; and (iii) $\kappa_{f_0}(\cG)$, the cost in regret of collecting
information about these perturbations.
When the target is a linear functional of the reward function, for every nonanticipating policy $\cA$ whose regret at $f_0$
exceeds an explicit regret floor, and every valid $(1-\alpha)$-level interval,
the regret--inference tradeoff satisfies
\[
\begin{aligned}
\sqrt{\mathcal R_{f_0}(\mathcal A)}\,\Len_{f_0}(\mathrm{CI}_\alpha)
&~~\gtrsim~~ \sigma\!\hspace{0.4em}\hfill
\underbrace{\Lambda(\mathcal G)\sqrt{\frac{M(\mathcal G)}
{\kappa_{f_0}(\mathcal G)}}}_{\makebox[0pt][l]{~~~~~~~~~~~~~~{\scriptsize $=:\,\Omega_{f_0}(\mathcal G),\ \text{regret-priced separation coefficient}$}}}.
\end{aligned}
\]
The bound is a benchmark for policy design; by itself, it does not imply that
the coefficient is attainable for every action space and reward class.
Theorem~\ref{thm:minimax-master} removes the regret floor assumption: it uses a finite collection of base instances
such that every policy must incur the requisite regret at one or more of them.
Finally, Theorem~\ref{thm:np-scale-geometric-lb} extends the geometric
bound to perturbation families with a scale exponent, allowing us
to treat smooth nonparametric classes. The resulting bound concerns
$
\bigl[\cR_f(\cA)\bigr]^\rho\,
\Len_f(\CI_\alpha)
$,
where $\rho$ depends on the smoothness and dimension of the reward class.

\paragraph{Optimal tradeoffs in specific models.}
We then apply this lower bound technique to several commonly studied bandit models,
which yields problem-dependent tradeoffs, and we construct policies and
confidence intervals that attain them. The lower bounds are minimax: they
constrain the worst-case product of (a power of) regret and expected interval
length at the same instance, so a uniform bound on the length also bounds the
worst-case regret from below. Our
procedures explore just enough to reach a prescribed interval length $\Lmax$ and then
minimize regret; at a fixed confidence level they attain the lower bounds up to
constants over explicit ranges of $\Lmax$.
Table~\ref{tab:summary-tradeoffs} summarizes the optimal rates. Specifically, in
two-armed bandits and fixed-action evaluation, the rate is
$\sigma\sqrt\Delta$, where $\Delta$ is the relevant reward gap. In $K$-armed
bandits, the rate is $\sigma\sum_{k=1}^{K-1}|\xi|_{(k+1)}\sqrt{\Delta_k}$ when
the loading $\xi$ is known to the policy, where
$\Delta_1\le\cdots\le\Delta_{K-1}$ are the ordered gaps and
$|\xi|_{(1)}\le\cdots\le|\xi|_{(K)}$ are the ordered absolute entries of
$\xi$; it is $\sigma\sqrt{\sum_{k=1}^{K-1}\Delta_k}$ when the interval must be
valid for every unit loading (uniformly valid inference). In linear bandits
on the unit ball, the rate $\sigma\sqrt d$ is determined by the dimension: since the ball is curved near the optimal
action, each of the $d-1$ directions orthogonal to it can be explored at a
comparable regret cost. Finally, in H\"older smooth bandits with smoothness $\beta\in(0,1]$ on $[0,1]^d$, both the
height and the number of admissible perturbations depend on their scale. A
scale-dependent version of the lower bound shows that the regret then enters
through the power $\beta/(2\beta+d)$ rather than $1/2$, and the optimal
tradeoff is
$\cR^{\frac{\beta}{2\beta+d}}\cdot\Len\asymp\sigma^{\frac{2\beta}{2\beta+d}}$.

\begin{table}[h!]
	\centering
	\renewcommand{\arraystretch}{1.35}
	\setlength{\tabcolsep}{3.5pt}
	\small
	\begin{tabular}{
			@{}
			p{0.17\textwidth}
			p{0.18\textwidth}
			p{0.45\textwidth}
			p{0.15\textwidth}
			@{}
		}
		\toprule
		\textbf{Setting}
		& \textbf{Inference Target}
		& \textbf{Optimal Tradeoff}
		& \textbf{Results} \\
		\midrule
		Two-armed
		& $\langle\xi,\mu\rangle$, fixed $\xi$
		&  $	\inf_{\cA, \CI_{\alpha}} \sup_{f\in\cF} \sqrt{\cR}\cdot\Len(\CI) \asymp \sigma\sqrt{\Delta}$
		& Theorems~\ref{thm:tab-inst-dep-lb}, \ref{thm:two-arm-balanced-ub} \\
		Fixed-action
		& $f(x_0)$, fixed $x_0$
		& $	\inf_{\cA, \CI_{\alpha}} \sup_{f\in\cF} \sqrt{\cR}\cdot\Len(\CI) \asymp  \sigma\sqrt{\Delta}$
		& Theorems~\ref{thm:fix-action-lb}, \ref{thm:action-eva-ub} \\
		$K$-armed
		& $\langle\xi,\mu\rangle$, fixed $\xi$
		& $	\inf_{\cA, \CI_{\alpha}} \sup_{f\in\cF} \sqrt{\cR}\cdot\Len(\CI) \asymp  \sigma\sum_k|\xi|_{(k+1)}\sqrt{\Delta_k}$
		& Theorems~\ref{thm:mab-inst-dep-lb-a}, \ref{thm:adaptive-ci-stopping-arm-floor} \\
		$K$-armed
		& $\langle\xi,\mu\rangle$, $\xi\in\bbS^{K-1}$
		& $	\inf_{\cA, \CI_{\alpha}} \sup_{f\in\cF, \xi \in \Xi} \sqrt{\cR}\cdot\Len(\CI) \asymp  \sigma\sqrt{\sum_k\Delta_k}$
		& Theorems~\ref{thm:mab-uniform-dir-lb}, \ref{thm:any-direction-upper-mab} \\
		Linear
		& $\langle\xi,\theta\rangle$, $\xi\in\bbS^{d-1}$
		& $	\inf_{\cA, \CI_{\alpha}} \sup_{f\in\cF, \xi \in \Xi} \sqrt{\cR}\cdot\Len(\CI)\asymp \sigma\sqrt d$
		& Theorems~\ref{thm:linear-uniform-direction-lb}, \ref{thm:linear-balanced-upper} \\
		\midrule
		H\"older smooth
		& $f(x_0)$, $x_0\in[0,1]^d$
		& $	\inf_{\cA, \CI_{\alpha}} \sup_{f\in\cF, \xi \in \Xi} \cR^{\frac{\beta}{2\beta+d}}
		\cdot
		\Len(\CI)\asymp
		\sigma^{\frac{2\beta}{2\beta+d}} $
		& Theorems~\ref{thm:holder-scale-optimized-lb}, \ref{thm:holder-balanced-upper} \\

		\bottomrule
	\end{tabular}
	\caption{Optimal regret--inference tradeoffs established in this paper.
		Each rate is the minimax value of the regret--inference tradeoff over the corresponding instance
		class. Here $\sqrt{\cR}\cdot\Len(\CI)$ abbreviates $\sqrt{\cR_f(\cA)}\cdot\Len_f(\CI_{\alpha})$, defined in Section~\ref{subsec:general-bandit-formulation}.}
	\label{tab:summary-tradeoffs}
\end{table}

\subsection{Other related art}

\paragraph{Inference from adaptively collected data.}
A substantial literature studies inference after treatment assignments have
been determined by past outcomes. Adaptive allocation can induce bias and
nonstandard limiting distributions for arm-specific sample means, so
confidence intervals justified under a fixed design need not retain their
nominal coverage; \citet{bibaut2025demystifying} review these issues and the
available corrections. For the average treatment effect,
\citet{cook2024semiparametric} obtain efficient inference under sequential
assignment, while \citet{cho2025simulation} construct intervals by
approximating the sampling distribution generated by a bandit policy.
Another line analyzes particular allocation rules: optimistic Thompson
sampling admits asymptotically valid Wald intervals when its pull counts
stabilize \citep{yan2026optimism}, and the bias of sample means under index
policies depends on their exploration rate \citep{wang2026bias}. These works
establish inferential guarantees for a specified design or class of policies.
Our concern is the complementary design question of how to collect data so
that a prescribed interval length is attained at minimal regret.

\paragraph{Regret and uncertainty quantification tradeoffs.}
For two treatment arms with a fixed gap, \citet{simchi2023multi} already
establish the inverse-square-root tradeoff between regret and the error of a
point estimator of the treatment effect, so this law is not new in that
example. Our two-armed result concerns a different criterion, uniform coverage
with a bound on the worst-case expected interval length, and also identifies
the regret that remains when the length constraint is loose; the geometric
argument further applies to other targets and to action spaces that need not
be finite.
Work on joint decision and inferential objectives has expanded beyond the
two-armed treatment-effect setting discussed above. In linear bandits with
safety constraints, \citet{shao2026safety} derive a Pareto frontier involving
regret, parameter inference, and safety risk. \citet{wang2025network}
study the tradeoff between regret and inferential accuracy under network
interference, where one unit's treatment affects other units' outcomes.
For continuous-action contextual bandits, \citet{kim2026continuous} develop
inference for the value of a fixed policy and an estimation lower bound
indexed by regret. \citet{sahu2026current} consider a nonstationary model in
which simultaneous intervals for current treatment effects impose a cost in
dynamic regret. For the stability of the allocation itself, the product of
the worst-case regret and the largest standard deviation of a pull count
is at least of order $T^{3/2}$ \citep{chen2026bandit,wang2026toward},
so a policy with minimax-optimal regret has pull counts whose standard
deviation is of order $T$ in the worst case; see also
\citet{praharaj2025instability}. The estimands and validity requirements
in these settings are different: they include parameter estimation, policy-value
estimation, inference at multiple times, and the variability of the
allocation. We study fixed-horizon intervals for linear
functionals of a stationary reward function, requiring coverage over the
instance class and evaluating regret and expected interval length at the
same instance.

\paragraph{Minimax confidence interval theories.}
The geometric approach to statistical estimation uses a modulus of
continuity to measure the largest change in a target between parameter
values that are difficult to distinguish from the observations
\citep{donoho1991geometrizing,donoho1994statistical}. For confidence
intervals for linear functionals, the between-class modulus characterizes
both the smallest possible expected length and the scope for adaptation
while maintaining coverage over a larger class \citep{cai2004adaptation}.
Related minimax results describe the limits of
honest confidence intervals in high-dimensional linear regression
\citep{cai2017confidence} and uncertainty about the minimum and minimizer
of a convex function \citep{cai2024estimation}. In these problems the
observation design is fixed independently of the procedure. In a bandit,
the policy determines which differences between reward functions are
observed: the divergence between two induced data laws depends on the
actions selected, and sampling an informative action may incur regret.
The geometric comparison must therefore account for the regret cost of
making the alternatives distinguishable.

\subsection{Organization and notation}

The remainder of the paper is organized as follows.
Section~\ref{sec:geometry} introduces the general stochastic bandit
formulation, the geometry of perturbation families, and the local and minimax lower
bounds for regret--inference tradeoffs. Section~\ref{sec:two-arm} develops
the two-armed Gaussian bandit as the simplest example and proves the sharp
frontier. Section~\ref{sec:fixed-action-eval} extends the same singleton
geometry to fixed-action evaluation. Section~\ref{sec:mab} studies
$K$-armed bandits, for both fixed-direction and uniformly valid inference.  Section~\ref{sec:linear-bandits-sparsity}
establishes the corresponding tradeoff for linear bandits over the Euclidean
ball.
Section~\ref{sec:nonparametric-bandits} treats nonparametric H\"older
bandits, where a scale-optimized version of the geometric lower bound gives
the exponent $\beta/(2\beta+d)$. Section~\ref{sec:discuss} concludes with a
discussion of open problems.
Appendix~\ref{sec:simulation} reports a finite-sample comparison of the
$K$-armed designs.

For a positive integer $n$, let $[n]=\{1,\ldots,n\}$. For $a,b\in\R$, write
$a\vee b=\max\{a,b\}$, $a\wedge b=\min\{a,b\}$, and $x_+=\max\{x,0\}$. We use $\langle\cdot,
\cdot\rangle$ and $\|\cdot\|_2$ for the Euclidean inner product and norm, $\|\cdot\|_p$ for the $\ell_p$ norm,
$e_j$ for the $j$-th standard basis vector, and $\bbS^{d-1}$ and $\bbB_2^d$
for the unit sphere and the closed unit ball in $\R^d$. For a vector $\xi$, $|\xi|_{(1)}\le |\xi|_{(2)}\le\cdots $
denote the absolute entries of $\xi$ arranged in nondecreasing order. For
positive sequences $a$ and $b$, we write $a\lesssim b$ (equivalently
$a=O(b)$) if $a\le Cb$ for a universal constant $C>0$, $a\gtrsim b$ if
$b\lesssim a$, and $a\asymp b$ if both hold; subscripted versions such as
$\lesssim_s$ indicate that the constant may depend on the subscripted
quantities. When the confidence level $1-\alpha$ is fixed, the constants in
$\lesssim$, $\gtrsim$, and $\asymp$ may also depend on $\alpha$. We write
$\mathrm{sgn}(x)=1$ for $x\ge0$ and $\mathrm{sgn}(x)=-1$ for $x<0$, and $\idc\{E\}$ for the indicator of an event $E$. We denote by $\KL(\bbP,\bbQ)$ and $\TV(\bbP,\bbQ)$ the
Kullback--Leibler divergence and total-variation distance between probability
measures $\bbP$ and $\bbQ$, and by $z_{1-\alpha/2}$ the $(1-\alpha/2)$
quantile of the standard Gaussian distribution. For a confidence interval
$\CI=[a,b]$, we write $\Len(\CI)=b-a$ for its length; since the interval
produced by a policy--procedure pair is random, we write
$\Len_f(\CI_\alpha)=\E_{f,\cA}\big[\Len(\CI_\alpha)\big]$ for its expected
length under the instance $f$ and policy $\cA$, suppressing the dependence
on $\cA$ when it is clear from context. Expectations under
instance $f$ and policy $\cA$ are denoted $\E_{f,\cA}$, and $\cP_{f,\cA}$
denotes the law of the trajectory they generate, defined in
\eqref{eq:general-bandit-model} below; in
parametric sections we index by the parameter, e.g., $\E_{\mu,\cA}$ or $\E_{\theta,\cA}$.

\section{Lower Bounds via the Geometry of Perturbation Families}\label{sec:geometry}

In this section, we introduce a general stochastic bandit formulation, define
geometric quantities that price information about the target in units of
regret, and establish the two lower bounds
(Theorems~\ref{thm:geometric-local} and~\ref{thm:minimax-master}) on which all
subsequent results rest.

\subsection{Stochastic bandit problems and regret--inference tradeoff}
\label{subsec:general-bandit-formulation}

We begin with a stochastic bandit formulation that accommodates the finite-armed, linear, and nonparametric models studied in this paper. Let $\cX$ be the action space and let $\cF$ be a class of reward functions $f:\cX\to\R$. At each round $t=1,\ldots,T$, a nonanticipating policy $\cA=(\cA_t)_{t\le T}$ selects an action according to
$X_t\sim\cA_t(\cdot\mid\cH_{t-1})$, where
$\cH_{t-1}=\sigma(X_1,Y_1,\ldots,X_{t-1},Y_{t-1})$ is the sigma-field generated by the observations before round $t$. Each $\cA_t$ is a probability kernel on $\cX$ that does not depend on the unknown reward function $f$. This formulation allows randomized policies; deterministic policies correspond to point-mass kernels. After selecting $X_t$, the decision maker observes
\begin{equation}
	Y_t=f(X_t)+\varepsilon_t,
	\qquad
	\varepsilon_t\stackrel{\mathrm{i.i.d.}}{\sim}\cN(0,\sigma^2).
	\label{eq:general-bandit-model}
\end{equation}
Throughout the paper, we assume that the noise scale $\sigma$ is known and satisfies $\sigma\lesssim 1$; at each round, $\varepsilon_t$ is independent of the past observations and of the randomization used to choose $X_t$.
Further define the optimal reward and the instantaneous regret of action $x$ under
$f$ as
\begin{align}
	f^\star=\sup_{x\in\cX}f(x) \qquad \text{and} \qquad r_f(x)=f^\star-f(x).
\end{align}

\paragraph{Regret minimization.}
The classical objective is to choose a policy $\cA$ that maximizes the total expected reward over a prescribed horizon $T$. Equivalently, one seeks to minimize the cumulative expected regret $\cR_f(\cA)=\E_{f,\cA}\big[\sum_{t=1}^T r_f(X_t)\big]$, where the expectation accounts for both the observation noise and any randomization in the policy.

\paragraph{Inference on linear functionals.}
Our second objective is to infer a linear functional of the unknown reward function from the same trajectory. Let $\Xi$ be a class of admissible loadings. For each $\xi\in\Xi$, the target is $\T_\xi(f)=\mathcal{L}_\xi(f)$, where $\mathcal{L}_\xi$ is a linear map on a vector space $\mathcal{V}$ of measurable functions on $\cX$ that contains $\cF$.
This formulation encompasses a broad range of inferential targets; for example,
\begin{itemize}
	\item pointwise evaluation at an action $x_0 \in \mathcal{X}$ corresponds to the point-mass loading $\xi=\delta_{x_0}$, with $\T_{\xi}(f)=f(x_0)$;
	\item in the $K$-armed bandit, where $\cX=\{e_1,\ldots,e_K\}$ and $f(e_i)=\mu_i$, one can take
	$\T_\xi(f)=\sum_{i=1}^K\xi_i\mu_i$;
	\item in a linear bandit setting, let $f_\theta(x)=\langle x,\theta\rangle$ and  $\T_\xi(f_\theta)=\langle\xi,\theta\rangle$.
\end{itemize}
We use the shorthand $\T_\xi(f)=\langle\xi,f\rangle$, with the pairing interpreted according to the model; in a linear bandit, it refers to the pairing with the parameter $\theta$.
Thus, a common notation covers arm means, treatment contrasts, pointwise evaluation, and linear functionals of a bandit parameter.

Fix a confidence level $1-\alpha$, with $\alpha\in(0,\tfrac12)$ in the results below. A confidence interval procedure $\CI_\alpha(\cA,\T_\xi)$, constructed from the observed trajectory, is valid at level $1-\alpha$ if, for every $f\in\cF$ and $\xi\in\Xi$,
\begin{equation}
\PP_{f,\cA}
	\Big(
	\T_\xi(f)\in \CI_\alpha(\cA,\T_\xi)
	\Big)
	\ge
	1-\alpha .
	\label{eq:general-ci-validity}
\end{equation}
This requirement gives coverage for each admissible loading; it does not require simultaneous coverage over all loadings. We measure the precision of the procedure by its expected interval length $\Len_f(\CI_\alpha(\cA,\T_\xi))=\E_{f,\cA}[\Len(\CI_\alpha(\cA,\T_\xi))]$.

\paragraph{Regret--inference tradeoff.}
Our goal is to characterize the smallest achievable product of the square root of regret and expected interval length, measured in the worst case over instances and loadings:
\begin{equation}
	\inf_{\cA, \CI_{\alpha}} \sup_{f\in\cF, \xi \in \Xi}	\sqrt{\cR_f(\cA)}
	\cdot
	\Len_f\big(\CI_\alpha(\cA,\T_\xi)\big).
	\label{eq:regret-inference-product}
\end{equation}
The infimum is over nonanticipating policies and confidence interval procedures satisfying \eqref{eq:general-ci-validity}. The criterion captures a basic tension: low regret requires concentrating on actions with high rewards, whereas precise inference may require sampling actions that reveal more about $\T_\xi(f)$. When these informative actions are suboptimal, improving precision comes at a regret cost.

To study this tradeoff across different bandit models, we develop a geometric framework based on perturbations of the reward function. The next subsection introduces the quantities that connect these perturbations to regret and the inferential target, providing the basis for our lower bounds on \eqref{eq:regret-inference-product}.

\subsection{Geometry of perturbation families}

Fix a base instance $f_0\in\cF$. We study its perturbed instances of the form $f_0+\phi g$, where $g:\cX\to\R$ specifies a perturbation direction and $\phi>0$ its amplitude. The construction must serve two purposes: change the inferential target and remain difficult to detect under a policy with small regret.
In parameterized models, we identify a parameter perturbation with the reward perturbation it induces. For example, in a linear bandit with $f_\theta(x)=\langle x,\theta\rangle$, a direction $v\in\R^d$ induces $g_v(x)=\langle x,v\rangle$. All definitions below apply to this induced reward function.

Two quantities describe the statistical effect of a perturbation. The first is the \emph{design energy}, which measures how much the observations reveal about the direction $g$. For a nonanticipating policy $\cA$, define $\cI_\cA(g)=\E_{f_0,\cA}\big[\sum_{t=1}^Tg(X_t)^2\big]$.
Whenever $f_0+\phi g\in\cF$, the chain rule for KL divergence and the Gaussian observation model give the exact identity
\begin{equation}
	\KL\big(
	\cP_{f_0,\cA},\,
	\cP_{f_0+\phi g,\cA}
	\big)
	=
	\frac{\phi^2}{2\sigma^2}\,
	\cI_\cA(g).
	\label{eq:kl-design-energy-general}
\end{equation}
The second quantity is the change in the inference target, which by linearity is exactly $\T_\xi(f_0+\phi g)-\T_\xi(f_0)=\phi\,\T_\xi(g)$.

Together, these identities isolate the two ingredients of a confidence interval lower bound: a small KL divergence and a large target separation \citep[see, for example,][]{cai2004adaptation,cai2017confidence}. The remaining task is to relate design energy to regret. If $g$ vanishes at optimal actions, then learning about $g$ requires sampling suboptimal actions. To obtain a quantitative bound, we control the squared perturbations by the regret at each action. The following definition imposes this control on an entire family of directions.

\begin{Definition}[Regret-incurring family and price]
	\label{def:family-price}
	Let $f_0\in\cF$. A finite family $\cG=\{g_1,\dots,g_{M(\cG)}\}\subset\mathcal{V}$
	of perturbations, of cardinality $M(\cG)$, is \emph{regret-incurring at
	$f_0$} with \emph{admissibility constant} $c_\cG>0$ and \emph{price}
	$\kappa_{f_0}(\cG)$ if Conditions~\ref{cond:admissibility}
	and~\ref{cond:optimal-preservation} hold for every $m\in\{1,\dots,M(\cG)\}$,
	and Condition~\ref{cond:finite-price} holds:
	\begin{enumerate}[
		label=(\theDefinition.\arabic*),
		ref=\theDefinition.\arabic*,
		leftmargin=3.2em
		]
		\item \label{cond:admissibility}
		\emph{Admissibility:} $f_0+\phi g_m\in\cF$ for every $\phi\in(0,c_\cG]$.

		\item \label{cond:optimal-preservation}
		\emph{Vanishing at the optimum:}
		$g_m(x)=0$ for every $x\in\argmax_{\cX} f_0$.

		\item \label{cond:finite-price}
		\emph{Finite price:}
		\begin{equation}
			\kappa_{f_0}(\cG)
			=
			\sup_{x:\,r_{f_0}(x)>0}
			\frac{1}{r_{f_0}(x)}
			\sum_{m=1}^{M(\cG)}g_m(x)^2
			<\infty .
			\label{eq:price-def}
		\end{equation}
	\end{enumerate}
\end{Definition}

We make several remarks. First, since each perturbation vanishes at optimal actions, the price in \eqref{eq:price-def} gives the pointwise bound
\begin{equation}
	\sum_{m=1}^{M(\cG)}g_m(x)^2
	\le
	\kappa_{f_0}(\cG)\,r_{f_0}(x),
	\qquad
	\text{for all }x\in\cX .
	\label{eq:pointwise-budget}
\end{equation}
Thus, $\kappa_{f_0}(\cG)$ bounds the ratio of the total squared perturbation to the reward gap, uniformly over suboptimal actions. It depends on the base instance $f_0$, the action space $\cX$, and the chosen family $\cG$, but is independent of the sampling policy. We use only families with positive price, since an all-zero family gives no separation.  Second, Condition~\ref{cond:admissibility} requires the whole segment $\{f_0+\phi g_m:0<\phi\le c_\cG\}$ to lie in $\cF$, because  the amplitude $\phi$ is chosen according to the regret of the policy. %

Condition~\ref{cond:optimal-preservation} leaves the rewards at the original optimal actions unchanged. At every optimal action, both sides of \eqref{eq:pointwise-budget} are zero. Other actions may nevertheless become optimal after perturbation. Allowing this change is essential for the linear-bandit construction in Section~\ref{sec:linear-bandits-sparsity}, where the least favorable perturbations move the optimal action.

In addition, the pointwise bound yields an information constraint for every nonanticipating policy.
To see this, note that summing \eqref{eq:pointwise-budget} along the trajectory and taking expectations gives the \emph{energy budget}
\begin{equation}
	\sum_{m=1}^{M(\cG)}\cI_{\cA}(g_m)
	=
	\E_{f_0,\cA}\sum_{t=1}^T\sum_{m=1}^{M(\cG)} g_m(X_t)^2
	\le
	\kappa_{f_0}(\cG)\,
	\E_{f_0,\cA}\sum_{t=1}^T r_{f_0}(X_t)
	=
	\kappa_{f_0}(\cG)\,\cR_{f_0}(\cA).
	\label{eq:energy-budget}
\end{equation}
Consequently, the policy cannot accumulate large design energy in every direction. If $m^\star\in\argmin_{1\le m\le M(\cG)}\cI_\cA(g_m)$, averaging gives
\begin{equation}
	\cI_{\cA}(g_{m^\star})
	\le
	\frac{\kappa_{f_0}(\cG)}{M(\cG)}\,\cR_{f_0}(\cA).
	\label{eq:starved}
\end{equation}
Combining \eqref{eq:starved} with \eqref{eq:kl-design-energy-general} shows that $f_0$ and $f_0+\phi g_{m^\star}$ are difficult to distinguish when $\phi$ is chosen small enough to keep the KL divergence bounded and the perturbation admissible.

The least explored direction depends on the policy. We therefore need a target separation that is guaranteed for every member of the family, as formalized next.

\begin{Definition}[Functional separation of a family]
	\label{def:sep}
	Let $\Xi$ denote the admissible set of loadings. The \emph{separation} induced by a
	regret-incurring family $\cG=\{g_m\}_{m=1}^M$ at $f_0$ is
	\[
	\Lambda(\cG)
	=
	\min_{1\le m\le M}\ \sup_{\xi\in\Xi}\,\big|\T_\xi(g_m)\big| .
	\]
\end{Definition}

Here, the minimum over $m$ ensures that the separation bound applies to whichever direction is least explored. The supremum over $\xi$ allows the loading to be chosen for that direction, consistently with the worst-case criterion in \eqref{eq:regret-inference-product}.
We now combine the separation, the price, and the family size into a single regret-priced separation coefficient, which will serve as the main tool to characterize the regret--inference tradeoffs.

\begin{Definition}[Regret-priced separation coefficient]
	\label{def:rp-coeff}
	For a regret-incurring family $\cG$ at $f_0$, the \emph{regret-priced
		separation coefficient} is
	\begin{equation}
		\Omega_{f_0}(\cG)
		=
		\Lambda(\cG)
		\sqrt{\frac{M(\cG)}{\kappa_{f_0}(\cG)}} .
		\label{eq:rp-coeff}
	\end{equation}
\end{Definition}

As we show next, this coefficient combines the cost of information, measured in regret, with the resulting change in the target.
The factor $\Lambda(\cG)$ measures the target change guaranteed along any direction in the family. The factor $\sqrt{M(\cG)/\kappa_{f_0}(\cG)}$ comes from the averaging bound \eqref{eq:starved}: with regret $\cR_{f_0}(\cA)$, at least one direction receives energy no greater than $\kappa_{f_0}(\cG)\cR_{f_0}(\cA)/M(\cG)$. A larger ratio $M(\cG)/\kappa_{f_0}(\cG)$ therefore permits a larger perturbation amplitude at a fixed KL divergence, provided that the amplitude remains admissible. Multiplying by the separation gives the resulting change in the target.

\subsection{The minimax lower bound for regret--inference tradeoff}

Recall that our goal is to lower bound the product of the root regret and the
expected interval length, with both factors evaluated at the same instance. We
are now ready to state our main lower bound, which characterizes this product
in terms of the perturbation geometry at $f_0$.

\begin{Theorem}[Local geometric lower bound]
	\label{thm:geometric-local}
	Let $f_0\in\cF$, and let
	$\cG=\{g_m\}_{m=1}^{M(\cG)}$ be a regret-incurring family at $f_0$ with
	price $\kappa_{f_0}(\cG)$, admissibility constant $c_\cG$, and separation
	$\Lambda(\cG)$. Let $\alpha\in(0,\tfrac12)$, and consider any
	nonanticipating policy $\cA$ satisfying
	\begin{equation}
		\cR_{f_0}(\cA)
		\ge
		\frac{(1-2\alpha)^2\sigma^2}{c_\cG^2}
		\frac{M(\cG)}{\kappa_{f_0}(\cG)}.
		\label{eq:regret-floor}
	\end{equation}
	Write
	$\Omega_{f_0}(\cG)
	:=\Lambda(\cG)
	\sqrt{M(\cG)/\kappa_{f_0}(\cG)}$.
	Then, for every valid $(1-\alpha)$-level confidence interval procedure,
	\begin{equation}
		\sup_{\xi\in\Xi}\,
		\sqrt{\cR_{f_0}(\cA)}\,
		\Len_{f_0}\big(\CI_\alpha(\cA,\T_{\xi})\big)
		\ge
		\frac{(1-2\alpha)^2}{2}\,
		\sigma\,\Omega_{f_0}(\cG).
		\label{eq:master-family}
	\end{equation}
\end{Theorem}

Theorem~\ref{thm:geometric-local} shows that, whenever
\eqref{eq:regret-floor} holds, the product of root regret and expected
interval length is bounded below by a multiple of
$\sigma\Omega_{f_0}(\cG)$. Both quantities are evaluated at the same
instance $f_0$, and the coefficient depends only on the perturbation family
and the inferential target. In particular, a larger coefficient imposes a
stronger limitation on simultaneous regret control and inference.

To explain the main idea, we first recall the following two-point inequality
for confidence intervals; see Lemma~1 of \citet{cai2017confidence}.

\begin{Lemma}[Two-point confidence-interval inequality]
	\label{lem:two-point-ci}
	Let $f,f'\in\cF$, let $\cA$ be a nonanticipating policy, and suppose
	$\CI_\alpha(\cA,\T)$ is a valid $(1-\alpha)$-level confidence interval
	for the target $\T$ at both $f$ and $f'$. Then
	\begin{equation}
		\Len_{f}\big(\CI_\alpha(\cA,\T)\big)
		\;\ge\;
		\big|\T(f)-\T(f')\big|\,
		\Big(1-2\alpha-\TV\big(\cP_{f,\cA},\cP_{f',\cA}\big)\Big)_{+}.
		\label{eq:CI-lb-1}
	\end{equation}
\end{Lemma}

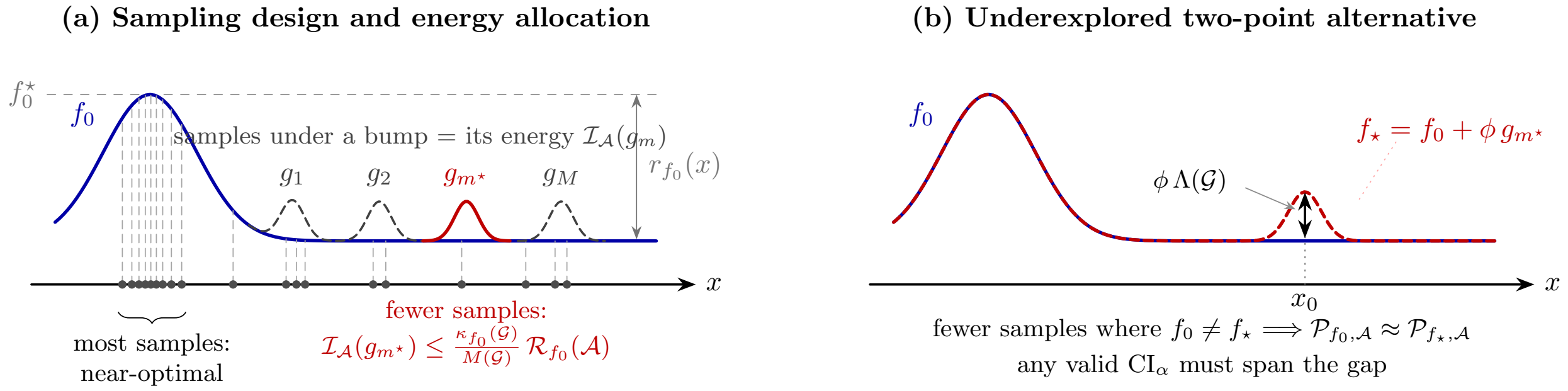
\begin{figure}[t]
	\centering
	\resizebox{\textwidth}{!}{%
		\begin{tikzpicture}[
			>=Stealth, line cap=round, line join=round, font=\normalsize,
			f0curve/.style={blue!65!black, very thick},
			bump/.style={black!75, thick, densely dashed},
			redbump/.style={red!75!black, very thick},
			sample/.style={black!70},
			]

			\begin{scope}[shift={(0,0)}]
				\node[font=\bfseries] at (3.8,3.35) {(a) Sampling design and energy allocation};

				\draw[->, thick] (-0.3,0) -- (8.1,0) node[right] {$x$};

				\draw[dashed, black!45] (-0.1,2.40) -- (7.7,2.40);
				\node[black!55, left] at (-0.1,2.40) {$f_0^\star$};
				\draw[<->, black!55] (7.35,0.57) -- (7.35,2.40);
				\node[black!55, right] at (7.38,1.5) {$r_{f_0}(x)$};

				\draw[f0curve] plot[domain=0:7.6,samples=140]
				({\x},{0.55+1.85*exp(-((\x-1.2)^2)/0.7)});
				\node[blue!65!black] at (0.35,2.15) {$f_0$};

				\foreach \xs in {0.85,0.97,1.06,1.14,1.21,1.28,1.36,1.47,1.60}{
					\draw[black!35, thin, densely dashed] (\xs,0) -- (\xs,{0.55+1.85*exp(-((\xs-1.2)^2)/0.7)});
					\fill[sample] (\xs,0) circle (1.5pt);
				}
				\foreach \xs in {2.25,2.92,3.05,3.16,4.02,4.18,5.95,6.32,6.47}{
					\draw[black!35, thin, densely dashed] (\xs,0) -- (\xs,{0.55+1.85*exp(-((\xs-1.2)^2)/0.7)});
					\fill[sample] (\xs,0) circle (1.5pt);
				}

				\foreach \c/\lab in {3.0/{g_1},4.1/{g_2},6.4/{g_M}}{
					\draw[bump] plot[domain=\c-0.55:\c+0.55,samples=40]
					({\x},{0.55+1.85*exp(-((\x-1.2)^2)/0.7)+0.50*exp(-((\x-\c)^2)/0.045)});
					\node[black!75, above] at (\c,1.12) {$\lab$};
				}

				\draw[black!35, thin, densely dashed] (5.14,0) -- (5.14,{0.55+1.85*exp(-((5.14-1.2)^2)/0.7)});
				\fill[sample] (5.14,0) circle (1.5pt);

				\draw[redbump] plot[domain=4.65:5.75,samples=40]
				({\x},{0.55+1.85*exp(-((\x-1.2)^2)/0.7)+0.50*exp(-((\x-5.2)^2)/0.045)});
				\node[red!75!black, above] at (5.2,1.12) {$g_{m^\star}$};

				\node[black!75, font=\small] at (4.62,1.86)
				{samples under a bump $=$ its energy $\cI_\cA(g_m)$};
				\draw[decorate, decoration={brace, mirror, amplitude=4pt, raise=10pt}]
				(0.80,0) -- (1.65,0)
				node[midway, below=14pt, font=\small, align=center]
				{most samples:\\near-optimal};
				\node[red!75!black, font=\small, align=center] at (5.2,-0.62)
				{fewer samples:\\$\cI_\cA(g_{m^\star})\le\frac{\kappa_{f_0}(\cG)}{M(\cG)}\,\cR_{f_0}(\cA)$};
			\end{scope}

			\begin{scope}[shift={(10.6,0)}]
				\node[font=\bfseries] at (3.8,3.35) {(b) Underexplored two-point alternative};

				\draw[->, thick] (-0.3,0) -- (8.1,0) node[right] {$x$};

				\draw[f0curve] plot[domain=0:7.6,samples=140]
				({\x},{0.55+1.85*exp(-((\x-1.2)^2)/0.7)});
				\node[blue!65!black] at (0.35,2.15) {$f_0$};

				\draw[red!75!black, very thick, densely dashed]
				plot[domain=0:7.6,samples=200]
				({\x},{0.55+1.85*exp(-((\x-1.2)^2)/0.7)+0.62*exp(-((\x-5.2)^2)/0.085)});
				\node[red!75!black] at (7.05,1.95) {$f_\star=f_0+\phi\,g_{m^\star}$};
				\draw[red!35, dotted] (6.35,1.80) -- (5.85,1.02);

				\draw[dotted, black!60] (5.2,0) -- (5.2,1.17);
				\node[below] at (5.2,0) {$x_0$};
				\draw[<->, thick] (5.2,0.585) -- (5.2,1.165);
				\node[font=\small] at (3.75,1.30) {$\phi\,\Lambda(\cG)$};
				\draw[black!45, -{Stealth[length=4pt]}] (4.45,1.22) -- (5.08,0.95);

				\node[font=\small, align=center] at (3.9,-0.80)
				{fewer samples where $f_0\ne f_\star$
					$\Longrightarrow\cP_{f_0,\cA}\approx\cP_{f_\star,\cA}$\\[2pt]
					any valid $\CI_\alpha$ must span the gap};
			\end{scope}

		\end{tikzpicture}%
	}
	\caption{The lower-bound mechanism. \textbf{(a)} The regret budget limits
        total design energy, leaving some perturbation $g_{m^\star}$ underexplored.
        \textbf{(b)} A calibrated perturbation changes the target while keeping
        the trajectory laws close. Lemma~\ref{lem:two-point-ci} then gives a
        lower bound on expected interval length proportional to the target separation.}
    \label{fig:lower-bound-mechanism}
\end{figure}

Lemma~\ref{lem:two-point-ci} reduces the problem to finding two instances
whose target values are well separated but whose data distributions are
close. The key observation is that low regret limits the information
collected along at least one perturbation. Indeed, writing $M=M(\cG)$,
$\kappa=\kappa_{f_0}(\cG)$, and $R=\cR_{f_0}(\cA)$, the energy budget
\eqref{eq:energy-budget} guarantees a direction $g_{m^\star}$ with
$\cI_\cA(g_{m^\star})\le\kappa R/M$. Set $f_\star=f_0+\phi g_{m^\star}$ with $\phi=(1-2\alpha)\sigma\sqrt{M/(\kappa R)}$.
Condition~\eqref{eq:regret-floor} ensures that $\phi\le c_\cG$ and hence
$f_\star\in\cF$. By Eq.~\eqref{eq:kl-design-energy-general} and Pinsker's
inequality, the two trajectory laws have total variation distance at most
$(1-2\alpha)/2$, while the supremum of the target separation over
$\xi\in\Xi$ is at least $\phi\,\Lambda(\cG)$.
Applying Lemma~\ref{lem:two-point-ci} gives \eqref{eq:master-family}.
Thus, smaller regret allows a larger perturbation that remains difficult
to detect, leading to a longer confidence interval; see
Figure~\ref{fig:lower-bound-mechanism} for an illustration.

The preceding result is concerned with a fixed $f_0$, and it applies only to
policies satisfying the regret floor \eqref{eq:regret-floor}. To obtain a
lower bound for arbitrary policies, it suffices to choose a finite collection
of instances such that every policy satisfies \eqref{eq:regret-floor} at
one of them. The following theorem makes this observation precise.

\begin{Theorem}[Minimax lower bound from multiple base instances]
	\label{thm:minimax-master}
	Fix $\alpha\in(0,\tfrac12)$ and a finite collection
	$\{(f_j,\cG_j)\}_{j\in[J]}$, where $J\ge2$, $f_j\in\cF$, and $\cG_j$ is a
	regret-incurring family at $f_j$. For each $j\in[J]$, set
	$r_j:=(1-2\alpha)^2\sigma^2
	M(\cG_j)/(c_{\cG_j}^2\kappa_{f_j}(\cG_j))$, and suppose that
	\begin{equation}
		\inf_{\cA}\,
		\max_{j\in[J]}
		\frac{\cR_{f_j}(\cA)}{r_j}
		\ge 1,
		\label{eq:multi-base-regret-condition}
	\end{equation}
	where the infimum ranges over all nonanticipating policies. Then
	\begin{equation}
		\inf_{\cA,\CI_\alpha}
		\sup_{f\in\cF,\,\xi\in\Xi}
		\sqrt{\cR_f(\cA)}\,
		\Len_f\big(\CI_\alpha(\cA,\T_\xi)\big)
		\ge
		\frac{(1-2\alpha)^2}{2}\,
		\sigma\min_{j\in[J]}\Omega_{f_j}(\cG_j).
		\label{eq:minimax-fixed-collection}
	\end{equation}
\end{Theorem}

\begin{proof}
For any policy $\cA$, condition~\eqref{eq:multi-base-regret-condition}
ensures that $\cR_{f_j}(\cA)\ge r_j$ for some $j\in[J]$.
Theorem~\ref{thm:geometric-local} applies at $f_j$, with coefficient
$\Omega_{f_j}(\cG_j)\ge\min_k\Omega_{f_k}(\cG_k)$.
Taking the infimum over policies and valid interval procedures proves
\eqref{eq:minimax-fixed-collection}.
\end{proof}

Optimizing over collections satisfying
\eqref{eq:multi-base-regret-condition} yields
\begin{equation}
	\inf_{\cA,\CI_\alpha}
	\sup_{f\in\cF,\,\xi\in\Xi}
	\sqrt{\cR_f(\cA)}\,
	\Len_f\big(\CI_\alpha(\cA,\T_\xi)\big)
	\;\gtrsim\;
	\sigma
	\sup_{\{(f_i,\cG_i)\}_{i\in[J]}}\
	\min_{j\in[J]}\Omega_{f_j}(\cG_j),
	\label{eq:minimax}
\end{equation}
where the supremum ranges over all finite collections satisfying
\eqref{eq:multi-base-regret-condition}.

The minimum over $j$ is necessary because the instance at which the regret
condition holds may depend on the policy.

\begin{Remark}[Constructing the regret-hard instances]
	\label{rmk:multi-base-regret}
For $J=2$, condition~\eqref{eq:multi-base-regret-condition} requires that
$\cR_{f_1}(\cA)<r_1$ imply $\cR_{f_2}(\cA)\ge r_2$ for every policy.
A standard way to establish this implication is to choose instances with
different optimal actions and apply a two-point testing argument.
Specifically, suppose an event $E$ satisfies
$\cR_{f_j}(\cA)\ge b_j\cP_{f_j,\cA}(E^c)$ and
$\cR_{f_k}(\cA)\ge b_k\cP_{f_k,\cA}(E)$ for some $b_j,b_k>0$.
The testing bound and the Bretagnolle--Huber inequality
\citep{tsybakov2009introduction} give
	\begin{equation}
		\frac{\cR_{f_j}(\cA)}{b_j}
		+
		\frac{\cR_{f_k}(\cA)}{b_k}
		\ge
		\cP_{f_j,\cA}(E^c)+\cP_{f_k,\cA}(E)
		\ge
		1-\TV\big(\cP_{f_j,\cA},\cP_{f_k,\cA}\big)
		\ge
		\frac12
		\exp\!\left\{
		-\KL\big(\cP_{f_j,\cA},\cP_{f_k,\cA}\big)
		\right\}.
		\label{eq:le-cam-regret-transfer}
	\end{equation}
The divergence in \eqref{eq:le-cam-regret-transfer} depends on the policy
and is controlled through the energy budget: by
\eqref{eq:kl-design-energy-general} it equals $\cI_\cA(f_k-f_j)/(2\sigma^2)$,
with the design energy computed under $f_j$, and if $f_k-f_j$ vanishes at the
optimal actions of $f_j$, then \eqref{eq:energy-budget} applied to the
singleton family $\{f_k-f_j\}$ bounds it by a multiple of
$\cR_{f_j}(\cA)$, which is small when $\cR_{f_j}(\cA)<r_j$.
For a suitable collection of pairs, \eqref{eq:le-cam-regret-transfer} yields
$\inf_\cA\max_j\cR_{f_j}(\cA)\ge r_\star$.
This verifies \eqref{eq:multi-base-regret-condition} whenever
$\max_j r_j\le r_\star$.
\end{Remark}

\begin{Remark}[Locality of the bounds]
\label{rmk:local}
Theorem~\ref{thm:geometric-local} continues to hold when $\cF$ is restricted
to a neighborhood of $f_0$ containing the alternatives used in the proof.
Likewise, Theorem~\ref{thm:minimax-master} applies to any subclass containing
the selected base instances and their perturbations. The collection is fixed
before the policy is chosen, so these bounds can be tailored to a given
local parameter space.
\end{Remark}

In Sections~\ref{sec:two-arm}--\ref{sec:nonparametric-bandits}, we apply
this framework by specifying the base instances and perturbation families
for each model. Appendix~\ref{sec:specializations} summarizes the resulting
geometric quantities $(M,\kappa,\Lambda)$.

\section{Optimal Regret--Inference Tradeoff in Two-Armed Bandits}
\label{sec:two-arm}

In this section, we specialize our geometric framework to the stylized two-armed Gaussian bandit setting.
We compare two standard sampling strategies, establish a matching lower bound, and then give a procedure that balances regret and interval length through a prescribed precision requirement.

\subsection{Two paradigms for online inference and regret control}
\label{subsec:two-arm-paradigms}

Consider two arms with unknown means $\mu=(\mu_1,\mu_2)^\top\in[0,1]^2$. In the notation of Section~\ref{subsec:general-bandit-formulation}, the action space is $\cX=\{e_1,e_2\}$ and $f_\mu(e_i)=\langle\mu, e_i \rangle =  \mu_i$. Equivalently, pulling arm $\pi_t\in\{1,2\}$, that is, choosing $X_t=e_{\pi_t}$, yields $Y_t=\mu_{\pi_t}+\varepsilon_t$; the algorithms below write $A_t$ for the arm pulled at round $t$. Write $\Delta_\mu=|\mu_1-\mu_2|$ for the reward gap and $\mu_\star=\max\{\mu_1,\mu_2\}$ for the optimal mean. The expected regret is $\cR_\mu(\cA)=\E_{\mu,\cA}\big[\sum_{t=1}^T(\mu_\star-\mu_{\pi_t})\big]$.
For a fixed loading $\xi=(\xi_1,\xi_2)^\top$ with $\|\xi\|_2=1$, we seek a confidence interval for $\T_\xi(\mu)=\langle\xi,\mu\rangle$ that has $1-\alpha$ coverage as in Eq.~\eqref{eq:general-ci-validity}.
Our objective is to understand how its expected length depends on the regret incurred by the sampling policy. Throughout the following comparison, we fix a positive gap $\Delta$ and consider instances with $\Delta_\mu=\Delta$; suprema over $\mu$ in this comparison are restricted to this class. The UCB rates below describe the classical large-horizon regime with fixed $\Delta$ and $\sigma$, and constants may depend on the confidence level.

\paragraph{UCB: prioritizing regret control.}
At each round, UCB adds an uncertainty bonus to each empirical arm mean and selects the arm with the largest resulting upper confidence bound.
More specifically, the arm at time $t$ is chosen according to $\pi_t\in\argmax_{i\in\{1,2\}}\{\widehat\mu_i(t-1)+c\sigma\sqrt{\log T/(N_{i,t-1}\vee1)}\}$, where $N_{i,t-1}$ is the number of previous pulls of arm $i$ up to time $t-1$, and $\widehat\mu_i(t-1)$ is its empirical mean $\widehat\mu_i(t-1) := (N_{i,t-1}\vee1)^{-1}\sum_{k\leq t-1}Y_k\,\idc\{\pi_k = i\}$.
Its instance-dependent regret obeys \[\cR_\mu(\cA_{\ucb})\lesssim\frac{\sigma^2\log T}{\Delta}.\]
The classical Lai--Robbins lower bound for the unrestricted Gaussian mean family \citep{lai1985asymptotically} shows that this dependence on the horizon and gap is optimal among policies that are uniformly good on that family: if $\cA$ satisfies $\cR_{\mu'}(\cA)=o(T^a)$ for every $a>0$ and every instance
$\mu'$ in the family, then, for every $\mu$ with $\Delta_\mu>0$,
\begin{equation}
 \liminf_{T\to\infty}
\frac{\cR_\mu(\cA)}{\log T}
\ge
\frac{2\sigma^2}{\Delta_{\mu}}.
\label{eq:ucb-reg}
\end{equation}
Thus UCB-type algorithms attain the optimal instance-dependent regret rate
$\sigma^2\log T/\Delta$ up to constants
\citep{lai1987adaptive,auer2002finite,lattimore2020bandit}.

When the samples are used for inference, \citet{khamaru2024inference} established the asymptotic validity of UCB-based confidence intervals for individual arm means. The corresponding expected-length benchmark is, for $i=1,2$,
\begin{equation}
	\sup_{\mu:\,\Delta_\mu=\Delta}
	\Len_{\mu}(\CI_\alpha(\mu_i))
	\lesssim
	\frac{\Delta}{\sqrt{\log T}}.
	\label{eq:ucb-ci}
\end{equation}
Combining the UCB regret upper bound with the interval-length rate in \eqref{eq:ucb-ci} gives the product benchmark $\sup_{\mu:\Delta_\mu=\Delta}\sqrt{\cR_\mu(\cA_{\ucb})}\cdot\Len_{\mu}(\CI_\alpha)\lesssim\sigma\sqrt{\Delta}$.
Thus, UCB combines logarithmic regret with interval lengths that decrease only at a logarithmic rate in the worst case over arm means. This illustrates the inferential cost of concentrating samples on the better arm.

\paragraph{Uniform sampling: prioritizing exploration.}
For even $T$, a balanced design instead allocates $T/2$ observations to each arm. Under Gaussian noise, the Wald interval for a unit loading has length $2z_{1-\alpha/2}\sigma\sqrt{2/T}$; for odd $T$, rounding the allocation changes neither rate.
This sampling strategy samples the suboptimal arm for half of the horizon, incurring regret $\Delta T/2$. Consequently, $\sup_{\mu}\sqrt{\cR_\mu(\cA)}\cdot\Len_{\mu}(\CI_\alpha)\lesssim z_{1-\alpha/2}\sigma\sqrt{\Delta}$.
Uniform sampling thus achieves the parametric rate $T^{-1/2}$ for the interval length, but incurs linear regret.

Although the two strategies allocate samples very differently, they attain the same order $\sigma\sqrt\Delta$ of the regret--inference product. Can an adaptive policy improve this product by balancing the two objectives more carefully? The next subsection gives a lower bound that rules out such an improvement; Section~\ref{subsec:two-arm-ub} then constructs procedures attaining this scale under explicit finite-sample conditions.

\subsection{Lower bound on the regret--inference tradeoff}
\label{subsec:two-arm-lb}

We now show that no adaptive policy can improve on this order. Recall that the loading $\xi$ is fixed and that both factors of the product are evaluated at the same instance. For two-armed bandits, the following theorem gives the lower bound for a fixed loading $\xi$.

\begin{Theorem}
	\label{thm:tab-inst-dep-lb}
	Fix $\alpha\in(0,\tfrac12)$, $\Delta\in(0,\tfrac12]$, and a loading
	$\xi=(\xi_1,\xi_2)^\top$ with $\xi_1^2+\xi_2^2=1$, and let
	$\T_\xi(\mu)=\langle\xi,\mu\rangle$. Suppose
	$T\ge C_0\sigma^2/\Delta^2$ for a sufficiently large universal constant
	$C_0>0$. Then there exist two instances $\mu,\mu'$ with
	$\Delta_\mu=\Delta_{\mu'}=\Delta$, such that, for every
	nonanticipating policy $\cA$ and every $(1-\alpha)$-level
	confidence interval procedure that is valid over the gap class
	$\cF_\Delta:=\{\mu\in[0,1]^2:\Delta/2\le\Delta_\mu\le\Delta\}$
	(or over any larger class),
	\begin{equation}
		\max_{\nu\in\{\mu,\mu'\}}\;
		\sqrt{\cR_{\nu}(\cA)}\cdot
		\Len_{\nu}\big(\CI_\alpha(\cA,\T_\xi)\big)
		\;\ge\;
		c\,(1-2\alpha)^2\,
		\sigma\sqrt{\Delta}
		\label{eq:two-arm-pointwise-lb}
	\end{equation}
	for a universal constant $c>0$. Consequently,
	\begin{equation}\label{eq:opt-tradeoff-lb-two}
		\inf_{\cA,\CI_\alpha}\;
		\sup_{\mu\in\cF_\Delta}
		\sqrt{\cR_\mu(\cA)}\cdot
		\Len_\mu\big(\CI_\alpha(\cA,\T_\xi)\big)
		\;\gtrsim\;
		\sigma\sqrt{\Delta},
	\end{equation}
	where the infimum ranges over all nonanticipating policies and all
	procedures valid over $\cF_\Delta$.
\end{Theorem}

Theorem~\ref{thm:tab-inst-dep-lb} shows that every policy and valid interval procedure incurs a product of order at least $\sigma\sqrt{\Delta}$ at one of two fixed instances. Both regret and interval length are evaluated at the same instance. The horizon requirement $T\gtrsim\sigma^2/\Delta^2$ ensures that the experiment is long enough to distinguish two arms with gap $\Delta$.  We then discuss its proof ideas and some implications.

\paragraph{Proof ideas.}
We first instantiate the geometry of Section~\ref{sec:geometry}. Here $\cX=\{e_1,e_2\}$ and $f_\mu(e_i)=\mu_i$, so a perturbation direction $g\in\R^2$ changes the reward function by $g(e_i)=g_i$.
To prove our targeted result, let us first compute the quantity $\Omega_{\mu}(\cG)$.
Fix a base instance $\mu$ with gap $\Delta$. It has a unique suboptimal arm $i_-$, and hence a single direction in which information collection must be paid for by regret. The extremal family is therefore the singleton $\cG=\{e_{i_-}\}$, so that $M(\cG)=1$.
By definition~\eqref{eq:price-def}, $\kappa_{\mu}(\cG)=1/\Delta$, since $g(e_{i_-})^2=1$ and $r_{\mu}(e_{i_-})=\Delta$.
The separation (defined in Definition~\ref{def:sep}) equals $\Lambda(\cG)=|\T_\xi(e_{i_-})|=|\xi_{i_-}|$, that is, the loading that $\xi$ places on the suboptimal arm. To choose the base instance, we let the suboptimal arm carry the coefficient of $\xi$ with the larger absolute value, which gives $\Lambda(\cG)=\max\{|\xi_1|,|\xi_2|\}\ge1/\sqrt2$ for $\xi$ with unit norm. Hence,
\[
\Omega_{\mu}(\cG)
=
\Lambda(\cG)\,
\sqrt{\frac{M(\cG)}{\kappa_{\mu}(\cG)}}
=
\max\{|\xi_1|,|\xi_2|\}\,\sqrt{\Delta}
\;\ge\;
\sqrt{\Delta/2}\,.
\]
This construction is Step~1 of the proof of Theorem~\ref{thm:tab-inst-dep-lb} in Appendix~\ref{app:proof-tab-inst-dep-lb}, and the quantities are recorded in Table~\ref{tab:minimax-instances} of Appendix~\ref{sec:specializations}.

We divide our proof into two cases depending on the regret at $\mu$.
If the regret is at least $4(1-2\alpha)^2\sigma^2/\Delta$, then the regret floor \eqref{eq:regret-floor} holds with $c_\cG=\Delta/2$ (see \eqref{eq:two-arm-floor-threshold}), and Theorem~\ref{thm:geometric-local} gives a product of order $\sigma\sqrt\Delta$ at $\mu$.
Otherwise, since $\cR_{\mu}(\cA)=\Delta\,\E_{\mu}[N_{i_-}(T)]$, the policy samples the suboptimal arm at most on the order of $\sigma^2/\Delta^2$ times in expectation. Raising only that suboptimal arm's mean by $2\Delta$ gives an instance $\mu'$ with the same gap and the opposite optimal arm, and a change-of-measure argument (see Step~3 in Appendix~\ref{app:proof-tab-inst-dep-lb}) forces regret of order $\Delta T$ at $\mu'$.
To bound the interval length at $\mu'$, we perturb the mean of arm $i_-$, now the optimal arm, at scale $\sigma/\sqrt T$. The KL divergence then stays bounded for every policy, since the arm is sampled at most $T$ times. Since $|\xi_{i_-}|\ge1/\sqrt2$, a two-point comparison (detailed in Lemma~\ref{lem:two-point-ci} and \eqref{eq:two-arm-swap-length}) gives interval length at least of order $\sigma/\sqrt T$ at $\mu'$. Multiplying the two bounds again yields the rate $\sigma\sqrt\Delta$.

\paragraph{Implications for treatment effect inference.}
A leading example is the average treatment effect (ATE) in a two-armed
experiment \citep{imbens2015causal}. Let arm~1 be the treatment and arm~2 the
control, so that the target is $\mathrm{ATE}(\mu)=\mu_1-\mu_2$. After
normalization, this corresponds to the loading
$\xi=(1/\sqrt2,-1/\sqrt2)^\top$, with $\T_\xi(\mu)=\mathrm{ATE}(\mu)/\sqrt2$. Both arms carry the same absolute loading, so the separation is
$1/\sqrt2$ regardless of which arm is suboptimal, that is, regardless of
whether the treatment is beneficial or harmful. Suppose that a policy achieves
instance-optimal regret uniformly over the gap class,
$\sup_{\mu\in\cF_\Delta}\cR_\mu(\cA)\lesssim\sigma^2\log T/\Delta$.
Then Theorem~\ref{thm:tab-inst-dep-lb} implies that every valid interval for
the ATE satisfies $\sup_{\mu\in\cF_\Delta}\Len_\mu(\CI_\alpha(\cA,\mathrm{ATE}))\gtrsim\Delta/\sqrt{\log T}$.
Consequently, an experiment designed to maximize welfare cannot report the
treatment effect with precision better than $\Delta/\sqrt{\log T}$, the
precision of UCB-based inference in Section~\ref{subsec:two-arm-paradigms}.
In contrast with \citet{simchi2023multi}, who study the ATE tradeoff through
estimation accuracy, our criterion concerns the expected length of confidence
intervals with uniform coverage over the instance class.

\paragraph{The cost of a prescribed length.}
By Theorem~\ref{thm:tab-inst-dep-lb}, if a valid procedure has expected
length at most $\ell$ throughout $\cF_\Delta$, its worst-case
regret is at least of order $\sigma^2\Delta/\ell^2$. Halving the target length
quadruples this lower bound. Requiring the precision
$\ell\asymp\sigma/\sqrt T$ of balanced sampling forces worst-case
regret of order $\Delta T$. This argument gives the
precision-dependent term; Appendix~\ref{subsec:two-arm-constrained}
also accounts for the regret needed to learn which arm is better.

\paragraph{An instance-independent bound.}
Finally, the lower bound also yields a guarantee over the full parameter space $[0,1]^2$. Since $\sigma\sqrt\Delta$ is largest at a constant gap, applying Theorem~\ref{thm:tab-inst-dep-lb} with $\Delta\asymp1$ gives the following consequence.

\begin{Corollary}[Instance-independent bound]
	\label{cor:two-arm-instance-indep}
	Suppose $T\ge C_0\sigma^2$ for a sufficiently large universal constant
	$C_0$. Then
	\begin{equation*}
		\inf_{\cA,\CI_\alpha}\;
		\sup_{\mu\in[0,1]^2}
		\sqrt{\cR_\mu(\cA)}\cdot
		\Len_\mu\big(\CI_\alpha(\cA,\T_\xi)\big)
		\;\gtrsim\;
		\sigma .
	\end{equation*}
\end{Corollary}
This result follows from Theorem~\ref{thm:tab-inst-dep-lb} applied with
	$\Delta\asymp1$, the least favorable gap scale, at which
	$\Omega_{\mu}(\cG)\asymp1$.

\subsection{An optimal sampling procedure}
\label{subsec:two-arm-ub}

Theorem~\ref{thm:tab-inst-dep-lb} shows that no procedure can make the
product $\sqrt{\cR_\mu(\cA)}\cdot\Len_\mu(\CI_\alpha)$ smaller than order
$\sigma\sqrt\Delta$. We now show that this scale is achievable and, moreover,
that it is attained at every prescribed interval length $\Lmax$ within a
nontrivial range. To this end, recall from
Section~\ref{subsec:two-arm-paradigms} that inference requires samples from
both arms, whereas regret is incurred only by the samples from the suboptimal
arm. It therefore suffices to sample both arms equally often, exactly as many times as the target length requires, and to minimize regret in the remaining rounds.
Algorithm~\ref{alg:two-arm-balanced-ucb-ci} implements this idea. It first
collects $n_0=\lceil4z_{1-\alpha/2}^2\sigma^2/\Lmax^2\rceil$ samples from
each arm, the smallest number for which the Wald interval has length at most
$\Lmax$, and constructs the confidence interval from these samples only. It
then runs UCB for the remaining rounds, using all available observations for
action selection. Since the interval does not depend on the second phase,
the adaptivity of UCB does not affect its coverage.

\begin{algorithm}[t]
	\caption{Balanced Exploration and UCB for Two-Armed Bandits}
	\label{alg:two-arm-balanced-ucb-ci}
	\begin{algorithmic}[1]
		\STATE \textbf{Input:} $T$, $\sigma$, $\xi=(\xi_1,\xi_2)$, $\alpha$, $\Lmax$.
		\STATE Set $n_0=\Big\lceil \dfrac{4z_{1-\alpha/2}^2\sigma^2}{\Lmax^2}\Big\rceil$.
		\STATE Initialize $N_i,\hat\mu_i,N_i^{\mathrm{exp}},\hat\mu_i^{\mathrm{exp}}\leftarrow0$ for $i=1,2$.
		\STATE \textbf{Phase I: balanced exploration.}
		\WHILE{$\min\{N_1^{\mathrm{exp}},N_2^{\mathrm{exp}}\}<n_0$}
		\STATE Pull $A_t\in\arg\min_{i\in\{1,2\}}N_i^{\mathrm{exp}}$; observe $Y_t$.
		\STATE Update $N_{A_t},\hat\mu_{A_t}$.
		\STATE Update $N_{A_t}^{\mathrm{exp}}\leftarrow N_{A_t}^{\mathrm{exp}}+1$
		and $\hat\mu_{A_t}^{\mathrm{exp}}\leftarrow
		\hat\mu_{A_t}^{\mathrm{exp}}+\frac{Y_t-\hat\mu_{A_t}^{\mathrm{exp}}}{N_{A_t}^{\mathrm{exp}}}$.
		\ENDWHILE
		\STATE \textbf{Phase II: regret control.}
		\FOR{remaining rounds $t$}
		\STATE Pull
		$\displaystyle
		A_t\in\arg\max_{i\in\{1,2\}}
		\bigg\{\hat\mu_i+\sigma\sqrt{\frac{4\log T}{N_i}}\bigg\}$;
		observe $Y_t$ and update $N_{A_t},\hat\mu_{A_t}$.
		\ENDFOR
		\STATE \textbf{Output:}
		$\hat\T=\xi_1\hat\mu_1^{\mathrm{exp}}+\xi_2\hat\mu_2^{\mathrm{exp}}$
		and
		$\displaystyle
		\CI_\alpha=\Bigg[\hat\T\pm
		z_{1-\alpha/2}\,\sigma\sqrt{\frac{\xi_1^2}{N_1^{\mathrm{exp}}}
			+\frac{\xi_2^2}{N_2^{\mathrm{exp}}}}\,\Bigg]$.
	\end{algorithmic}
\end{algorithm}

\begin{figure}[t]
	\centering
	\begin{tikzpicture}[scale=1.05,>=stealth]

		\def\xopt{1.35}
		\def\xright{5.55}
		\def\yopt{1.05}
		\def\yleftcurve{3.55}
		\def\ytop{4.85}
		\def\xaxis{7.15}
		\def\yaxis{5.05}
		\def\xalg{3.15}

		\pgfmathsetmacro{\alpha}{ln(\yleftcurve/\yopt)/ln(\xright/\xopt)}
		\pgfmathsetmacro{\c}{\yleftcurve*(\xopt^\alpha)}
		\pgfmathsetmacro{\yalg}{\c*(\xalg)^(-\alpha)}

		\draw[->, thick] (0,0) -- (\xaxis,0) node[right] {CI length};
		\draw[->, thick] (0,0) -- (0,\yaxis) node[above] {Regret};

		\fill[gray!16]
		(0,0) --
		(\xaxis,0) --
		(\xaxis,\yopt) --
		(\xright,\yopt) --
		plot[domain=\xright:\xopt, samples=200] (\x,{\c*(\x)^(-\alpha)}) --
		(\xopt,\ytop) --
		(0,\ytop) --
		cycle;

		\draw[dashed, thick] (\xopt,0) -- (\xopt,\yleftcurve);
		\draw[dashed, thick] (0,\yopt) -- (\xright,\yopt);

		\draw[dashed, thick, blue!70!black] (\xalg,0) -- (\xalg,\yalg);
		\node[below, blue!70!black] at (\xalg,-0.13) {$\Lmax$};

		\draw[very thick] (\xopt,\yleftcurve) -- (\xopt,\ytop);
		\draw[very thick] (\xright,\yopt) -- (\xaxis,\yopt);

		\draw[red, very thick, domain=\xopt:\xright, samples=200]
		plot (\x,{\c*(\x)^(-\alpha)});

		\filldraw[black] (\xopt,\yleftcurve) circle (2.4pt);
		\filldraw[black] (\xright,\yopt) circle (2.4pt);
		\filldraw[blue!70!black] (\xalg,\yalg) circle (2.4pt);

		\draw[thick] (-0.06,\yopt) -- (0.06,\yopt);
		\draw[thick] (\xopt,-0.06) -- (\xopt,0.06);

		\node[align=center,left] at (-0.15,\yopt) {optimal\\regret};
		\node[align=center,below] at (\xopt,-0.16) {optimal CI};

		\node[align=center,left] at (\xopt+1.60,\yleftcurve+0.80) {uniform\\sampling};
		\node[align=center,above right] at (\xright+0.20,\yopt+0.05) {UCB};
		\node[align=center,below right, blue!70!black] at (\xalg+0.15,\yalg+0.70) {our\\algorithm};

		\node[align=center] at (3.5,3.05)
		{$\sqrt{\cR}\cdot\Len(\CI)\asymp \sigma \sqrt{\Delta}$};

		\begin{scope}[shift={(4.35,4.15)}]
			\fill[white, opacity=0.90] (-0.05,-0.05) rectangle (2.55,1.05);

			\fill[gray!16] (0.12,0.78) rectangle (0.42,0.94);
			\node[anchor=west, font=\footnotesize] at (0.55,0.86) {impossible region};

			\fill[white] (0.12,0.49) rectangle (0.42,0.65);
			\draw[black, thin] (0.12,0.49) rectangle (0.42,0.65);
			\node[anchor=west, font=\footnotesize] at (0.55,0.57) {possible region};

			\draw[red, very thick] (0.12,0.25) -- (0.42,0.25);
			\node[anchor=west, font=\footnotesize] at (0.55,0.25) {optimal tradeoff};
		\end{scope}

	\end{tikzpicture}
	\caption{Schematic two-arm tradeoff. The red curve
		illustrates the minimax product rate $\sigma\sqrt{\Delta}$, and the
		shaded region indicates the corresponding worst-case lower-bound
		barrier, up to constants. The balanced-exploration procedure matches
		the rate within the length window of
		Theorem~\ref{thm:two-arm-balanced-ub}. %
		}
	\label{fig:regret-ci-tradeoff-alg}
\end{figure}
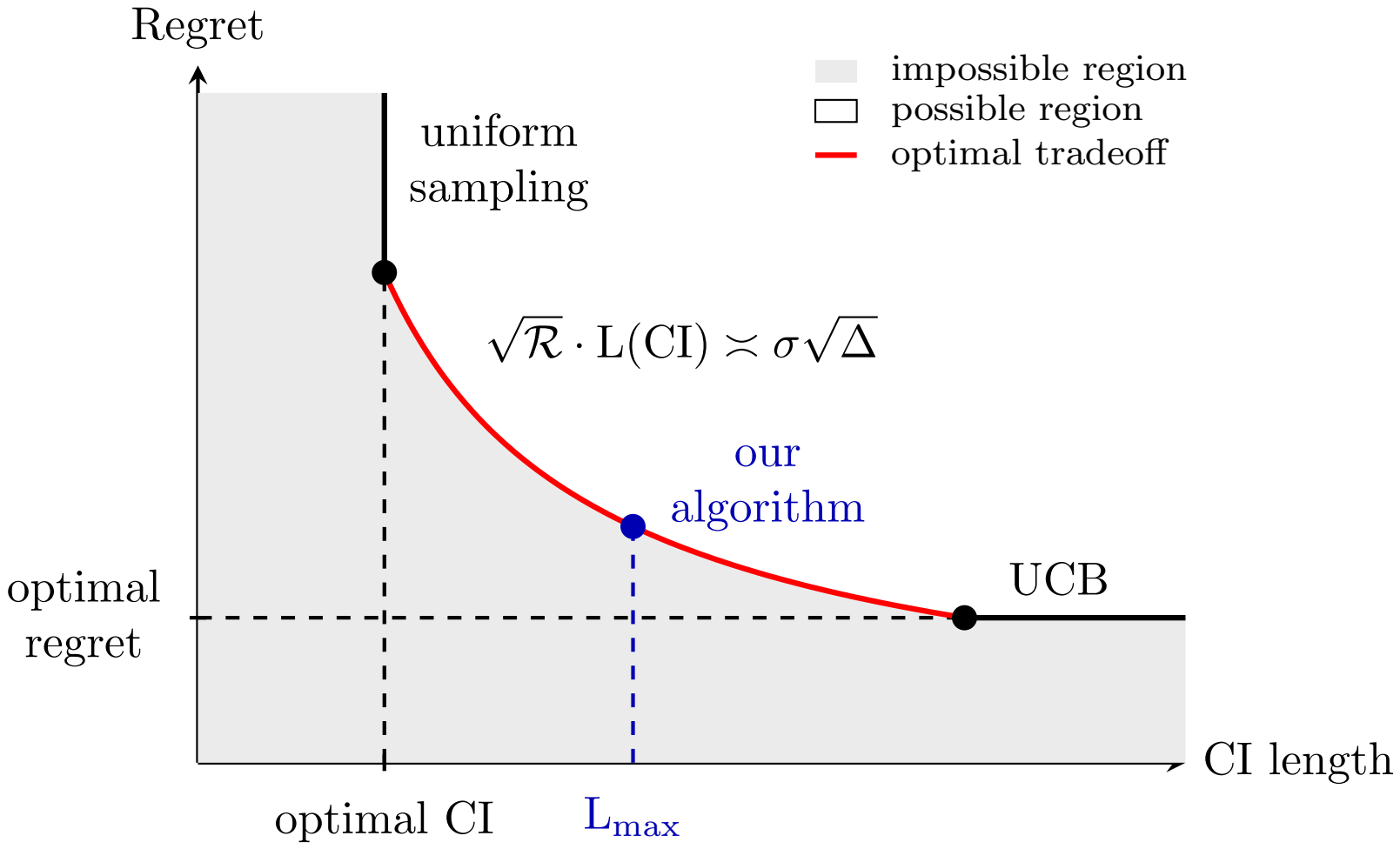

The following theorem shows that Algorithm~\ref{alg:two-arm-balanced-ucb-ci}
returns an exact $(1-\alpha)$-level interval of length at most $\Lmax$, and
that its regret exceeds that of UCB only by the regret of these initial samples.

\begin{Theorem}[Upper bound for balanced exploration in two-armed bandits]
	\label{thm:two-arm-balanced-ub}
	Consider the two-armed Gaussian bandit with noise variance $\sigma^2$,
	horizon $T\ge2$, and mean vector $\mu\in[0,1]^2$ with
	$\Delta_\mu=|\mu_1-\mu_2|>0$. Fix $\xi=(\xi_1,\xi_2)^\top$ with
	$\|\xi\|_2=1$ and let $\T_\xi(\mu)=\xi^\top\mu$. Run
	Algorithm~\ref{alg:two-arm-balanced-ucb-ci} with
	$n_0=\lceil 4z_{1-\alpha/2}^2\sigma^2/\Lmax^2\rceil$, and suppose
	$2n_0\le T$. Then the following hold:
	\begin{enumerate}
		\item[(i)] \emph{(Coverage and length)} $\CI_\alpha$ has coverage
		exactly $1-\alpha$, and its length is deterministic: $\Len_\mu(\CI_\alpha)=2z_{1-\alpha/2}\sigma/\sqrt{n_0}\le\Lmax$;

		\item[(ii)] \emph{(Regret)} The expected regret satisfies
		\begin{equation}
			\cR_\mu(\cA)
			\;\le\;
			\frac{4z_{1-\alpha/2}^2\sigma^2\Delta_\mu}{\Lmax^2}
			+\frac{16\sigma^2\log T}{\Delta_\mu}
			+3\Delta_\mu;
			\label{eq:two-arm-ub-regret}
		\end{equation}
		\item[(iii)] \emph{(Tradeoff)} If, in addition,
		\begin{equation}
			\Lmax
			\;\le\;
			z_{1-\alpha/2}\,
			\min\bigg\{\frac{\Delta_\mu}{2\sqrt{2\log T}},\;\sigma\bigg\},
			\label{eq:two-arm-ub-Lmax-cond}
		\end{equation}
		then $\sqrt{\cR_\mu(\cA)}\cdot\Len_\mu(\CI_\alpha)\le3z_{1-\alpha/2}\sigma\sqrt{\Delta_\mu}$.
	\end{enumerate}
\end{Theorem}

Theorem~\ref{thm:two-arm-balanced-ub} separates the cost of inference from the cost of regret control. The first term in \eqref{eq:two-arm-ub-regret} is, up to rounding, the regret $\Delta_\mu n_0$ from the $n_0$ initial pulls of the suboptimal arm; it is determined by $\Lmax$ alone. The second term is the regret of UCB in the remaining rounds.
We sketch the proof. Since the exploration
samples are collected on a deterministic schedule and $\|\xi\|_2=1$, the
estimator $\widehat\T$ is exactly Gaussian with variance $\sigma^2/n_0$, which
gives part~(i). Adding the regret of UCB over the remaining rounds gives \eqref{eq:two-arm-ub-regret}. Finally, under \eqref{eq:two-arm-ub-Lmax-cond}, the first term in \eqref{eq:two-arm-ub-regret} dominates the other two, which yields part~(iii).

\paragraph{Achievable precision.}
\label{rmk:two-arm-Lmax-choice}
Part~(iii) applies to a range of target lengths, determined by two constraints. On the one hand, the requirement $2n_0\le T$ forces $\Lmax$ to be at least a constant
multiple of $z_{1-\alpha/2}\sigma/\sqrt T$, the precision of uniform
sampling. On the other hand, the largest length allowed by \eqref{eq:two-arm-ub-Lmax-cond} is of order
$z_{1-\alpha/2}\min\{\Delta_\mu/\sqrt{\log T},\sigma\}$, which matches the
precision \eqref{eq:ucb-ci} of UCB-based inference. Within these two
constraints, varying $\Lmax$ tracks the boundary of the achievable region
in Figure~\ref{fig:regret-ci-tradeoff-alg}, and
connects the two extreme cases (uniform sampling and UCB sampling) in
Section~\ref{subsec:two-arm-paradigms}.
In particular, when $\Lmax$ equals this largest length (right endpoint of the red curve in Figure~\ref{fig:regret-ci-tradeoff-alg}), the first and second terms in \eqref{eq:two-arm-ub-regret}  are of the same order for sufficiently large $T$, and hence the procedure retains the regret rate of UCB.
Moreover, since Theorem~\ref{thm:two-arm-balanced-ub} holds uniformly over the gap class $\cF_\Delta$, with proper choices of $\Lmax$ the worst-case product over the class is at most of order $\sigma\sqrt\Delta$ whenever $T\gtrsim\sigma^2\log T/\Delta^2$.
Together with \eqref{eq:opt-tradeoff-lb-two}, this shows that $\sigma\sqrt\Delta$ is the optimal order of the worst-case product over this class. Notably, the policy does not take the gap as input; the gap enters only through the choice of $\Lmax$. In addition, our theory reveals a constrained regret lower bound when $\Lmax$ is specified (see Theorem~\ref{thm:two-arm-constrained} in Appendix~\ref{subsec:two-arm-constrained}). It shows that the minimum worst-case regret over $\cF_\Delta$ is of order
$\Delta+(\sigma^2/\Delta)\log(1+T\Delta^2/\sigma^2)+\sigma^2\Delta/\Lmax^2$.
The first two terms are paid even without an inference requirement, so relaxing
the length constraint stops reducing the order of regret once $\Lmax$ exceeds a
threshold, which is of order $\Delta/\sqrt{\log(1+T\Delta^2/\sigma^2)}$ when the logarithmic term dominates $\Delta$.

\section{Extension to Bandit Inference with Fixed-Action Evaluation}
\label{sec:fixed-action-eval}

In this section, we move beyond two arms to a general action space $\cX$ and
function class $\cF$. The target is the mean reward $\T(f)=f(x_0)$ for a
fixed action $x_0\in\cX$, such as a designated treatment, which corresponds to
the singleton loading class $\Xi=\{\delta_{x_0}\}$.
We show that the two-armed tradeoff
$\sigma\sqrt\Delta$ extends to this setting under suitable conditions on
$\cF$, where $\Delta$ is the gap of $x_0$ at a base instance.

\subsection{Lower bound}

Establishing a lower bound requires constructing a perturbation that changes $f(x_0)$ but leaves near-optimal actions unchanged. Distinguishing the perturbed instance then requires sampling suboptimal actions. The next assumption provides such a
perturbation at two instances with different optimal actions, allowing us
to apply Theorem~\ref{thm:minimax-master}.

\begin{Assumption}[Costly target perturbation and a second instance]
	\label{assump:fixed-action-gap}
	Fix $x_0\in\cX$ and $\Delta>0$. There are a base instance $f_1\in\cF$ under
	which $x_0$ is exactly $\Delta$-suboptimal, $f_1(x_0)=f_1^\star-\Delta$, and
	a perturbation direction $g:\cX\to[-1,1]$, such that the following hold.
	\begin{enumerate}[label=(\roman*)]
		\item \emph{(Perturbation through suboptimal actions.)}
		\label{cond:fa-pair}
		The direction $g$ satisfies
		\begin{equation}
			g(x_0)=1,
			\qquad
			g(x)=0
			\ \text{ whenever }
			f_1(x)\ge f_1^\star-\tfrac{\Delta}{2},
			\label{eq:fa-pair-target}
		\end{equation}
		and it is admissible at amplitude $\Delta$: $f_1+\phi\,g\in\cF$ for every $0<\phi\le\Delta$. Thus $f_1$ and $f_1+\phi g$ differ only on actions that are at least
		$\tfrac{\Delta}{2}$-suboptimal under $f_1$, while their values at $x_0$
		differ by exactly $\phi$.
		\item \emph{(A second instance with a different optimum.)}
		\label{cond:fa-switch}
		There exists an instance $f_3\in\cF$ whose disagreement set
		$U=\{x\in\cX:f_3(x)\ne f_1(x)\}$ satisfies
		\begin{equation}
			U\subseteq\big\{x: f_1(x)<f_1^\star-\tfrac{\Delta}{2}\big\},
			\qquad
			g\equiv0 \text{ on } U,
			\qquad
			\|f_3-f_1\|_\infty\le2\Delta.
			\label{eq:fa-switch}
		\end{equation}
		In addition, $f_3^\star=f_1^\star+\Delta/2$ and $\argmax_{\cX}f_3\subseteq U$. Moreover, $g$ remains admissible at $f_3$:	$f_3+\phi\,g\in\cF$ for every $0<\phi\le\Delta$.
	\end{enumerate}
\end{Assumption}

\paragraph{Scope of the assumption.}
Part~\ref{cond:fa-pair} gives a direction along which the target changes
while all actions with gap at most $\Delta/2$ remain unchanged.
Part~\ref{cond:fa-switch} changes the optimal action without changing the
reward on $\{x:g(x)\ne0\}$. These conditions require three distinct actions:
$x_0$, an optimizer of $f_1$, and an optimizer of $f_3$. Indeed, $g(x_0)=1$,
whereas $g$ vanishes at every optimizer of either instance, and the two
instances have disjoint sets of optimizers. This requirement concerns the
present construction; it is not a requirement for a regret--inference
tradeoff in general. The notation $f_3$ reserves $f_2$ for $f_1+\phi g$.

The assumption holds in the following models; see
Appendix~\ref{app:fixed-action-examples} for the constructions and detailed verification.
\begin{enumerate}[label=(\alph*)]
	\item \emph{$K$-armed bandits} with $\cF=[0,1]^K$,
	$K\ge3$, and $0<\Delta\le1/2$. If $x_0=e_a$, take $g=e_a$
	in the mean coordinates; obtain $f_3$ by raising a third,
	$\Delta$-suboptimal arm by $3\Delta/2$.
	\item  \emph{Linear bandits} whose action set consists of $n\ge3$ linearly independent vectors and
	$\Theta=\R^d$: every reward vector is realized by some $\theta$, so (a)
	applies verbatim.
	\item \emph{Lipschitz bandits} on $[0,1]$ with
	class $\cH(1,L)$ and $0<\Delta\le L/9$. Take $f_1$, $g$,
	and $f_3-f_1$ to be triangular bumps of heights $\Delta$, $1$,
	and $3\Delta/2$ on separate supports, as detailed in the appendix. %
\end{enumerate}
In contrast, the assumption fails when every instance in $\cF$ shares a
known optimal action; see Appendix~\ref{app:fixed-action-assumption}.

We are now ready to state the lower bound. As in
Section~\ref{sec:two-arm}, the criterion is the worst-case product of the
square-root regret and the expected interval length, now for the target
$\T(f)=f(x_0)$ and uniformly over $\cF$.

\begin{Theorem}[Fixed-action regret--inference lower bound]
	\label{thm:fix-action-lb}
	Suppose Assumption~\ref{assump:fixed-action-gap} holds at $x_0$ with
	parameter $\Delta$. Fix $\alpha\in(0,\tfrac12)$ and suppose
	\begin{equation}
		T
		\;\ge\;
		C_0\,\frac{\sigma^2}{\Delta^2}
		\label{eq:fa-horizon}
	\end{equation}
	for a sufficiently large universal constant $C_0>0$. Then
	\begin{equation}
		\inf_{\cA,\CI_\alpha}
		\sup_{f\in\cF}
		\sqrt{\cR_f(\cA)}
		\cdot
		\Len_f\big(\CI_\alpha(\cA,\T)\big)
		\gtrsim
		\sigma\sqrt{\Delta},
		\label{eq:fixed-action-lb}
	\end{equation}
	where $\T(f)=f(x_0)$.
\end{Theorem}

Theorem~\ref{thm:fix-action-lb} shows that the two-armed rate
$\sigma\sqrt\Delta$ still holds true for this general case, where the inference is on the value of a single action,
with $\Delta$ the suboptimality gap of $x_0$ at the base instance $f_1$. Notably, neither
the size of $\cX$ nor the complexity of $\cF$ enters the bound; as we show
below, they affect only the range of attainable interval lengths.

\paragraph{Proof ideas.}
The proof applies Theorem~\ref{thm:minimax-master} with the two base
instances $f_1$ and $f_3$ that satisfy Assumption~\ref{assump:fixed-action-gap}.
At the first base instance, we take $f_0=f_1$, $\cG=\{g\}$, and $c_\cG=\Delta$, so that the family has cardinality and separation equal to one. Since $|g|\le1$
and $g$ vanishes wherever $f_0$ is within $\Delta/2$ of its maximum,
\begin{equation}
    g(x)^2\le \idc\{g(x)\ne0\}
    \le \frac{2}{\Delta}r_{f_0}(x),\qquad x\in\cX,
    \label{eq:fa-pointwise-budget}
\end{equation}
which gives $\kappa_{f_0}(\cG)\le2/\Delta$ and hence $\Omega_{f_0}(\cG)=\Lambda(\cG)\sqrt{M(\cG)/\kappa_{f_0}(\cG)}\ge\sqrt{\Delta/2}$ (Step~1 of the proof in Appendix~\ref{app:fixed-action-assumption}; see \eqref{eq:fixed-action-kappa-two-sided}).
The same direction is also regret-incurring at $f_3$. Indeed, $f_3=f_1$
outside $U$ and $f_3^\star=f_1^\star+\Delta/2$, so every action in the
support of $g$ is more than $\Delta$-suboptimal under $f_3$, and the
coefficient at $f_3$ is at least $\sqrt\Delta$ (Step~2; see \eqref{eq:fixed-action-f3-price}).

To verify the regret condition~\eqref{eq:multi-base-regret-condition}, note
that a policy with small regret at $f_1$ rarely samples $U$.
Since $f_1$ and $f_3$ differ only on $U$, such a policy cannot reliably detect the
change in the optimal action.
The adaptive KL identity and the Bretagnolle--Huber inequality make this argument precise: when $T\gtrsim\sigma^2/\Delta^2$, every policy meets the required regret floor
at $f_1$ or $f_3$. Theorem~\ref{thm:minimax-master} then yields \eqref{eq:fixed-action-lb}. The full proof is in Appendix~\ref{app:fixed-action-assumption}.

\subsection{An optimal sampling procedure}

We now show that the rate in Theorem~\ref{thm:fix-action-lb} is achievable.
Note that in the lower bound, each sample of the target action incurs regret $\Delta$. To match this lower bound, we therefore require that sampling $x_0$ incur regret at most of order $\Delta$ at every instance in the class.

\begin{Assumption}[Uniform target-action gap]
	\label{assump:fixed-action-upper-gap}
	There exists a constant $C_{\rm up}>0$ such that $f^\star-f(x_0)\le C_{\rm up}\Delta$ for every $f\in\cF$.
\end{Assumption}

Unlike Assumption~\ref{assump:fixed-action-gap}, which specifies the gap at
$f_1$, this assumption bounds the cost of sampling $x_0$ uniformly over
$\cF$. Let $\cA_{\cF}$ be a regret-control algorithm, and let
$\cR_{\rm ctrl}(T)$ bound its worst-case regret over $\cF$ for any run of
at most $T$ rounds. Algorithm~\ref{alg:balanced-fixed-action} first samples
$x_0$ enough times to attain the prescribed interval length $\Lmax$, then
runs $\cA_{\cF}$ for the remaining rounds. The confidence interval uses
only the first-phase samples.

\begin{algorithm}[t]
	\caption{Balanced Exploration and Regret Control for Fixed-Action Evaluation}
	\label{alg:balanced-fixed-action}
	\begin{algorithmic}[1]
		\STATE \textbf{Input:} $\cX$, $T$,
		$\sigma$, target action $x_0$, $\alpha$,
		$\Lmax$.
		\STATE Set $n_0=\lceil4z_{1-\alpha/2}^2\sigma^2/\Lmax^2\rceil$.
		\STATE Initialize $N^{\exp}\leftarrow0$,
		$\widehat\T^{\exp}\leftarrow0$, and the regret-control algorithm
		$\cA_{\cF}$.
		\STATE \textbf{Phase I: forced exploration at $x_0$.}
		\WHILE{$N^{\exp}<n_0$}
		\STATE Set $X_t=x_0$ and observe $Y_t$.
		\STATE Update $N^{\exp}\leftarrow N^{\exp}+1$ and $\widehat\T^{\exp}\leftarrow\widehat\T^{\exp}+(Y_t-\widehat\T^{\exp})/N^{\exp}$.
		\ENDWHILE
		\STATE \textbf{Phase II: regret control.}
		\FOR{remaining rounds $t$}
		\STATE Let $X_t$ be selected by $\cA_{\cF}$; observe $Y_t$ and update
		$\cA_{\cF}$.
		\ENDFOR
		\STATE \textbf{Output:} $\widehat\T=\widehat\T^{\exp}$ and $\CI_\alpha=[\widehat\T\pm z_{1-\alpha/2}\sigma/\sqrt{N^{\exp}}]$.
	\end{algorithmic}
\end{algorithm}

The following theorem shows that this procedure attains the lower bound of
Theorem~\ref{thm:fix-action-lb} whenever the regret of $\cA_\cF$ is small
compared with the cost of inference.

\begin{Theorem}[Upper bound for fixed-action evaluation]
	\label{thm:action-eva-ub}
	Suppose that Assumption~\ref{assump:fixed-action-upper-gap} holds and
	\begin{equation}
		n_0
		=
		\left\lceil
		\frac{4z_{1-\alpha/2}^2\sigma^2}{\Lmax^2}
		\right\rceil
		\le T .
		\label{eq:fixed-action-n0}
	\end{equation}
	Run Algorithm~\ref{alg:balanced-fixed-action}. Then, for every
	$f\in\cF$, the following hold true:
	\begin{enumerate}
		\item[(i)] \emph{(Coverage and length)} $\CI_\alpha$ has coverage
		exactly $1-\alpha$ for $\T(f)=f(x_0)$, and its length is
		deterministic: $\Len_f(\CI_\alpha)=2z_{1-\alpha/2}\sigma/\sqrt{n_0}\le\Lmax$;
		\item[(ii)] \emph{(Regret)} The expected regret satisfies
		\begin{equation}
			\cR_f(\cA)
			\;\le\;
			C_{\rm up}\Delta\, n_0
			+
			\cR_{\rm ctrl}(T)
			\;\le\;
			\frac{4C_{\rm up}z_{1-\alpha/2}^2\sigma^2\Delta}{\Lmax^2}
			+
			C_{\rm up}\Delta
			+
			\cR_{\rm ctrl}(T);
			\label{eq:fixed-action-upper-regret}
		\end{equation}
		\item[(iii)] \emph{(Tradeoff)}
		If
		\begin{equation}
			\Lmax
			\;\le\;
			z_{1-\alpha/2}\sigma
			\sqrt{
				\frac{\Delta}{\cR_{\rm ctrl}(T)}
			},
			\label{eq:fixed-action-Lmax-condition}
		\end{equation}
		then $\sup_{f\in\cF}\sqrt{\cR_f(\cA)}\cdot\Len_f(\CI_\alpha)\le(4C_{\rm up}+1)^{1/2}z_{1-\alpha/2}\sigma\sqrt{\Delta}$.
	\end{enumerate}
\end{Theorem}

The proof follows from two observations. The first $n_0$ samples have a
Gaussian mean with variance $\sigma^2/n_0$ and incur regret at most
$C_{\rm up}\Delta n_0$. The remaining rounds incur regret at most
$\cR_{\rm ctrl}(T)$. Multiplying this regret bound by the squared interval
length gives
\[
\cR_f(\cA)\Len_f(\CI_\alpha)^2
\le 4C_{\rm up}z_{1-\alpha/2}^2\sigma^2\Delta
    +\Lmax^2\cR_{\rm ctrl}(T).
\]
Condition~\eqref{eq:fixed-action-Lmax-condition} bounds the second term by
$z_{1-\alpha/2}^2\sigma^2\Delta$. Thus, for fixed $C_{\rm up}$, the
complexity of $\cF$ enters this guarantee through $\cR_{\rm ctrl}(T)$ and
the resulting range of target lengths.

\paragraph{Optimality and sparse targets.}
Under the two assumptions above, the lower and upper bounds match up to
constants for fixed $\alpha$, provided that \eqref{eq:fa-horizon},
\eqref{eq:fixed-action-n0}, and \eqref{eq:fixed-action-Lmax-condition} hold.
The next corollary extends these matching bounds to inference on linear functionals of a
fixed number of actions, which include the treatment contrast as a special case.

\begin{Corollary}[Sparse fixed-action functionals]
	\label{cor:sparse-fixed-action-functional}
	Fix distinct actions $x_1,\ldots,x_s\in\cX$, where $s=O(1)$, and consider the linear functional $\T(f)=\sum_{\ell=1}^{s}\xi_\ell f(x_\ell)$ with $\sum_{\ell=1}^{s}\xi_\ell^2=1$.
	Suppose that Assumption~\ref{assump:fixed-action-gap} holds with parameter
	$\Delta$ at each target action $x_\ell$, with $g(x_j)=0$ and $x_j\notin U$ for every $j\ne\ell$,
	where $U$ is defined in Part~\ref{cond:fa-switch}; and
	that Assumption~\ref{assump:fixed-action-upper-gap} holds at each $x_\ell$
	with the same $\Delta$ and constant $C_{\rm up}$. Then, for any fixed
	$\alpha\in(0,\tfrac12)$ and any horizon satisfying
	\eqref{eq:fa-horizon} for which some $\Lmax$ satisfies
	\eqref{eq:fixed-action-Lmax-condition} and $s\,n_0\le T$, with $n_0$ as in
	\eqref{eq:fixed-action-n0},
	\begin{equation}
		\inf_{\cA,\CI_\alpha}
		\sup_{f\in\cF}
		\sqrt{\cR_f(\cA)}
		\cdot
		\Len_f\big(\CI_\alpha(\cA,\T)\big)
		\asymp_s
		\sigma\sqrt{\Delta},
		\label{eq:sparse-fixed-action-rate}
	\end{equation}
	where $\asymp_s$ denotes equality up to constants depending only on $s$, $C_{\rm up}$, and the confidence level.
\end{Corollary}

Corollary~\ref{cor:sparse-fixed-action-functional} shows that learning a linear
functional of a constant number of actions is no harder than learning at a single action,
up to constants depending on $s$. To establish the lower bound, it suffices to perturb the target
action with the largest absolute loading: since $\|\xi\|_2=1$, this loading is at least
$s^{-1/2}$, and the disjoint-support condition ensures that the perturbation
leaves the other target actions unchanged. When it comes to the upper bound, all $s$
target actions are sampled in the exploration phase. In both cases, the
constants depend on $s$, which is assumed to be a fixed constant.
When $s$ is allowed to grow, however,
this dependence on $s$ can no longer be ignored, and the corresponding rate depends on how the
values of $\xi$ are matched with the gaps of the target actions.
This property manifests itself in the $K$-armed
bandit example in the next section.

\section{Optimal Regret--Inference Tradeoff in \texorpdfstring{$K$}{K}-Armed Bandits}
\label{sec:mab}

In this section, we consider linear functionals of the form $\T_\xi(\mu)=\langle \xi,\mu\rangle$
in $K$-armed bandits, where $\cX=\{e_1,\ldots,e_K\}$ and
$f_\mu(e_i)=\mu_i$; as in Section~\ref{sec:two-arm}, the unknown means satisfy $\mu\in[0,1]^K$. Notable examples include treatment contrasts and
weighted averages of arm means. Unlike in the two-armed case, the loading
may be distributed across several suboptimal arms with different gaps. We
therefore ask how the optimal product
$\sqrt{\cR_\mu(\cA)}\cdot
\Len_\mu(\CI_\alpha(\cA,\T_\xi))
$
depends on the interplay between the loading and the gaps.

Whether the loading \(\xi\) is available to the policy before sampling plays
a crucial role here. When it is available, the optimal allocation depends jointly
on the loading and the gaps (Section~\ref{subsec:mab-fixed-direction}).
When it is not, performance is instead measured by the worst expected
interval length over unit directions
(Section~\ref{subsec:mab-uniform-direction}). We state our main results for
both settings below.

\subsection{Fixed-direction inference}
\label{subsec:mab-fixed-direction}

Fix a loading $\xi\in\R^K$ with $\|\xi\|_2=1$, known to the policy before
sampling. Our goal is to characterize the regret--inference tradeoff as a function of
the loading and the gaps. In contrast with fixed-action evaluation, the
loading may spread over many arms, and the answer depends on how its entries
are matched with the gaps.

\paragraph{Lower bound.}
Since a single gap no longer describes the instance, we state the lower bound
over a class of instances whose ordered gaps are fixed up to constant
factors, while the labeling of the arms is arbitrary.

\begin{Theorem}[Instance-dependent regret--inference lower bound for a fixed direction]
	\label{thm:mab-inst-dep-lb-a}
	Fix $\alpha\in(0,\tfrac12)$ and a loading $\xi\in\R^K$ with
	$\|\xi\|_2=1$, and let
	$|\xi|_{(1)}\le|\xi|_{(2)}\le\cdots\le|\xi|_{(K)}$ denote the ordered
	absolute values of its entries. Fix gap levels
	$0<\Delta_1\le\Delta_2\le\cdots\le\Delta_{K-1}\le4/9$ and define the gap class
	\begin{align}
	\cP\big(\{\Delta_k\}_{k=1}^{K-1}\big)
	=
	\Big\{
	\mu\in[0,1]^K:
	\tfrac12\Delta_k\le\mu_{(1)}-\mu_{(k+1)}\le2\Delta_k,\quad
	k=1,\ldots,K-1
	\Big\},
	\end{align}
	where $\mu_{(1)}\ge\cdots\ge\mu_{(K)}$ are the ordered arm means. Suppose
	$T\ge C_0\sigma^2/\Delta_1^2$ for a sufficiently large universal constant
	$C_0>0$. Then
	\begin{equation}
		\inf_{\cA,\CI_\alpha}
		\sup_{\mu\in\cP(\{\Delta_k\}_{k=1}^{K-1})}
		\sqrt{\cR_\mu(\cA)}\cdot
		\Len_\mu\big(\CI_\alpha(\cA,\T_\xi)\big)
		\;\gtrsim\;
		\sigma\sum_{k=1}^{K-1}|\xi|_{(k+1)}\sqrt{\Delta_k}.
		\label{eq:mab-fixed-dir-lb}
	\end{equation}
\end{Theorem}

In words, Theorem~\ref{thm:mab-inst-dep-lb-a} demonstrates that the regret--inference lower bound is governed by the geometry of $\mu$ and the loading vector $\xi$.
In particular, each suboptimal arm contributes to the lower bound by an amount equal to
its loading times the square root of its gap.
Moreover, since the class
contains every labeling of the arms, the least favorable instance pairs the
largest loadings with the largest gaps. The smallest loading is assigned to the optimal arm and hence does not enter the sum, since sampling that arm incurs no regret. For $K=2$, the bound is
$\sigma\max\{|\xi_1|,|\xi_2|\}\sqrt{\Delta_1}\asymp
\sigma\sqrt{\Delta_1}$, recovering the two-armed rate.

\paragraph{Proof ideas.}
The proof applies Theorem~\ref{thm:minimax-master} with two base instances.
At the first base instance $\mu$, the optimal arm $i^\star$ carries the
smallest loading, and each suboptimal arm $j_k$ carries $|\xi|_{(k+1)}$ and has
gap $\Delta_k$.
A perturbation of a single arm would capture only one term of
the sum in \eqref{eq:mab-fixed-dir-lb}. We therefore perturb all suboptimal
arms simultaneously, each by the largest amount compatible with unit price,
and take $\cG=\{g\}$ with
$g=\sum_{k=1}^{K-1}\mathrm{sgn}(\xi_{j_k})\sqrt{\Delta_k}\,e_{j_k}$. Then
$g(e_{j_k})^2=\Delta_k=r_{\mu}(e_{j_k})$ for every $k$, so that
$\kappa_{\mu}(\cG)=1$. This gives
$\Lambda(\cG)=\sum_{k}|\xi|_{(k+1)}\sqrt{\Delta_k}$; see Figure~\ref{fig:fixed-direction-vector-geometry} and Step~1 of the proof in Appendix~\ref{app:proof-mab-inst-dep-lb-a}. The second base instance $\mu'$ raises only the smallest-gap arm $j_1$ above $i^\star$, so that $j_1$ becomes optimal. Perturbing the arms that are suboptimal under $\mu'$ in the same way gives a family whose coefficient is at least $\sqrt3/4$ times that at $\mu$ (Step~2). Moreover, a policy whose regret at $\mu$ is below the floor rarely pulls $j_1$, so it cannot tell $\mu$ from $\mu'$, and it pays regret of order $\Delta_1T$ at $\mu'$, where $j_1$ is optimal; this verifies the regret condition \eqref{eq:multi-base-regret-condition}. Theorem~\ref{thm:minimax-master} then
applies with $J=2$.

\begin{figure}[t]
	\centering
	\begin{tikzpicture}[scale=1.13,>=stealth]

		\def\dotsize{1.55pt}

		\node[font=\bfseries] at (4.35,4.70)
		{Geometry of the fixed-direction least favorable instances};

		\draw[->, thick] (0,0) -- (7.65,0) node[right] {Arms};
		\draw[->, thick] (0,0) -- (0,4.2) node[above] {Mean};

		\def\yopt{3.25}
		\def\xopt{0.85}
		\def\xone{2.05}
		\def\xtwo{3.20}
		\def\xthree{4.35}
		\def\xfour{5.50}
		\def\xfive{6.65}
		\def\yone{2.78}
		\def\ytwo{2.43}
		\def\ythree{1.92}
		\def\yfour{1.48}
		\def\yfive{1.05}

		\filldraw[black] (0.55,3.78) circle (\dotsize);
		\node[right, font=\scriptsize] at (0.68,3.78) {base instance $\mu$};

		\filldraw[red] (0.55,3.55) circle (\dotsize);
		\node[right, font=\scriptsize, red] at (0.68,3.55)
		{perturbed instance $\mu_\phi=\mu+\phi g$};

		\draw[dashed] (0.20,\yopt) -- (7.35,\yopt);
		\node[left] at (0.20,\yopt) {$\mu_{i^\star}$};

		\foreach \x/\y/\lab in {
			\xopt/\yopt/$i^\star$,
			\xone/\yone/$j_1$,
			\xtwo/\ytwo/$j_2$,
			\xthree/\ythree/$j_3$,
			\xfour/\yfour/$j_4$,
			\xfive/\yfive/$j_5$
		}{
			\filldraw[black] (\x,\y) circle (\dotsize);
			\node[below] at (\x,0) {\lab};
		}

		\draw[<->] (\xone+0.22,\yone) -- (\xone+0.22,\yopt);
		\node[right] at (\xone+0.22,{(\yone+\yopt)/2}) {$\Delta_1$};

		\draw[<->] (\xtwo+0.22,\ytwo) -- (\xtwo+0.22,\yopt);
		\node[right] at (\xtwo+0.22,{(\ytwo+\yopt)/2}) {$\Delta_2$};

		\draw[<->] (\xthree+0.22,\ythree) -- (\xthree+0.22,\yopt);
		\node[right] at (\xthree+0.22,{(\ythree+\yopt)/2}) {$\Delta_3$};

		\draw[<->] (\xfour+0.22,\yfour) -- (\xfour+0.22,\yopt);
		\node[right] at (\xfour+0.22,{(\yfour+\yopt)/2}) {$\Delta_4$};

		\draw[<->] (\xfive+0.22,\yfive) -- (\xfive+0.22,\yopt);
		\node[right] at (\xfive+0.22,{(\yfive+\yopt)/2}) {$\Delta_5$};

		\draw[->, very thick, red] (\xone,\yone) -- (\xone,{ \yone+0.32});
		\filldraw[red] (\xone,{ \yone+0.32}) circle (\dotsize);

		\draw[->, very thick, red] (\xtwo,\ytwo) -- (\xtwo,{ \ytwo+0.42});
		\filldraw[red] (\xtwo,{ \ytwo+0.42}) circle (\dotsize);

		\draw[->, very thick, red] (\xthree,\ythree) -- (\xthree,{ \ythree+0.55});
		\filldraw[red] (\xthree,{ \ythree+0.55}) circle (\dotsize);

		\draw[->, very thick, red] (\xfour,\yfour) -- (\xfour,{ \yfour+0.68});
		\filldraw[red] (\xfour,{ \yfour+0.68}) circle (\dotsize);

		\draw[->, very thick, red] (\xfive,\yfive) -- (\xfive,{ \yfive+0.82});
		\filldraw[red] (\xfive,{ \yfive+0.82}) circle (\dotsize);

		\node[red, align=center, font=\small] at (6.18,3.82)
		{$\phi g_{j_k}
			=
			\phi\,\mathrm{sgn}(\xi_{j_k})\sqrt{\Delta_k}$};

		\node[align=left, font=\small] at (2.50,1.62)
		{
			\(\displaystyle
			|\T_\xi(\mu_\phi)-\T_\xi(\mu)|
			=
			\phi|\langle \xi,g\rangle|
			\)\\[-1pt]
			\(\displaystyle
			\hspace{0.40cm}
			=
			\phi
			\sum_{k=1}^{K-1}
			|\xi|_{(k+1)}\sqrt{\Delta_k}.
			\)
		};

		\node[align=left, font=\scriptsize] at (2.20,0.78)
		{projection onto $\xi$};

		\node[align=center, font=\small] at (3.95,-0.75)
		{$|\xi_{i^\star}|=|\xi|_{(1)},\qquad
			|\xi_{j_k}|=|\xi|_{(k+1)}$};

	\end{tikzpicture}
	\caption{Base instance $\mu$ (black) and perturbed instance
		$\mu+\phi g$ (red) in the fixed-direction lower bound. The optimal arm
		carries the smallest loading, and each suboptimal arm $j_k$ is moved by
		$\phi\,\mathrm{sgn}(\xi_{j_k})\sqrt{\Delta_k}$.}
	\label{fig:fixed-direction-vector-geometry}
\end{figure}
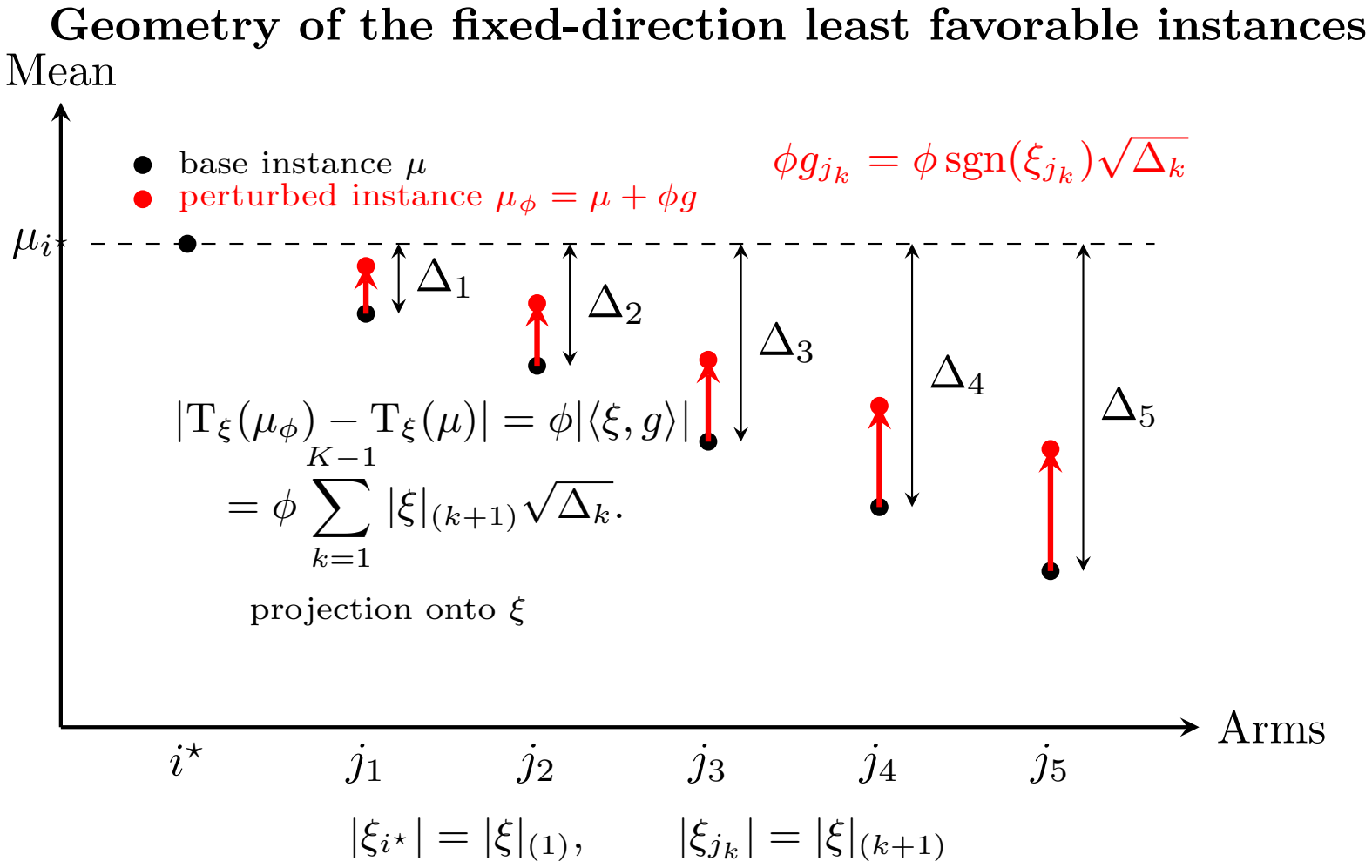

\paragraph{Upper bound construction.}
We now construct a procedure that attains the rate of
Theorem~\ref{thm:mab-inst-dep-lb-a}. In view of the lower bound, the
exploration must be allocated according to both the loading and the gaps. To
make this precise, let $i^\star$ be the optimal arm and $j_k$ the suboptimal
arm with gap $\Delta_k$, and set $\bar\Delta_{j_k}=\Delta_k$ and
$\bar\Delta_{i^\star}=\Delta_1$. Define
\begin{equation}
	S_+(\xi,\Delta)
	=
	\sum_{i=1}^{K}|\xi_i|\sqrt{\bar\Delta_i}
	=
	|\xi_{i^\star}|\sqrt{\Delta_1}
	+\sum_{k=1}^{K-1}|\xi_{j_k}|\sqrt{\Delta_k},
	\qquad
	W_+(\xi,\Delta)
	=
	\sum_{i=1}^{K}\frac{|\xi_i|}{\sqrt{\bar\Delta_i}} .
	\label{eq:Splus-Wplus}
\end{equation}
Suppose first that the gaps are known, and sample each arm $i$ a fixed number $n_i$ of times. The Wald interval for $\T_\xi(\mu)$ has length $2z_{1-\alpha/2}\sigma(\sum_i\xi_i^2/n_i)^{1/2}$, while each pull of arm $i$ costs regret $\bar\Delta_i$. The allocation with the smallest regret among those achieving length at most $\Lmax$ solves
\begin{equation*}
	\min_{n_1,\ldots,n_K}\ \sum_{i=1}^K n_i\bar\Delta_i
	\quad\text{subject to}\quad
	\sum_{i=1}^K\frac{\xi_i^2}{n_i}\le\frac{\Lmax^2}{4z_{1-\alpha/2}^2\sigma^2},
\end{equation*}
whose solution is $n_i\propto|\xi_i|/\sqrt{\bar\Delta_i}$, with regret
$4z_{1-\alpha/2}^2\sigma^2S_+^2(\xi,\Delta)/\Lmax^2$ and total sample size
$4z_{1-\alpha/2}^2\sigma^2W_+(\xi,\Delta)S_+(\xi,\Delta)/\Lmax^2$.
Thus $S_+^2$ governs the regret of this known-gap allocation, and $W_+S_+$ its total sample size. This is a benchmark for design, not for inference when the exact labeled gaps are known: in that case a zero-sum contrast could already be determined from the gaps. In practice, the gaps are unknown.
Algorithm~\ref{alg:resolved-gap-weighted-ci-stopping} therefore first estimates them by successive elimination, until every gap is known up to a constant factor (Phase~I), then samples each arm according to the same allocation with the estimated gaps (Phase~II), and finally runs UCB (Phase~III). The interval is computed from
the Phase~II samples only. Since the Phase~II sample sizes are fixed once
Phase~I is completed, the adaptivity of Phases~I and~III does not affect
coverage.

\begin{algorithm}[h!]
	\caption{Gap-Adaptive $\xi$-Weighted Exploration for Fixed-Direction Inference}
	\label{alg:resolved-gap-weighted-ci-stopping}
	\begin{algorithmic}[1]
		\STATE \textbf{Input:} $K,T,\sigma,\xi,\alpha,\Lmax$; set $\delta=T^{-2}$.
		\STATE Initialize $N_i,\widehat\mu_i,\widehat\mu_i^{\exp}\leftarrow0$
		for all $i\in[K]$, and pull each arm once.
		\STATE \textbf{Phase I: certified gap estimation.}
		\STATE Set $\cS\leftarrow[K]$.
		\WHILE{$|\cS|>1$ \textbf{and} fewer than $T$ rounds have been used}
		\STATE Pull $A_t\in\argmin_{i\in\cS}N_i$; observe $Y_t$; update
		$N_{A_t},\widehat\mu_{A_t}$.
		\STATE Set ${\rm rad}_i=\sigma\sqrt{2\log(2KT/\delta)/N_i}$ for $i\in\cS$, and
		$\widehat i_t\in\argmax_{\ell\in\cS}\{\widehat\mu_\ell-{\rm rad}_\ell\}$.
		\FOR{each $i\in\cS\setminus\{\widehat i_t\}$}
		\STATE Set $\underline\Delta_i=\widehat\mu_{\widehat i_t}
		-{\rm rad}_{\widehat i_t}-\widehat\mu_i-{\rm rad}_i$.
		\IF{$\underline\Delta_i>0$ and ${\rm rad}_i\le\underline\Delta_i/5$}
		\STATE Store $\bar\mu_i\leftarrow\widehat\mu_i$ and eliminate $i$ from $\cS$.
		\ENDIF
		\ENDFOR
		\ENDWHILE
		\IF{$|\cS|>1$}
		\STATE (The horizon was exhausted before the gaps were certified.)
		Report the fallback interval $\CI_\alpha=[-\|\xi\|_1,\|\xi\|_1]$ and
		stop.
		\ENDIF
		\STATE Let $\widehat i$ be the surviving arm; store
		$\bar\mu_{\widehat i}\leftarrow\widehat\mu_{\widehat i}$; set
		$\widehat\Delta_i=\bar\mu_{\widehat i}-\bar\mu_i$ for $i\ne\widehat i$,
		$\widehat\Delta_{\min}=\min_{i\ne\widehat i}\widehat\Delta_i$, $\widetilde\Delta_i=\widehat\Delta_i$ for $i\ne\widehat i$, and $\widetilde\Delta_{\widehat i}=\widehat\Delta_{\min}$.
		\STATE \textbf{Phase II: closed-form $\xi$-weighted exploration.}

		\STATE Set
		$\widetilde S=\sum_{\ell}|\xi_\ell|\sqrt{\widetilde\Delta_\ell}$ and $		n_i
		=
		\bigg\lceil
		\frac{4z_{1-\alpha/2}^2\sigma^2}{\Lmax^2}\,
		\widetilde S\,
		\frac{|\xi_i|}{\sqrt{\widetilde\Delta_i}}
		\bigg\rceil\,\idc\{\xi_i\ne0\},
		\qquad i\in[K]. $
		\IF{$\widehat\Delta_{\min}\le0$, or fewer than $\sum_i n_i$ rounds remain}
		\STATE Report the fallback interval $\CI_\alpha=[-\|\xi\|_1,\|\xi\|_1]$ and go
		to Phase III.
		\ENDIF
		\STATE Pull each arm $i$ exactly $n_i$ times (in any fixed order); form
		$\widehat\mu_i^{\exp}$ from these samples only, and report $\widehat\T_\xi=\sum_{i:\xi_i\ne0}\xi_i\widehat\mu_i^{\exp}$ and $\CI_\alpha=[\widehat\T_\xi\pm z_{1-\alpha/2}\sigma(\sum_{i:\xi_i\ne0}\xi_i^2/n_i)^{1/2}]$.
		\STATE \textbf{Phase III: regret control.}

		\STATE For all remaining rounds, pull
		$A_t\in\argmax_i\{\widehat\mu_i+\sigma\sqrt{4\log T/N_i}\}$ using all past
		samples.
	\end{algorithmic}
\end{algorithm}

The horizon must be long enough both to estimate the gaps and to collect the samples of the known-gap allocation. To this end, let $n_k^\circ=\lceil162\sigma^2\log(2KT^3)/\Delta_k^2\rceil+1$ denote the number of pulls after which the gap of arm $j_k$ can be estimated up to a constant factor, $k=1,\ldots,K-1$, and impose the horizon condition
\begin{equation}
	T
	\;\ge\;
	\frac{4\sqrt3\,z_{1-\alpha/2}^2\sigma^2\,W_+(\xi,\Delta)S_+(\xi,\Delta)}
	{\Lmax^2}
	\;+\;
	2\sum_{k=1}^{K-1}n_k^\circ
	\;+\;
	K+1 .
	\label{eq:horizon-condition-fixed-direction}
\end{equation}

Under this condition, the following theorem shows that the procedure is valid
and that its regret is within a constant factor of the regret of the known-gap allocation, up to the cost of estimating the gaps.

\begin{Theorem}[Gap-adaptive fixed-direction inference]
	\label{thm:adaptive-ci-stopping-arm-floor}
	Consider a $K$-armed Gaussian bandit with $\mu\in[0,1]^K$ and a unique
	optimal arm. Fix $\xi\in\R^K$ with $\|\xi\|_2=1$ and
	$\alpha\in(0,\tfrac12)$, and run
	Algorithm~\ref{alg:resolved-gap-weighted-ci-stopping} under the horizon
	condition \eqref{eq:horizon-condition-fixed-direction}. Then:
	\begin{enumerate}
		\item[(i)] \emph{(Coverage and length)} The reported interval has
		coverage at least $1-\alpha$, and $\Len_\mu(\CI_\alpha(\cA,\T_\xi))\le\Lmax+2\sqrt K\,T^{-2}$.
		\item[(ii)] \emph{(Regret)}
		\begin{equation}
			\cR_\mu(\cA)
			\;\le\;
			\frac{4\sqrt3\,z_{1-\alpha/2}^2\sigma^2S_+^2(\xi,\Delta)}
			{\Lmax^2}
			\;+\;
			178\sum_{k=1}^{K-1}\frac{\sigma^2\log(2KT^3)}{\Delta_k}
			\;+\;
			6K\Delta_{K-1}.
			\label{eq:fixed-dir-regret-explicit}
		\end{equation}
		\item[(iii)] \emph{(Tradeoff)} If, in addition, $T\Lmax\ge34$ and
		\begin{equation}
			\frac{z_{1-\alpha/2}^2\sigma^2S_+^2(\xi,\Delta)}{\Lmax^2}
			\;\ge\;
			178\sum_{k=1}^{K-1}\frac{\sigma^2\log(2KT^3)}{\Delta_k}
			+6K\Delta_{K-1},
			\label{eq:fixed-dir-domination}
		\end{equation}
		then $\cR_\mu(\cA)\le 8z_{1-\alpha/2}^2\sigma^2S_+^2(\xi,\Delta)/\Lmax^2$
		and $\sqrt{\cR_\mu(\cA)}\cdot\Len_\mu(\CI_\alpha(\cA,\T_\xi))\le3z_{1-\alpha/2}\sigma S_+(\xi,\Delta)$.
	\end{enumerate}
\end{Theorem}

Theorem~\ref{thm:adaptive-ci-stopping-arm-floor} shows that the cost of not
knowing the gaps is additive and of the order of the UCB regret; it is
therefore negligible under \eqref{eq:fixed-dir-domination}. The proof follows
the three phases of Algorithm~\ref{alg:resolved-gap-weighted-ci-stopping}. On
a high-probability event, Phase~I eliminates arm $j_k$ after at most
$n_k^\circ$ pulls and returns gap estimates
$\widetilde\Delta_i\in(\tfrac12\bar\Delta_i,\tfrac32\bar\Delta_i)$; this
accounts for the second term in \eqref{eq:fixed-dir-regret-explicit}. Since
the Phase~II sample sizes are functions of the Phase~I data only, the
estimator $\widehat\T_\xi$ is exactly Gaussian with known variance
conditionally on Phase~I, which gives coverage. Moreover, because the gap
estimates are accurate up to a factor of two, the allocation with estimated gaps is within a constant factor of the known-gap allocation, and so is its regret.
Finally, the UCB regret of Phase~III is also absorbed into the second term.

\paragraph{Attainable precision.}
The two conditions in \eqref{eq:fixed-dir-domination} play different roles.
The first requires the regret of exploration to dominate the cost of estimating the gaps, while the second excludes lengths below order $T^{-1}$. In
addition, the horizon condition \eqref{eq:horizon-condition-fixed-direction}
involves the total sample size of the known-gap allocation, which is controlled by $W_+S_+$. By the
Cauchy--Schwarz inequality, $1\le W_+S_+\le K\sqrt{\Delta_{K-1}/\Delta_1}$. In
particular, for homogeneous gaps $W_+S_+=\|\xi\|_1^2\le K$, so this sample size is at most of the order $Kz_{1-\alpha/2}^2\sigma^2/\Lmax^2$
required in uniformly valid inference.

It remains to compare the upper bound with
Theorem~\ref{thm:mab-inst-dep-lb-a}. The quantity $S_+$ includes the loading
on the optimal arm, which does not appear in the lower bound.
The next result controls this extra term and the variation of the gaps
within $\cP(\{\Delta_k\})$.

\begin{Proposition}
	\label{prop:fixed-dir-matching}
	Write $S(\xi,\Delta)=\sum_{k=1}^{K-1}|\xi|_{(k+1)}\sqrt{\Delta_k}$.
		For $\mu\in\cP(\{\Delta_k\})$, let
	$D_k=\mu_{(1)}-\mu_{(k+1)}$ be its actual ordered gaps, with
	$S_+(\xi,D)$ evaluated using its labeling. Then
	$S_+(\xi,D)\le2\sqrt2\,S(\xi,\Delta)$.
	If one target $\Lmax$ satisfies
	\eqref{eq:horizon-condition-fixed-direction} and
	\eqref{eq:fixed-dir-domination} at every $\mu\in\cP(\{\Delta_k\})$,
	using its actual gaps and labeling, then
	Algorithm~\ref{alg:resolved-gap-weighted-ci-stopping} run with that target
	is valid over the class and satisfies
	\begin{equation*}
		\sup_{\mu\in\cP(\{\Delta_k\})}\;
		\sqrt{\cR_\mu(\cA)}\cdot
		\Len_\mu\big(\CI_\alpha(\cA,\T_\xi)\big)
		\;\le\;
		6\sqrt2\,z_{1-\alpha/2}\,\sigma S(\xi,\Delta).
	\end{equation*}
\end{Proposition}

\paragraph{Implications.}
When the class-wide length window is nonempty,
Theorem~\ref{thm:mab-inst-dep-lb-a} and
Proposition~\ref{prop:fixed-dir-matching} match on the full gap class
$\cP(\{\Delta_k\})$, at rate $\sigma S(\xi,\Delta)$ for fixed $\alpha$,
subject to the lower bound's horizon condition.
The class-wide window is a condition for the analysis: the procedure
estimates the gaps and does not use the nominal or actual gaps as inputs.
When the loading is known in advance,
the optimal allocation reflects both objectives: it increases with $|\xi_i|$
and decreases with $\sqrt{\bar\Delta_i}$. In contrast, in UCB-based inference
\citep{khamaru2024inference}, the allocation is determined by the gaps alone
and ignores the loading. For example, with three arms, gaps $1/100$ and
$1/4$, and a contrast between the two suboptimal arms, an allocation by gaps
alone gives an interval about $4$ times longer than the contrast-specific
allocation at the same exploration regret
(Appendix~\ref{app:heterogeneous-example}). Methods based on inverse-propensity weighting
\citep{hadad2021confidence,zhan2021offpolicy} provide valid intervals for a
given sampling rule but do not choose it; we return to this point in
Section~\ref{sec:discuss}.

The allocation in this subsection exploits information supplied before the experiment: which arms enter the contrast and with what weights. If the loading is not supplied, the design cannot concentrate precision in that way.

\subsection{Uniformly valid inference}
\label{subsec:mab-uniform-direction}

We now turn to the case in which the loading is not available to the sampling
policy. This is the relevant setting when several contrasts are to be reported
from a single experiment. Formally, the policy collects data without access to
$\xi$, and the interval procedure is required to be valid for every fixed $\xi\in\bbS^{K-1}$, that is, $\PP_{\mu,\cA}(\T_\xi(\mu)\in\CI_\alpha(\cA,\T_\xi))\ge1-\alpha$ for all $\mu\in\cP(\{\Delta_k\}_{k=1}^{K-1})$ and $\xi\in\bbS^{K-1}$.
We refer to this setting as \emph{uniformly valid inference}: coverage is
guaranteed uniformly over unit loadings, but for each loading separately, so
the guarantee does not cover loadings selected after inspecting the data. Accordingly, performance is measured by the worst
interval length over $\xi\in\bbS^{K-1}$, and the goal is to characterize the
optimal order of
$\sqrt{\cR_\mu(\cA)}\cdot\sup_{\xi}\Len_\mu(\CI_\alpha(\cA,\T_\xi))$.

\paragraph{Lower bound.}
Since the interval must be short in every direction, the fixed-direction
bound of Theorem~\ref{thm:mab-inst-dep-lb-a} applies to each unit loading.
Maximizing it over $\xi\in\bbS^{K-1}$ gives the following result.

\begin{Theorem}[Regret--inference lower bound for uniformly valid inference in $K$-armed bandits]
	\label{thm:mab-uniform-dir-lb}
	Fix $\alpha\in(0,\tfrac12)$ and gap levels
	$0<\Delta_1\le\cdots\le\Delta_{K-1}\le4/9$, and suppose
	$T\ge C_0\sigma^2/\Delta_1^2$ with $C_0$ the universal constant of
	Theorem~\ref{thm:mab-inst-dep-lb-a}. Then
	\begin{equation}
		\inf_{\cA,\CI_\alpha}
		\sup_{\xi\in\bbS^{K-1}}
		\sup_{\mu\in\cP(\{\Delta_k\}_{k=1}^{K-1})}
		\sqrt{\cR_\mu(\cA)}
		\cdot
		\Len_\mu\big(\CI_\alpha(\cA,\T_\xi)\big)
		\gtrsim
		\sigma
		\sqrt{\sum_{k=1}^{K-1}\Delta_k}.
		\label{eq:mab-uniform-dir-lb}
	\end{equation}
\end{Theorem}

Theorem~\ref{thm:mab-uniform-dir-lb} shows that, when the inference direction is
allowed to be chosen adversarially, the gaps enter the lower bound only through their sum. In
particular, the bound no longer depends on how the loading is matched with
the gaps.

\paragraph{Upper bound construction.}
Without access to $\xi$, the length of the Wald interval in the worst
direction is determined by the least-sampled arm. Hence, among all the designs that
achieve a prescribed worst-case length, the cheapest in regret samples every
arm equally often. Accordingly, Algorithm~\ref{alg:mab-balanced-uniform-dir}
samples every arm $n_0=\lceil4z_{1-\alpha/2}^2\sigma^2/\Lmax^2\rceil$ times,
forms the interval for any queried $\xi$ from these samples, and runs UCB for
the remaining rounds.

\begin{algorithm}[h!]
	\caption{Balanced Exploration and UCB for Uniformly Valid Inference}
	\label{alg:mab-balanced-uniform-dir}
	\begin{algorithmic}[1]
		\STATE \textbf{Input:} $K,T,\sigma,\alpha,\Lmax$.
		\STATE Set $n_0=\big\lceil 4z_{1-\alpha/2}^2\sigma^2/\Lmax^2\big\rceil$.
		\STATE Initialize
		$N_i,\widehat\mu_i,N_i^{\exp},\widehat\mu_i^{\exp}\leftarrow0$ for all
		$i\in[K]$.
		\STATE \textbf{Phase I: balanced exploration.}
		\WHILE{$\min_{i\in[K]}N_i^{\exp}<n_0$}
		\STATE Pull $A_t\in\argmin_{i\in[K]}N_i^{\exp}$; observe $Y_t$; update
		$N_{A_t},\widehat\mu_{A_t},N_{A_t}^{\exp},\widehat\mu_{A_t}^{\exp}$.
		\ENDWHILE
		\STATE \textbf{Phase II: regret control.}
		\FOR{remaining rounds $t$}
		\STATE Pull
		$\displaystyle
		A_t\in\argmax_{i\in[K]}
		\bigg\{\widehat\mu_i+\sigma\sqrt{\frac{4\log T}{N_i}}\bigg\}$;
		observe $Y_t$ and update $N_{A_t},\widehat\mu_{A_t}$.
		\ENDFOR
		\STATE \textbf{Output:} for any queried $\xi\in\bbS^{K-1}$, $\widehat\T_\xi=\sum_{i=1}^K\xi_i\widehat\mu_i^{\exp}$ and $\CI_\alpha(\xi)=[\widehat\T_\xi\pm z_{1-\alpha/2}\sigma(\sum_{i=1}^K\xi_i^2/N_i^{\exp})^{1/2}]$.
	\end{algorithmic}
\end{algorithm}

The following theorem shows that this balanced design attains the lower bound
of Theorem~\ref{thm:mab-uniform-dir-lb}.

\begin{Theorem}[Upper bound for uniformly valid inference]
	\label{thm:any-direction-upper-mab}
	Consider a $K$-armed Gaussian bandit with a unique optimal arm $i^\star$,
	and let $j_k$ denote the suboptimal arm with gap
	$\Delta_k=\mu_{i^\star}-\mu_{j_k}$, ordered so that
	$0<\Delta_1\le\cdots\le\Delta_{K-1}$. Fix $\alpha\in(0,\tfrac12)$, let
	$n_0=\lceil 4z_{1-\alpha/2}^2\sigma^2/\Lmax^2\rceil$, and suppose
	$T\ge Kn_0$. Run Algorithm~\ref{alg:mab-balanced-uniform-dir}. Then:
	\begin{enumerate}
		\item[(i)] \emph{(Coverage and length)} For every fixed
		$\xi\in\bbS^{K-1}$, $\CI_\alpha(\xi)$ has coverage exactly
		$1-\alpha$, and its length is deterministic and uniform in $\xi$: $\sup_{\xi\in\bbS^{K-1}}\Len_\mu(\CI_\alpha(\xi))=2z_{1-\alpha/2}\sigma/\sqrt{n_0}\le\Lmax$.
		\item[(ii)] \emph{(Regret)} The expected regret satisfies
		\begin{equation}
			\cR_\mu(\cA)
			\;\le\;
			\frac{4z_{1-\alpha/2}^2\sigma^2}{\Lmax^2}
			\sum_{k=1}^{K-1}\Delta_k
			\;+\;
			16\sum_{k=1}^{K-1}\frac{\sigma^2\log T}{\Delta_k}
			\;+\;
			3K\Delta_{K-1}.
			\label{eq:mab-uniform-ub-regret}
		\end{equation}
		\item[(iii)] \emph{(Tradeoff)} If, in addition,
		\begin{equation}
			\frac{z_{1-\alpha/2}^2\sigma^2}{\Lmax^2}
			\sum_{k=1}^{K-1}\Delta_k
			\;\ge\;
			16\sum_{k=1}^{K-1}\frac{\sigma^2\log T}{\Delta_k}
			+3K\Delta_{K-1},
			\label{eq:mab-uniform-ub-Lmax-cond}
		\end{equation}
		then $\sqrt{\cR_\mu(\cA)}\cdot\sup_{\xi\in\bbS^{K-1}}\Len_\mu(\CI_\alpha(\xi))\le3z_{1-\alpha/2}\sigma(\sum_{k=1}^{K-1}\Delta_k)^{1/2}$.
	\end{enumerate}

\end{Theorem}

The proof parallels that of Theorem~\ref{thm:two-arm-balanced-ub}. Every arm
receives $n_0$ exploration samples, so the variance of $\widehat\T_\xi$ is
$\sigma^2\|\xi\|_2^2/n_0=\sigma^2/n_0$ for each unit $\xi$, and the regret of
exploration is $n_0\sum_{k}\Delta_k$. The UCB phase contributes the second
term in \eqref{eq:mab-uniform-ub-regret}, and
\eqref{eq:mab-uniform-ub-Lmax-cond} ensures that it is dominated by the first.

Together, Theorems~\ref{thm:mab-uniform-dir-lb}
and~\ref{thm:any-direction-upper-mab} give the rate
$\sigma(\sum_{k=1}^{K-1}\Delta_k)^{1/2}$, up to constants and the
confidence-level factor. Notably, the optimal design is balanced, in sharp
contrast with the fixed-direction case, where the allocation is tailored to
the loading. Moreover, the rate is dominated by the largest gaps in many cases: for
instance, when $\Delta_{K-1}\gtrsim (K-2)\Delta_{K-2}$, it is of the order
$\sigma\sqrt{\Delta_{K-1}}$ of the largest gap.

\paragraph{Comparison with asymptotic UCB inference.}
UCB allocates by reward gaps, not by inferential precision. To see the
difference, consider the fixed-instance, large-$T$ UCB benchmark
\citep[Theorem~3.2]{khamaru2024inference}. The typical pull count for
$j_k$ is of order $\sigma^2\log T/\Delta_k^2$. The largest Wald
length is governed by the least-sampled arm, giving the scale
$\Delta_{\max}/\sqrt{\log T}$, where $\Delta_{\max}=\Delta_{K-1}$.
Combining this with the UCB regret scale
$\sum_k\sigma^2\log T/\Delta_k$ gives the product benchmark below.
The comparison is about asymptotic scales, not finite-sample uniform
coverage or deterministic pull counts.
\begin{equation*}
	\sqrt{\cR_\mu(\cA_{\ucb})}
	\cdot
	\sup_{\xi\in \bbS^{K-1} }\Len_\mu(\CI_\alpha(\xi))
	\asymp
	\sigma\Delta_{\max}
	\sqrt{
		\sum_{k=1}^{K-1}
		\frac{1}{\Delta_k}
	}.
\end{equation*}
Since $\Delta_{\max}^2/\Delta_k\ge\Delta_k$ for each $k$, this
scale is at least the optimal product rate. For two arms the scales
coincide. With heterogeneous gaps, the regret can instead be driven
by arms close to optimal, whereas the widest interval concerns an arm
with a large gap that UCB rarely samples.

\paragraph{An instance-independent bound.}
Finally, we consider the worst case over the whole cube $[0,1]^K$. Since the
rate in Theorem~\ref{thm:mab-uniform-dir-lb} increases with the gaps, the
least favorable gaps are of constant order. Taking $\Delta_k\equiv\tfrac14$
gives the following $K$-armed counterpart of
Corollary~\ref{cor:two-arm-instance-indep}.

\begin{Corollary}[Instance-independent bound for $K$ arms]
	\label{cor:mab-instance-indep}
	Fix $\alpha\in(0,\tfrac12)$ and suppose $T\ge C_1\sigma^2$ for a
	sufficiently large universal constant $C_1>0$. Then
	\begin{equation}
		\inf_{\cA,\CI_\alpha}\
		\sup_{\xi\in\bbS^{K-1}}\
		\sup_{\mu\in[0,1]^K}
		\sqrt{\cR_\mu(\cA)}\cdot
		\Len_\mu\big(\CI_\alpha(\cA,\T_\xi)\big)
		\;\gtrsim\;
		\sigma\sqrt K .
		\label{eq:mab-instance-indep}
	\end{equation}
\end{Corollary}

Since the gap class is contained in $[0,1]^K$, the corollary follows from
Theorem~\ref{thm:mab-uniform-dir-lb} with $\Delta_k\equiv\tfrac14$; see
Appendix~\ref{app:proof-mab-instance-indep}. Notably, the least favorable gap scale differs from that of
instance-independent regret minimization: the worst case for regret alone
arises at gaps of order $\sqrt{K/T}$, whereas the product
$\sqrt{\cR}\cdot\Len$ is largest at gaps of constant order.

\section{Optimal Regret--Inference Tradeoff in Linear Bandits}
\label{sec:linear-bandits-sparsity}

In this section, we turn to linear bandits with a continuous action set.
Specifically, $\cX=\bbB_2^d$ and $f_\theta(x)=\langle x,\theta\rangle$ with
$\theta\in\Theta=\{\theta\in\R^d:\|\theta\|_2\le1\}$, so that at each round
\begin{equation}
	Y_t
	=
	\langle X_t,\theta\rangle+\varepsilon_t,
	\qquad
	\varepsilon_t\stackrel{\mathrm{i.i.d.}}{\sim}\cN(0,\sigma^2).
	\label{eq:linear-bandit-model}
\end{equation}
The optimal reward is $f_\theta^\star=\|\theta\|_2$, and the regret of a nonanticipating policy $\cA$ is $\cR_\theta(\cA)=\E_{\theta,\cA}\sum_{t=1}^T(\|\theta\|_2-\langle X_t,\theta\rangle)$.
For unit-order noise and in the regime where $d\sqrt T$ is below the
linear-in-$T$ bound, optimistic algorithms such as OFUL
(optimism in the face of uncertainty for linear bandits) attain the
minimax regret scale $d\sqrt T$ up to logarithmic factors
\citep{dani2008stochastic,rusmevichientong2010linearly,chu2011contextual,abbasi2011improved}.
Inference from adaptively collected linear data can be based on
debiasing \citep{deshpande2018accurate} or on the stability of a specified
bandit policy \citep{fan2025statistical}.
These works construct valid intervals for a given sampling rule; here, we instead aim to design a sampling strategy that is mindful of our inference goal while keeping the regret small.
For a fixed loading, the problem is analogous to the fixed-action evaluation of
Section~\ref{sec:fixed-action-eval}. We therefore focus on uniformly valid
inference: the target is $\T_\xi(\theta)=\langle\xi,\theta\rangle$, and the
interval is required to be valid for every fixed $\xi\in\bbS^{d-1}$.

\paragraph{Lower bound.}
In contrast with the finite-armed models, the unit ball contains actions
arbitrarily close to optimal, so there is no well-defined gap parameter.
The following result shows that the product is instead governed by the dimension of the problem.

\begin{Theorem}[Regret--inference lower bound for uniformly valid inference in linear bandits]
	\label{thm:linear-uniform-direction-lb}
	Consider the linear bandit model \eqref{eq:linear-bandit-model} with
	$\cX=\bbB_2^d$, $d\ge2$, and parameter class
	$\Theta=\{\theta:\|\theta\|_2\le1\}$. Fix $\alpha\in(0,\tfrac12)$ and
	suppose $T\ge C_0\sigma^2d$ for a sufficiently large universal constant
	$C_0$. Then, we have
	\begin{equation}
			\inf_{\cA,\CI_\alpha} \sup_{\xi\in\bbS^{d-1}}\
		\sup_{\theta\in\Theta}\
		\sqrt{\cR_\theta(\cA)}\cdot
		\Len_\theta\big(\CI_\alpha(\cA,\T_\xi)\big)
	\gtrsim
		(1-2\alpha)^2\,\sigma\sqrt d
		\label{eq:linear-lb-pointwise}
	\end{equation}
\end{Theorem}

Theorem~\ref{thm:linear-uniform-direction-lb} shows that the geometry of linear bandits is different from that of the $K$-armed bandits, and the regret--inference tradeoff is determined by the dimension rather than by reward gaps.

\paragraph{An optimal sampling procedure.}
On the unit ball, balanced exploration can use the coordinate axes.
Sampling each axis equally often makes the information matrix proportional
to the identity without a concentration event. Independent fair signs
make the mean action zero without changing that matrix. Let
$B_{\lin}(m)$ be a worst-case expected regret bound on $\Theta$ for a
linear-bandit policy run for $m$ rounds from scratch, with $B_{\lin}(0)=0$.

\begin{algorithm}[!hb]
	\caption{Balanced coordinate exploration for linear bandits}
	\label{alg:balanced-linucb-ci}
	\begin{algorithmic}[1]
		\STATE \textbf{Input:} $T,d,\sigma,\alpha,\Lmax$ and a regret-control policy.
		\STATE Set $q=\lceil4z_{1-\alpha/2}^2\sigma^2/\Lmax^2\rceil$ and $n_0=dq$.
		\STATE For each $j\in[d]$, play $s e_j$ a total of $q$ times, drawing a
		fresh independent fair sign $s\in\{-1,1\}$ at each pull.
		\STATE Set $\widehat\theta_j$ to the average of the $q$ signed rewards $sY$ on
		axis $j$. For each queried $\xi\in\bbS^{d-1}$, report
		$\CI_\alpha(\xi)=[\langle\xi,\widehat\theta\rangle\pm z_{1-\alpha/2}\sigma/\sqrt q]$.
		\STATE Run the regret-control policy for the remaining $T-n_0$ rounds.
	\end{algorithmic}
\end{algorithm}

\begin{Theorem}[Upper bound for uniformly valid inference in linear bandits]
	\label{thm:linear-balanced-upper}
	Consider \eqref{eq:linear-bandit-model} on $\cX=\bbB_2^d$ with
	$\Theta=\{\theta:\|\theta\|_2\le1\}$ and $\alpha\in(0,\tfrac12)$.
	Run Algorithm~\ref{alg:balanced-linucb-ci}, assuming $n_0\le T$.
	For every $\theta\in\Theta$ and each fixed $\xi\in\bbS^{d-1}$, the
	interval has exact coverage $1-\alpha$ and deterministic length at most $\Lmax$. Moreover,
	\begin{equation}
		\cR_\theta(\cA)
		\le n_0\|\theta\|_2+B_{\lin}(T-n_0)
		\le \frac{4z_{1-\alpha/2}^2\sigma^2d}{\Lmax^2}
		+d+B_{\lin}(T-n_0).
		\label{eq:linear-ub-regret}
	\end{equation}
	If, in addition,
	\begin{equation}
		d+B_{\lin}(T-n_0)
		\le \frac{z_{1-\alpha/2}^2\sigma^2d}{\Lmax^2},
		\label{eq:linear-ub-Lmax-cap}
	\end{equation}
	then $\sqrt{\cR_\theta(\cA)}\sup_{\xi\in\bbS^{d-1}}\Len_\theta(\CI_\alpha(\xi))
	\le\sqrt5\,z_{1-\alpha/2}\sigma\sqrt d$.
\end{Theorem}

The exact coverage comes from the Gaussian law of the signed exploration
rewards. The feasible short-length endpoint is governed by $dq\le T$.
The long-length endpoint for matching the product at a prescribed
length depends instead on the regret-control term. For example, if
$\sigma$ is bounded below by a positive constant and the regret-control
policy is OFUL \citep{abbasi2011improved}, one may take
$B_{\lin}(m)\lesssim d\sigma\sqrt m\log(em)$ for $m\ge1$.
Then \eqref{eq:linear-ub-Lmax-cap} holds when
$\Lmax$ is at most a sufficiently small constant multiple of
$z_{1-\alpha/2}\sqrt{\sigma}\,T^{-1/4}(\log(eT))^{-1/2}$, provided the
regret-control term used here dominates the rounding term $d$.

\paragraph{Implications.}
For the minimax product alone, full-horizon balanced exploration suffices.
When $T\ge d$, use $q=\lfloor T/d\rfloor$ and fill the remaining rounds
with mean-zero signed actions. This yields regret at most $T$ and product
at most $2\sqrt2\,z_{1-\alpha/2}\sigma\sqrt d$, since
$q\ge T/(2d)$. Theorem~\ref{thm:linear-uniform-direction-lb} matches this
rate when $T\ge C_0\sigma^2d$. It also implies that a policy with worst-case
regret at most $C_{\lin}d\sigma\sqrt T\log(eT)$ must have worst-case
expected length at least of order
$\sqrt{\sigma}\,T^{-1/4}(\log(eT))^{-1/2}$.
This is a worst-case bound over both instances and loadings for policies
that do not use the loading to choose the actions. Consequently, the interval lengths obtained by
\citet{fan2025statistical} for LinUCB, an optimistic algorithm of the same type
as OFUL, are optimal in their dependence on $T$, up to
logarithmic factors. In the next section, a finite set of coordinate directions no longer suffices: the design must resolve the reward on a grid whose size depends on the desired precision.

\section{Optimal Regret--Inference Tradeoff in Nonparametric Bandits}
\label{sec:nonparametric-bandits}

In this section, we consider nonparametric bandits, in which the reward
function is assumed only to be smooth. Specifically, $\cX=[0,1]^d$,
observations follow \eqref{eq:general-bandit-model}, and the reward function
belongs to a H\"older ball.

\begin{Definition}[H\"older ball with $\beta\le1$]
	\label{def:holder-ball}
	For $\beta\in(0,1]$ and $L>0$, the \emph{H\"older ball} $\cH(\beta,L)$ is
	the set of functions $f:[0,1]^d\to\R$ satisfying $\|f\|_\infty\le L$ and $|f(x)-f(y)|\le L\|x-y\|_\infty^{\beta}$ for all $x,y\in[0,1]^d$.
\end{Definition}

We restrict attention to $\beta\in(0,1]$ for simplicity; the lower-bound construction extends
to $\beta>1$ with smoother bumps \citep{tsybakov2009introduction}. The target
is the value $f(x_0)$, and intervals are required to be valid uniformly over
$x_0\in[0,1]^d$; in the notation of Section~\ref{sec:geometry}, this
corresponds to the loading class $\Xi=\{\delta_{x_0}:x_0\in[0,1]^d\}$.

\subsection{Generalized geometric lower bound}
\label{subsec:np-generalized-lb}

In contrast to the preceding sections, the regret--inference tradeoff is no longer governed by the term $\sqrt{\cR}$. In finite-dimensional models, the least favorable family is independent of the regret level, and Theorem~\ref{thm:geometric-local} bounds $\sqrt{\cR}\cdot\Len$. For a H\"older class, however, a bump of width $h$ can have height at most on the order of $h^\beta$, while a suboptimal region can contain of order $h^{-d}$ disjoint bumps. Consequently, the least favorable family must be chosen according to the regret level: a policy with larger regret collects more information, which allows for a bump of smaller height; in exchange, more such bumps can be taken in the suboptimal region.   The following definition formalizes this scale-dependent argument.

\begin{Definition}[Scale exponent]
	\label{def:amp-mult}
	We say that $\cF$ has scale exponent $\nu\ge0$ at $f_0$, with constants
	$(s_0,b_0,a_0)$, if for every $a\in(0,a_0]$ there exists a
	regret-incurring family $\cG_a$ at $f_0$ such that
	\begin{equation}
		c_{\cG_a}\ge a,
		\qquad
		\Lambda(\cG_a)\ge s_0,
		\qquad
		\frac{M(\cG_a)}{\kappa_{f_0}(\cG_a)}
		\ge
		b_0 a^{-\nu},
		\label{eq:np-amp-mult}
	\end{equation}
	where 	$c_{\cG_a}, \kappa_{f_0}$ are defined in Definition~\ref{def:family-price} and $ \Lambda(\cG_a)$ in Definition~\ref{def:sep}.
\end{Definition}

The ratio $M(\cG_a)/\kappa_{f_0}(\cG_a)$ counts, weighted by the price, the perturbation directions available at height $a$. In the finite-dimensional models,
one can take $\cG_a$ independent of $a$, so that $\nu=0$. Under this
condition, Theorem~\ref{thm:geometric-local} extends as follows, with the
square root of the regret replaced by the power $\rho=1/(2+\nu)$.

\begin{Theorem}[Geometric lower bound with general regret exponent]
	\label{thm:np-scale-geometric-lb}
	Let $f_0\in\cF$, and suppose $\cF$ has scale exponent $\nu\ge0$ at
	$f_0$ with constants $(s_0,b_0,a_0)$. Let
	$\rho=1/(2+\nu)$. Then there exist constants $c,C_1>0$, depending only
	on $(s_0,b_0,a_0,\nu)$, such that the following holds. For every nonanticipating policy $\cA$ with $\cR_{f_0}(\cA)\ge C_1\sigma^2$ and every valid $(1-\alpha)$-level confidence interval procedure,
	\begin{equation}
	\left[ 	\cR_{f_0}(\cA) \right]^\rho
		\sup_{\xi\in\Xi}
		\Len_{f_0}\big(\CI_\alpha(\cA,\T_\xi)\big)
		\ge
		c(1-2\alpha)^2\sigma^{2\rho}.
		\label{eq:np-rho-invariant}
	\end{equation}
\end{Theorem}

For $\nu=0$, we have $\rho=1/2$, and Theorem~\ref{thm:np-scale-geometric-lb}
reduces to Theorem~\ref{thm:geometric-local} up to constants. Moreover, as in
Section~\ref{sec:geometry}, the condition $\cR_{f_0}(\cA)\ge C_1\sigma^2$ is a regret floor at a single base instance, and it can be removed by considering
finitely many base instances, as the following corollary shows.

\begin{Corollary}[Minimax form of Theorem~\ref{thm:np-scale-geometric-lb}]
	\label{cor:np-scale-minimax}
	Let $\{f_j\}_{j\in[J]}\subseteq\cF$ be finitely many instances, each with
	scale exponent $\nu\ge0$ and \emph{common} constants $(s_0,b_0,a_0)$, and
	let $c,C_1>0$ be the constants of
	Theorem~\ref{thm:np-scale-geometric-lb} for those data. If
	\begin{equation}
		\inf_{\cA}\ \max_{j\in[J]}\ \cR_{f_j}(\cA)
		\;\ge\;
		C_1\sigma^2,
		\label{eq:np-multi-base-condition}
	\end{equation}
	the infimum ranging over all nonanticipating policies, then
	\begin{equation}
		\inf_{\cA,\CI_\alpha}\
		\sup_{f\in\cF}\
		\big[\cR_f(\cA)\big]^\rho
		\sup_{\xi\in\Xi}
		\Len_f\big(\CI_\alpha(\cA,\T_\xi)\big)
		\;\ge\;
		c\,(1-2\alpha)^2\sigma^{2\rho}.
		\label{eq:np-rho-minimax}
	\end{equation}
\end{Corollary}

\begin{proof}
	The argument is that of Theorem~\ref{thm:minimax-master}, with
	Theorem~\ref{thm:np-scale-geometric-lb} in place of
	Theorem~\ref{thm:geometric-local}.
\end{proof}

Notably, condition \eqref{eq:np-multi-base-condition} requires only regret of
order $\sigma^2$ at one of the base instances, which is much weaker than
\eqref{eq:multi-base-regret-condition}. We now specialize these results to the
H\"older class. Recall that the target is $f(x_0)$ and that the interval is
required to be valid uniformly over $x_0\in[0,1]^d$; accordingly, performance
is measured by the worst interval length over $x_0$.

\begin{Theorem}[H\"older class lower bound]
	\label{thm:holder-scale-optimized-lb}
	Consider the nonparametric bandit model on $\cX=[0,1]^d$ with
	$f\in\cF = \cH(\beta,L)$, $\beta\in(0,1]$. Suppose
	$\CI_\alpha(\cA,x_0)$ is a valid $(1-\alpha)$-level confidence interval
	for $f(x_0)$, uniformly over $f\in\cH(\beta,L)$ and
	$x_0\in[0,1]^d$. Then there exist a base instance
	$f_0\in\cH(\beta,L)$ and constants $c,C>0$, depending only on
	$(\alpha,\beta,L,d)$, such that, for every nonanticipating policy
	$\cA$ satisfying $		\cR_{f_0}(\cA)
	\ge
	C\sigma^2,$
	one has
	\begin{equation}
		\cR_{f_0}(\cA)^{\frac{\beta}{2\beta+d}}
		\cdot
		\sup_{x_0\in[0,1]^d}
		\Len_{f_0}\big(\CI_\alpha(\cA,x_0)\big)
		\ge
		c\,
		\sigma^{\frac{2\beta}{2\beta+d}} .
		\label{eq:holder-rho-product}
	\end{equation}
	Moreover, if $T\ge C'\sigma^2$ for a constant $C'$ depending only on
	$(\alpha,\beta,L,d)$, then the regret condition can be removed and
	\begin{equation}
	\inf_{\cA, \CI_{\alpha}} \sup_{f\in \cF}\sup_{x_0\in[0,1]^d}	\cR_{f}(\cA)^{\frac{\beta}{2\beta+d}}
\cdot \Len_{f}\big(\CI_\alpha(\cA,x_0)\big)
\gtrsim
\sigma^{\frac{2\beta}{2\beta+d}} .
		\label{eq:holder-scale-length-lb}
	\end{equation}
\end{Theorem}

Theorem~\ref{thm:holder-scale-optimized-lb} shows that in H\"older bandits the
interval length is traded against $\cR^{\beta/(2\beta+d)}$ rather than
$\sqrt{\cR}$: the exponent decreases with the dimension and increases with the
smoothness. Since this exponent is smaller than $1/2$, short intervals are
more expensive than in the finite-dimensional models: halving the target
length multiplies the regret lower bound by $2^{2+d/\beta}$, rather than by
four.

\paragraph{Proof ideas.}
The proof verifies the two conditions of Corollary~\ref{cor:np-scale-minimax}.
At a base instance, we place many disjoint bumps in a region of suboptimal
actions; a bump remains in the H\"older class only if it narrows as its height
decreases, so the number of bumps grows as their height shrinks, which yields
the scale exponent $\nu=d/\beta$. Two base instances, each obtained by slightly
raising one of two maximizers of $f_0$, ensure that every policy incurs regret of order
$\sigma\sqrt T$ at one of the two instances; the details are given in
Appendix~\ref{app:proof-holder-lb}.

\subsection{An optimal sampling procedure}
\label{subsec:np-attainability}

In this section, we introduce a sampler that achieves the lower bound provided in
Theorem~\ref{thm:holder-scale-optimized-lb} for a broad range of settings.
In contrast with the finite-dimensional models, the interval at $x_0$ is subject to a
smoothing bias in addition to the stochastic error, and an optimal procedure must
balance these two errors.
We introduce a sampling strategy in Algorithm~\ref{alg:balanced-ucb-holder}, writing $z=z_{1-\alpha/2}$.
The idea is to sample each point of a regular grid of mesh $h\asymp(\Lmax/L)^{1/\beta}$
exactly $n_0\asymp z_{1-\alpha/2}^2\sigma^2/\Lmax^2$
times, so that the H\"older bias and the stochastic error of the interval are
both a fixed fraction of $\Lmax$. The algorithm then runs UCB on a second grid of mesh $T^{-1/(2\beta+d)}$, the mesh that is optimal for regret alone. The interval at $x_0$ uses only the first-phase samples at the grid point of the cell containing $x_0$.

\begin{algorithm}[h!]
	\caption{Length-Matched Exploration and Grid UCB for H\"older Bandits}
	\label{alg:balanced-ucb-holder}
	\begin{algorithmic}[1]
		\STATE \textbf{Input:} $d,\beta,L,T,\sigma,\alpha,\Lmax$.
		\STATE Set the inference grid $h=2(\Lmax/(4L))^{1/\beta}$, $m=\lceil h^{-1}\rceil$, $M=m^d$, and $n_0=\lceil16z^2\sigma^2/\Lmax^2\rceil$, and the regret-control grid $h_c=T^{-1/(2\beta+d)}$, $m_c=\lceil h_c^{-1}\rceil$, $M_c=m_c^d$.
		\STATE Partition $[0,1]^d$ into cubes
		$\{C_j\}_{j=1}^{M}$ of side length $1/m\le h$, with centers
		$x^{(j)}$. Also partition $[0,1]^d$ into cubes
		$\{C_k^c\}_{k=1}^{M_c}$ of side length $1/m_c\le h_c$, with
		centers $y^{(k)}$.
		\STATE Initialize $N_k,\widehat\mu_k\leftarrow0$ for
		$k\in[M_c]$ and $\widehat\mu_j^{\exp}\leftarrow0$ for
		$j\in[M]$.
		\STATE \textbf{Phase I: inference sampling.} For each
		$j=1,\ldots,M$, pull $X_t=x^{(j)}$ exactly $n_0$ times. Let
		$\widehat\mu_j^{\exp}$ be the sample mean of the observations at
		$x^{(j)}$.
		\STATE \textbf{Phase II: regret control.} For the remaining
		$T-Mn_0$ rounds, run UCB on the control grid, $X_t=y^{(K_t)}$ with $K_t\in\argmax_{k\in[M_c]}\{\widehat\mu_k+\sigma\sqrt{4\log T/N_k}\}$, with the convention that the bonus is $+\infty$ when $N_k=0$.
		Observe $Y_t$ and update $N_{K_t},\widehat\mu_{K_t}$. Phase I
		samples are not used in Phase II.
		\STATE \textbf{Output:} For any $x_0\in[0,1]^d$, let
		$j(x_0)$ be the index such that $x_0\in C_{j(x_0)}$, and report $\CI_\alpha(x_0)=[\widehat\mu^{\exp}_{j(x_0)}\pm\{z\sigma/\sqrt{n_0}+L(h/2)^\beta\}]$.
	\end{algorithmic}
\end{algorithm}

The following theorem shows that this procedure attains the lower bound of
Theorem~\ref{thm:holder-scale-optimized-lb} over a range of target lengths.

\begin{Theorem}[Upper bound for H\"older bandits]
	\label{thm:holder-balanced-upper}
	Let $\beta\in(0,1]$, $L>0$, and $\alpha\in(0,\tfrac12)$. Set $		\rho=\frac{\beta}{2\beta+d}$, $
	C_{\beta,L,d}
	=
	32L(4L)^{d/\beta}.$
	Suppose
	\begin{equation}
		\left(
		\frac{4C_{\beta,L,d}z^2_{1-\alpha/2} \sigma^2}{LT}
		\right)^{\frac{\beta}{2\beta+d}}
		\le
		\Lmax
		\le
		\min\{4z_{1-\alpha/2} \sigma,\ 2^{2-\beta}L\}.
		\label{eq:holder-ub-window}
	\end{equation}
	Run Algorithm~\ref{alg:balanced-ucb-holder}. Then, for every
	$f\in\cH(\beta,L)$, the following properties hold.
	\begin{enumerate}
		\item[(i)] \emph{(Coverage and length)} For every $x_0\in[0,1]^d$,
		$\CI_\alpha(x_0)$ has coverage at least $1-\alpha$. Moreover, its
		length is deterministic and satisfies $\sup_{x_0}\Len_f(\CI_\alpha(x_0))=2z_{1-\alpha/2}\sigma/\sqrt{n_0}+2L(h/2)^\beta\le\Lmax$.
		\item[(ii)] \emph{(Regret)} With $\cR_{\rm ctrl}(T)
		=
		8\sigma\sqrt{M_cT\log T}
		+
		3LM_c
		+
		LT\left(\frac{h_c}{2}\right)^\beta$, the expected regret satisfies
		\begin{equation}
			\cR_f(\cA)
			\le
			L\,Mn_0
			+
			\cR_{\rm ctrl}(T),
			\label{eq:holder-ub-regret-first}
		\end{equation}
		and therefore
		\begin{equation}
			\cR_f(\cA)
			\le
			C_{\beta,L,d}
			z^2_{1-\alpha/2} \sigma^2
			\Lmax^{-\frac{2\beta+d}{\beta}}
			+
			C_{\rm ctrl}
			\big(\sigma\sqrt{\log T}+L\big)
			T^{\frac{\beta+d}{2\beta+d}},
			\label{eq:holder-ub-regret}
		\end{equation}
		where $C_{\rm ctrl}=8\cdot2^{d/2}+3\cdot2^d+1$.
		\item[(iii)] \emph{(Tradeoff)} If, in addition,
		\begin{equation}
			\Lmax
			\le
			\left(
			\frac{C_{\beta,L,d}z_{1-\alpha/2}^2\sigma^2}
			{\cR_{\rm ctrl}(T)}
			\right)^{\frac{\beta}{2\beta+d}},
			\label{eq:holder-ub-Lmax-cond}
		\end{equation}
		then
		\begin{equation}
			\sup_{f\in\cH(\beta,L)}
			\sup_{x_0\in[0,1]^d}
			\left[\cR_f(\cA) \right]^{	\frac{\beta}{2\beta+d} }
			\Len_f\big(\CI_\alpha(x_0)\big)
			\le
			\big(2C_{\beta,L,d}\big)^{	\frac{\beta}{2\beta+d} }
			 (z_{1-\alpha/2} \sigma)^{	\frac{2\beta}{2\beta+d} }.
			\label{eq:holder-ub-tradeoff}
		\end{equation}
	\end{enumerate}
\end{Theorem}

The proof of Theorem~\ref{thm:holder-balanced-upper} follows the same
pattern. Since the inference samples are collected on a deterministic
schedule, each grid mean is exactly Gaussian; adding the H\"older bias
$L(h/2)^\beta$ to the half-width therefore gives coverage. The first phase uses $Mn_0$ rounds with $M\asymp(L/\Lmax)^{d/\beta}$, each incurring regret at
most $L$, which gives the first term in \eqref{eq:holder-ub-regret}; UCB on the second grid contributes the second.

The lower bound on $\Lmax$ in \eqref{eq:holder-ub-window} ensures that the first phase fits within the horizon, while the upper bound ensures that the mesh satisfies $h\le1$ and that $n_0$ is of order $z^2\sigma^2/\Lmax^2$. In addition, condition~\eqref{eq:holder-ub-Lmax-cond} requires the regret of the first phase to dominate that of the second. Under these conditions, the product in
\eqref{eq:holder-ub-tradeoff} depends on neither $\Lmax$ nor $T$, and it
matches Theorem~\ref{thm:holder-scale-optimized-lb} up to constants and the
Gaussian quantile factor. Consequently, $\beta/(2\beta+d)$ is the optimal
exponent of the regret in the product, and $\sigma^{2\beta/(2\beta+d)}$ is its
optimal order.

\section{Discussion}\label{sec:discuss}

In this paper, we have characterized the optimal tradeoff between regret and
confidence-interval length in several bandit models. The lower bounds follow
from a common geometric principle: information about the target can only be collected by sampling actions that incur regret, and the coefficient $\Omega$ measures how much regret this requires. Conversely, the matching upper bounds are attained by procedures that first explore just enough to meet the target length and then run a regret-minimizing algorithm. We close with a comparison with
inverse-propensity weighting and two open problems.

\paragraph{Relation to inverse-propensity weighting.}
Methods based on inverse-propensity weighting
\citep{hadad2021confidence,zhan2021offpolicy} construct valid
intervals from adaptively collected data, treating the assignment
probabilities $p_{k,t}=\PP(A_t=k\mid\cH_{t-1})$ as given. In contrast, our
results indicate which assignment rules make such intervals short at a given
regret. For instance, under $\epsilon$-greedy,
$p_{k,t}=\epsilon/K+(1-\epsilon)\idc\{k=\widehat k_t\}$, where $\widehat k_t$
is the empirically best arm at round $t$, so each arm is
sampled at least $\epsilon T/K$ times in expectation. This suggests choosing the exploration fraction on the scale
$Kz_{1-\alpha/2}^2\sigma^2/(T\Lmax^2)$ when it is at most one.
The expected counts alone do not establish interval validity or a
regret guarantee for the resulting adaptive procedure. For a fixed
loading, the fixed-count calculation in
Section~\ref{subsec:mab-fixed-direction} instead argues for allocating
the exploration samples according to both the loading and the gaps,
rather than enforcing a common exploration probability for all arms.

\paragraph{Sparse high-dimensional linear bandits.}
An important open problem is the tradeoff in sparse high-dimensional linear
bandits. In this setting, the natural lower-bound construction involves sparse
mixtures of alternatives rather than a single orthogonal family.
Consequently, the two-point argument underlying
Theorem~\ref{thm:geometric-local} may need to be combined with $\chi^2$
mixture bounds of the type used for confidence intervals under fixed designs.
Adapting such arguments to an adaptively chosen design, whose cost is measured
in regret, appears to require new ideas.

\paragraph{Adaptation to unknown structure.}
Finally, the procedures in this paper rely on known structural parameters,
such as the smoothness $(\beta,L)$ in
Section~\ref{sec:nonparametric-bandits}, and, through the admissible range of
$\Lmax$, the gap scale. It would be valuable to develop policies that adapt to
unknown gaps, smoothness, or sparsity while preserving valid coverage and the
optimal tradeoff. This is more delicate than adaptation for regret alone or
for inference alone: the policy must learn the appropriate exploration scale
without incurring excessive regret, and without invalidating the final
confidence statement.

\section*{Acknowledgments}
T.\ T.\ Cai is supported in part by NSF grant DMS-2413106 and NIH grants R01-GM123056 and R01-GM129781.
Y.\ Wei is supported in part by the NSF grants CCF-2106778, CCF-2418156, the NSF CAREER award DMS-2143215, and the NSF under Cooperative Agreement No.~2433450.

\putbib
\end{bibunit}
\end{sloppypar}

\appendix
\begin{bibunit}

\vspace{2cm}

\begin{center}
{\bf\LARGE Supplement to ``Optimal Regret–Inference Tradeoffs in Bandits: A Geometric Characterization''}
\end{center}
\smallskip

\section{Specializations of the Geometric Framework}
\label{sec:specializations}

Each lower bound established in
Sections~\ref{sec:two-arm}--\ref{sec:linear-bandits-sparsity} arises as an
instance of Theorems~\ref{thm:geometric-local}--\ref{thm:minimax-master} under
an appropriate choice of base instance $f_0$, regret-incurring family $\cG$,
and loadings $\{\xi\}$. In each case the geometry recorded below is the input
to the local bound \eqref{eq:master-family}, and further base
instances (produced by raising a suboptimal arm, a tilt, or a shift of the optimal
region) verify the regret condition \eqref{eq:multi-base-regret-condition},
so that the minimax conclusion \eqref{eq:minimax-fixed-collection} applies
with no regret floor assumed. The two-armed row (and hence the $K$-armed rows
with $K=2$) is the exception: as explained in
Appendix~\ref{app:proof-tab-inst-dep-lb}, no collection of base instances
satisfies the regret condition there, and the second instance enters instead
through a direct dichotomy on the regret.
Table~\ref{tab:minimax-instances} records the relevant geometry.

The coefficient $\Omega_{f_0}(\cG)$ is invariant under a common rescaling
$g_m\mapsto cg_m$, $c>0$: the separation scales by $c$, the price by $c^2$, and
the admissibility constant by $1/c$, so the regret floor
\eqref{eq:regret-floor} is unchanged as well. The rows of
Table~\ref{tab:minimax-instances} therefore use whichever normalization is
convenient: unit-weight perturbations in the two-armed and fixed-action rows,
and unit price in the $K$-armed rows.

Two regimes are visible in the table. In the gap-driven settings the extremal family is a single weighted
perturbation ($M(\cG)=1$) and the difficulty is concentrated in the
separation, so the bound is a two-point bound with a regret-limited
information level. In the dimension-driven setting (and in the H\"older class of Section~\ref{sec:nonparametric-bandits}, which is not tabulated) the
extremal family is orthogonal with unit separation, and the difficulty is
concentrated in the multi-point factor $\sqrt{M(\cG)/\kappa_{f_0}(\cG)}$:
many directions share one budget, and the bound is carried by the direction the policy cannot afford to explore.

\begin{table}[h!]
	\centering
	\renewcommand{\arraystretch}{1.5}
	\setlength{\tabcolsep}{5pt}
	\small
	\begin{tabular}{@{}llllll@{}}
		\toprule
		\textbf{Setting}
		& family $\cG$ at $f_0$
		& $M(\cG)$
		& price $\kappa_{f_0}(\cG)$
		& separation $\Lambda(\cG)$
		& $\sigma\,\Omega_{f_0}(\cG)$ \\
		\midrule
		Two-armed
		& $\{e_{i_-}\}$
		& $1$
		& $1/\Delta$
		& $|\xi_{i_-}|\ge\tfrac1{\sqrt2}$
		& $\sigma\sqrt{\Delta}$ \\
		Fixed-action
		& $\{\text{bump at }x_0\}$
		& $1$
		& $2/\Delta$
		& $1$
		& $\sigma\sqrt{\Delta}$ \\
		$K$-armed, fixed $\xi$
		& $\big\{\sum_k\mathrm{sgn}(\xi_{j_k})\sqrt{\Delta_k}\,e_{j_k}\big\}$
		& $1$
		& $1$
		& $\sum_k|\xi|_{(k+1)}\sqrt{\Delta_k}$
		& $\sigma\sum_k|\xi|_{(k+1)}\sqrt{\Delta_k}$ \\
		$K$-armed, uniformly valid
		& $\big\{\sum_k\sqrt{\Delta_k}\,e_{j_k}\big\}$
		& $1$
		& $1$
		& $\sqrt{\sum_k\Delta_k}$
		& $\sigma\sqrt{\sum_k\Delta_k}$ \\
		Linear, $\cX=\bbB_2^d$
		& $\{e_m\}_{m=2}^{d}$
		& $d-1$
		& $4$
		& $1$
		& $\sigma\sqrt{d}$ \\
		\bottomrule
	\end{tabular}
	\caption{Specializations of Theorem~\ref{thm:geometric-local}. Each
		lower bound is of order
		$\sigma\,\Omega_{f_0}(\cG)
		=
		\sigma\,\Lambda(\cG)\sqrt{M(\cG)/\kappa_{f_0}(\cG)}$,
		evaluated at the least favorable base instance $f_0$, which aligns the gap
		geometry with the loading.}
	\label{tab:minimax-instances}
\end{table}

\section{Proofs of Main Results}
\label{app:proofs-main}

This appendix contains the proofs deferred from
Sections~\ref{sec:geometry}--\ref{sec:nonparametric-bandits}, grouped by the
section of the main text in which the results are stated.

\subsection{Proofs for Section~\ref{sec:geometry}: geometric lower bounds}
\label{app:proofs-geometry}

The local argument selects a direction receiving little design energy, then calibrates its amplitude using the trajectory divergence. We spell out that step before using it in the model-specific proofs.

\subsubsection{Proof of Theorem~\ref{thm:geometric-local}}

\begin{proof}
	Fix the family $\cG$ and abbreviate $M=M(\cG)$,
	$\kappa=\kappa_{f_0}(\cG)$, $s=\Lambda(\cG)$. By the energy
	budget \eqref{eq:energy-budget},
	$\sum_{m=1}^{M(\cG)}\cI_\cA(g_m)\le\kappa\,\cR_{f_0}(\cA)$, so by averaging
	there exists an index $m^\star$ with
	\begin{equation}
		\cI_{\cA}(g_{m^\star})
		\;\le\;
		\frac{\kappa}{M}\,\cR_{f_0}(\cA),
		\label{eq:starved-proof}
	\end{equation}
	which is the averaging bound \eqref{eq:starved}. Fix $\eta\in(0,1)$. By
	Definition~\ref{def:sep},
	$\sup_{\xi\in\Xi}|\T_\xi(g_{m^\star})|\ge s$, so there exists
	$\xi_{m^\star}\in\Xi$ with
	\begin{equation}
		\big|\T_{\xi_{m^\star}}(g_{m^\star})\big|
		\;\ge\;
		(1-\eta)\,s .
		\label{eq:near-max}
	\end{equation}

	Define the amplitude
	\begin{equation}
		\phi
		\;=\;
		\min\Big\{\,c_\cG,\;
		\frac{(1-2\alpha)\,\sigma}{\sqrt{\cI_\cA(g_{m^\star})}}\,\Big\},
		\label{eq:amplitude}
	\end{equation}
	with the convention that the second term equals $+\infty$ when
	$\cI_\cA(g_{m^\star})=0$; in every case $0<\phi\le c_\cG$. Set
	$f_\star=f_0+\phi\,g_{m^\star}$. By
	Condition~\ref{cond:admissibility} of
	Definition~\ref{def:family-price}, $f_\star\in\cF$, so the confidence
	procedure is required by \eqref{eq:general-ci-validity} to be valid at
	both $f_0$ and $f_\star$.

	By the exact KL identity \eqref{eq:kl-design-energy-general} and the
	choice of $\phi$ in \eqref{eq:amplitude},
	\[
	\KL\big(\cP_{f_0,\cA},\cP_{f_\star,\cA}\big)
	=
	\frac{\phi^2}{2\sigma^2}\,\cI_\cA(g_{m^\star})
	\;\le\;
	\frac{(1-2\alpha)^2}{2},
	\]
	and Pinsker's inequality yields
	\[
	\TV\big(\cP_{f_0,\cA},\cP_{f_\star,\cA}\big)
	\;\le\;
	\sqrt{\tfrac12\,\KL\big(\cP_{f_0,\cA},\cP_{f_\star,\cA}\big)}
	\;\le\;
	\frac{1-2\alpha}{2}.
	\]

	By the linearity of $\T_\xi$ and
	\eqref{eq:near-max}, the targets are separated by
	\[
	\big|\T_{\xi_{m^\star}}(f_\star)-\T_{\xi_{m^\star}}(f_0)\big|
	=
	\phi\,\big|\T_{\xi_{m^\star}}(g_{m^\star})\big|
	\;\ge\;
	(1-\eta)\,\phi\,s .
	\]
	Since the procedure is valid at both instances, the two-point
	confidence-interval inequality \eqref{eq:CI-lb-1} gives
	\[
	\Len_{f_0}\big(\CI_\alpha(\cA,\T_{\xi_{m^\star}})\big)
	\;\ge\;
	\big|\T_{\xi_{m^\star}}(f_\star)-\T_{\xi_{m^\star}}(f_0)\big|\,
	\big(1-2\alpha-\TV\big)_+
	\;\ge\;
	(1-\eta)\,\phi\,s\cdot\frac{1-2\alpha}{2}.
	\]

	It remains to bound $\phi\,\sqrt{\cR_{f_0}(\cA)}$ from below; we handle it by
	distinguishing the two branches of \eqref{eq:amplitude}. If
	$\phi=(1-2\alpha)\sigma/\sqrt{\cI_\cA(g_{m^\star})}$, then the
	averaging bound \eqref{eq:starved-proof} gives
	\[
	\phi\,\sqrt{\cR_{f_0}(\cA)}
	=
	(1-2\alpha)\,\sigma
	\sqrt{\frac{\cR_{f_0}(\cA)}{\cI_\cA(g_{m^\star})}}
	\;\ge\;
	(1-2\alpha)\,\sigma\sqrt{\frac{M}{\kappa}} .
	\]
	If instead $\phi=c_\cG$, the regret floor \eqref{eq:regret-floor} gives
	\[
	\phi\,\sqrt{\cR_{f_0}(\cA)}
	=
	c_\cG\sqrt{\cR_{f_0}(\cA)}
	\;\ge\;
	(1-2\alpha)\,\sigma\sqrt{\frac{M}{\kappa}} .
	\]
	In either case,
	\[
	\sqrt{\cR_{f_0}(\cA)}\;
	\Len_{f_0}\big(\CI_\alpha(\cA,\T_{\xi_{m^\star}})\big)
	\;\ge\;
	\frac{(1-\eta)(1-2\alpha)}{2}\,s\cdot
	(1-2\alpha)\,\sigma\sqrt{\frac{M}{\kappa}}
	=
	\frac{(1-\eta)(1-2\alpha)^2}{2}\,
	\sigma\,\Omega_{f_0}(\cG).
	\]
	Since $\xi_{m^\star}\in\Xi$, the left-hand side is at most the supremum
	in \eqref{eq:master-family}, and letting $\eta\downarrow0$ proves
	\eqref{eq:master-family}.

	Note that the regret floor was used only in the second branch. Without it,
	the same argument returns the unconditional truncated bound
	\begin{equation}
		\sup_{\xi\in\Xi}\,
		\sqrt{\cR_{f_0}(\cA)}\,
		\Len_{f_0}\big(\CI_\alpha(\cA,\T_{\xi})\big)
		\ge
		\frac{1-2\alpha}{2}\,
		\Lambda(\cG)
		\min\Big\{
		c_\cG\sqrt{\cR_{f_0}(\cA)},\;
		(1-2\alpha)\,\sigma\sqrt{M/\kappa}
		\Big\},
		\label{eq:master-untruncated}
	\end{equation}
	which is the form used in the proof of
	Theorem~\ref{thm:np-scale-geometric-lb}.

	Finally, the price enters the argument only through the energy budget
	\eqref{eq:energy-budget}, which remains true when $\kappa_{f_0}(\cG)$ is
	replaced by any $\kappa'\ge\kappa_{f_0}(\cG)$. Hence
	Theorem~\ref{thm:geometric-local}, and with it
	Theorem~\ref{thm:minimax-master}, remains valid when the price is replaced
	by such a $\kappa'$ in both the regret floor (respectively, the thresholds
	$r_j$) and the coefficient. The proofs below use this whenever only an
	upper bound on the price is computed.
\end{proof}

\subsection{Proofs for Section~\ref{sec:two-arm}: two-armed bandits}
\label{app:proofs-two-arm}

The lower bound compares two orientations of the gap so that a policy cannot avoid the inference cost simply by concentrating on one arm. The upper bound separates the deterministic exploration schedule from the subsequent regret-control phase.

\subsubsection{Proof of Theorem~\ref{thm:tab-inst-dep-lb}}\label{app:proof-tab-inst-dep-lb}

\begin{proof}
	The following identity
	expresses the information collected by an arbitrary nonanticipating policy as
	a design-weighted sum, and shows that the policy itself contributes no
	information beyond its sampling allocation.

	\begin{Lemma}[Design-weighted KL identity]
		\label{lem:kl-two-arm}
		Let $\mu,\mu'\in\R^2$, and let $\cA$ be any nonanticipating policy. Let
		$\cP_{\mu,\cA}$ and $\cP_{\mu',\cA}$ denote the laws of the full adaptive
		data $(\pi_1,Y_1,\ldots,\pi_T,Y_T)$ generated by $\cA$ under the two
		instances, and let $N_k(T)=\sum_{t=1}^T\idc\{\pi_t=k\}$ denote the number
		of pulls of arm $k$. Then
		\begin{equation}
			\KL\big(\cP_{\mu,\cA},\cP_{\mu',\cA}\big)
			=
			\sum_{k=1}^{2}
			\E_\mu\big[N_k(T)\big]\,
			\frac{(\mu_k-\mu'_k)^2}{2\sigma^2}.
			\label{eq:KL-two-arm}
		\end{equation}
	\end{Lemma}

	\begin{proof}
		By the chain rule for KL divergence applied to the filtration
		$\cH_{t-1}$,
		\begin{equation*}
			\KL\big(\cP_{\mu,\cA},\cP_{\mu',\cA}\big)
			=
			\E_{\mu}\left[\sum_{t=1}^T
			\log\frac{\PP_\mu(\pi_t\mid\cH_{t-1})}
			{\PP_{\mu'}(\pi_t\mid\cH_{t-1})}\right]
			+
			\E_{\mu}\left[\sum_{t=1}^T
			\log\frac{\PP_\mu(Y_t\mid\cH_{t-1},\pi_t)}
			{\PP_{\mu'}(Y_t\mid\cH_{t-1},\pi_t)}\right].
		\end{equation*}
		The first sum vanishes: the conditional law of $\pi_t$ given
		$\cH_{t-1}$ is the policy kernel $\cA_t(\cdot\mid\cH_{t-1})$, which by
		definition does not depend on the instance and is therefore identical
		under $\mu$ and $\mu'$. This is the only place where randomization of
		the policy enters, and it enters only to be cancelled; the identity
		\eqref{eq:KL-two-arm} therefore holds for randomized and deterministic
		policies alike. Conditional on $\{\pi_t=k\}$, the observation is
		$\cN(\mu_k,\sigma^2)$ under $\mu$ and $\cN(\mu'_k,\sigma^2)$ under
		$\mu'$, so the second sum collapses to
		$\sum_k\E_\mu[N_k(T)]\,\KL(\cN(\mu_k,\sigma^2),\cN(\mu'_k,\sigma^2))$,
		which is \eqref{eq:KL-two-arm}.
	\end{proof}

	We exhibit a base instance $\mu$ and a regret-incurring family $\cG$ on
	the class $\cF=\cF_\Delta=\{\mu\in[0,1]^2:\Delta/2\le\Delta_\mu\le\Delta\}$, verify
	Conditions~\ref{cond:admissibility}--\ref{cond:finite-price} of
	Definition~\ref{def:family-price}, and compute the three geometric
	quantities $(M,\kappa,\Lambda)$. The conclusion then follows from a
	dichotomy on the regret of $\cA$ at $\mu$: if the regret floor
	\eqref{eq:regret-floor} of Theorem~\ref{thm:geometric-local} holds at
	$\mu$, the local theorem applies directly; if it fails, the policy has
	acquired negligible design energy on the suboptimal arm, and we show
	that it must then pay linear regret at the gap-reversed instance
	$\mu'$, where a two-point bound at the Wald scale $\sigma/\sqrt T$
	already reproduces the rate $\sigma\sqrt\Delta$.

	Unlike the other lower bounds of this paper, this one is not an application
	of Theorem~\ref{thm:minimax-master} but of a direct dichotomy on the
	regret at $\mu$, outlined in the proof ideas in
	Section~\ref{subsec:two-arm-lb}. The reason is intrinsic to two arms:
	under $\mu'$ the optimal arm is $i_-$, the arm carrying the larger
	loading, so any family that is regret-incurring at $\mu'$ must be
	supported on $i_\star$ and has separation $|\xi_{i_\star}|$, which vanishes
	when $\xi$ is concentrated on a single coordinate. No collection of pairs
	can therefore satisfy both
	\eqref{eq:multi-base-regret-condition} and
	$\min_j\Omega_{\mu_j}(\cG_j)>0$: positivity of the coefficient would force
	arm $i_-$ to be suboptimal at every member, hence arm $i_\star$ to be
	optimal at every member, and the policy that always plays $i_\star$ would
	then have zero regret throughout. From $K=3$ arms onward the obstruction
	disappears, and the proof of Theorem~\ref{thm:mab-inst-dep-lb-a} invokes
	Theorem~\ref{thm:minimax-master} directly.

	\medskip
	\noindent
	\emph{Step 1: Base instance, family, and verification of
		Definition~\ref{def:family-price}.}
	Let $i_-\in\{1,2\}$ be an index with
	$|\xi_{i_-}|=\max\{|\xi_1|,|\xi_2|\}$, and let $i_\star$ denote the other
	arm. Define $\mu$ by
	\[
	\mu_{i_\star}=\tfrac12,
	\qquad
	\mu_{i_-}=\tfrac12-\Delta,
	\]
	so that $\mu\in[0,1]^2$, the gap is exactly $\Delta$, and the unique
	optimal action is $e_{i_\star}$. Take the singleton family
	\[
	\cG=\{g\},
	\qquad
	g=e_{i_-},
	\qquad
	c_\cG=\frac{\Delta}{2}.
	\]
	For every $0<\phi\le c_\cG$, the perturbed instance
	$\mu+\phi\,e_{i_-}$ has coordinates in $[0,1]$ and gap
	$\Delta-\phi\in[\Delta/2,\Delta]$, hence belongs to $\cF$; this is
	Condition~\ref{cond:admissibility}. Condition~\ref{cond:optimal-preservation} holds because the perturbation vanishes at
	the optimal action, $g(e_{i_\star})=0$; since $\phi\le\Delta/2<\Delta$ the
	arm $i_\star$ in fact remains optimal at the perturbed instance as well.
	For
	Condition~\ref{cond:finite-price}, the only action with positive regret
	under $\mu$ is $e_{i_-}$, with $r_{\mu}(e_{i_-})=\Delta$ and
	$(g (e_{i_-}) )^2=1$, so that
	\[
	\kappa_{\mu}(\cG)
	=
	\frac{(g (e_{i_-}) )^2}{r_{\mu}(e_{i_-})}
	=
	\frac{1}{\Delta},
	\qquad
	M(\cG)=1 .
	\]
	In this instance the energy budget \eqref{eq:energy-budget} holds with
	equality: the design energy of the single direction is
	$\cI_\cA(g)=\E_{\mu}\sum_t g(X_t)^2=\E_{\mu}[N_{i_-}(T)]$,
	while $\cR_{\mu}(\cA)=\Delta\,\E_{\mu}[N_{i_-}(T)]$, so that
	$\cI_\cA(g)=\kappa_{\mu}(\cG)\,\cR_{\mu}(\cA)$ exactly; with
	$M(\cG)=1$, the averaging step \eqref{eq:starved} is vacuous and
	$m^\star=1$. The loading set is the singleton $\Xi=\{\xi\}$, and the
	target is linear with
	$\T_\xi(g)=\langle\xi,e_{i_-}\rangle=\xi_{i_-}$, so
	\[
	\Lambda(\cG)
	=
	\big|\T_\xi(g)\big|
	=
	\max\{|\xi_1|,|\xi_2|\}
	\;\ge\;
	\frac{1}{\sqrt2}\,,
	\qquad
	\Omega_{\mu}(\cG)
	=
	|\xi_{i_-}|\sqrt{\Delta}
	\;\ge\;
	\sqrt{\Delta/2}\,.
	\]
	With $c_\cG=\Delta/2$ and $M(\cG)/\kappa_{\mu}(\cG)=\Delta$, the
	regret floor \eqref{eq:regret-floor} of Theorem~\ref{thm:geometric-local}
	specializes to
	\begin{equation}
		\cR_{\mu}(\cA)
		\;\ge\;
		R_\star
		:=
		\frac{4(1-2\alpha)^2\sigma^2}{\Delta}.
		\label{eq:two-arm-floor-threshold}
	\end{equation}

	\medskip
	\noindent
	\emph{Step 2: Case $\cR_{\mu}(\cA)\ge R_\star$.}
	Theorem~\ref{thm:geometric-local} applies at $\mu$ and yields
	\[
	\sqrt{\cR_{\mu}(\cA)}\cdot
	\Len_{\mu}\big(\CI_\alpha(\cA,\T_\xi)\big)
	\;\ge\;
	\frac{(1-2\alpha)^2}{2}\,\sigma\,\Omega_{\mu}(\cG)
	\;\ge\;
	\frac{(1-2\alpha)^2}{2\sqrt2}\,\sigma\sqrt{\Delta},
	\]
	which proves \eqref{eq:two-arm-pointwise-lb} with $\mu=\mu$.

	\medskip
	\noindent
	\emph{Step 3: Case $\cR_{\mu}(\cA)<R_\star$.}
	In this regime the design energy on the suboptimal arm is bounded:
	\begin{equation}
		\E_{\mu}\big[N_{i_-}(T)\big]
		=
		\frac{\cR_{\mu}(\cA)}{\Delta}
		\;<\;
		\frac{4(1-2\alpha)^2\sigma^2}{\Delta^2}
		\;\le\;
		\frac{4\sigma^2}{\Delta^2}.
		\label{eq:two-arm-low-energy}
	\end{equation}
	Define the gap-reversed instance $\mu'$ by
	\[
	\mu'_{i_\star}=\tfrac12,
	\qquad
	\mu'_{i_-}=\tfrac12+\Delta,
	\]
	so that $\mu'\in[0,1]^2$, the gap is again exactly $\Delta$, and the
	optimal arm is now $i_-$. We first show that $\cA$ pays linear regret at
	$\mu'$. By Lemma~\ref{lem:kl-two-arm} and
	\eqref{eq:two-arm-low-energy},
	\[
	\KL\big(\cP_{\mu,\cA},\cP_{\mu',\cA}\big)
	=
	\E_{\mu}\big[N_{i_-}(T)\big]\,\frac{(2\Delta)^2}{2\sigma^2}
	\;<\;
	8(1-2\alpha)^2
	\;\le\;
	8 .
	\]
	Consider the event $A=\{N_{i_-}(T)>T/2\}$. By Markov's inequality and
	\eqref{eq:two-arm-low-energy},
	$\cP_{\mu,\cA}(A)\le 2\,\E_{\mu}[N_{i_-}(T)]/T\le 8\sigma^2/(\Delta^2T)$.
	By the Bretagnolle--Huber inequality
	\citep{tsybakov2009introduction},
	\[
	\cP_{\mu,\cA}(A)+\cP_{\mu',\cA}(A^c)
	\;\ge\;
	\tfrac12\exp\big\{-\KL\big(\cP_{\mu,\cA},\cP_{\mu',\cA}\big)\big\}
	\;\ge\;
	\tfrac12 e^{-8},
	\]
	and therefore, provided $T\ge 32e^{8}\sigma^2/\Delta^2$,
	\[
	\cP_{\mu',\cA}\big(N_{i_-}(T)\le T/2\big)
	\;\ge\;
	\tfrac12 e^{-8}-\frac{8\sigma^2}{\Delta^2T}
	\;\ge\;
	\tfrac14 e^{-8}.
	\]
	Since under $\mu'$ the suboptimal arm is $i_\star$ with gap $\Delta$,
	\begin{equation}
		\cR_{\mu'}(\cA)
		=
		\Delta\,\E_{\mu'}\big[T-N_{i_-}(T)\big]
		\;\ge\;
		\Delta\cdot\frac{T}{2}\cdot
		\cP_{\mu',\cA}\big(N_{i_-}(T)\le T/2\big)
		\;\ge\;
		\frac{e^{-8}}{8}\,\Delta T .
		\label{eq:two-arm-swap-regret}
	\end{equation}
	Next, we lower bound the interval length at $\mu'$ by a two-point
	comparison at the Wald scale. Set
	$\phi=(1-2\alpha)\sigma/\sqrt T$ and define
	$\mu''=\mu'-\phi\,e_{i_-}$. Since $T\ge 4(1-2\alpha)^2\sigma^2/\Delta^2$
	we have $\phi\le\Delta/2$, so $\mu''\in[0,1]^2$, its gap lies in
	$[\Delta/2,\Delta]$, and its optimal arm is still $i_-$; in particular
	both instances lie in $\cF$ and the procedure is valid at both. By
	Lemma~\ref{lem:kl-two-arm} and the trivial bound
	$\E_{\mu'}[N_{i_-}(T)]\le T$,
	\[
	\KL\big(\cP_{\mu',\cA},\cP_{\mu'',\cA}\big)
	=
	\E_{\mu'}\big[N_{i_-}(T)\big]\,\frac{\phi^2}{2\sigma^2}
	\;\le\;
	\frac{(1-2\alpha)^2}{2},
	\]
	so Pinsker's inequality gives
	$\TV(\cP_{\mu',\cA},\cP_{\mu'',\cA})\le(1-2\alpha)/2$. The target
	separation is $|\T_\xi(\mu')-\T_\xi(\mu'')|=|\xi_{i_-}|\phi\ge\phi/\sqrt2$,
	and Lemma~\ref{lem:two-point-ci} yields
	\begin{equation}
		\Len_{\mu'}\big(\CI_\alpha(\cA,\T_\xi)\big)
		\;\ge\;
		\frac{\phi}{\sqrt2}\cdot\frac{1-2\alpha}{2}
		=
		\frac{(1-2\alpha)^2}{2\sqrt2}\cdot\frac{\sigma}{\sqrt T}.
		\label{eq:two-arm-swap-length}
	\end{equation}
	Combining \eqref{eq:two-arm-swap-regret} and
	\eqref{eq:two-arm-swap-length},
	\[
	\sqrt{\cR_{\mu'}(\cA)}\cdot
	\Len_{\mu'}\big(\CI_\alpha(\cA,\T_\xi)\big)
	\;\ge\;
	\sqrt{\frac{e^{-8}\Delta T}{8}}\cdot
	\frac{(1-2\alpha)^2}{2\sqrt2}\cdot\frac{\sigma}{\sqrt T}
	=
	\frac{e^{-4}}{8}\,(1-2\alpha)^2\,\sigma\sqrt{\Delta},
	\]
	which proves \eqref{eq:two-arm-pointwise-lb}, the maximum being attained at $\mu'$. Note that
	the horizon dependence cancels exactly: the gap-reversed instance sits at the
	high-regret endpoint of the frontier, where regret of order $\Delta T$ is
	exchanged for length of order $\sigma/\sqrt T$, and their product is
	again $\sigma\sqrt\Delta$.

	\medskip
	\noindent
	\emph{Step 4: Conclusion.}
	Taking $C_0=32e^{8}$ covers the horizon requirements of both cases. In
	either case \eqref{eq:two-arm-pointwise-lb} holds with
	$c=\min\{1/(2\sqrt2),\,e^{-4}/8\}=e^{-4}/8$. Since
	$\mu,\mu'\in\cF_\Delta$, the maximum in
	\eqref{eq:two-arm-pointwise-lb} is dominated by the supremum over the
	class; taking the infimum over all policies and all valid procedures
	yields \eqref{eq:opt-tradeoff-lb-two}.
\end{proof}

\subsubsection{Proof of Theorem~\ref{thm:two-arm-balanced-ub}}

\begin{proof} \vspace{1pt}

	\emph{Step 1: coverage and length.}
	Phase~I pulls each arm exactly $n_0$ times on a deterministic schedule,
	so $N_1^{\mathrm{exp}}=N_2^{\mathrm{exp}}=n_0$ and
	$\hat\mu_i^{\mathrm{exp}}-\mu_i\sim\cN(0,\sigma^2/n_0)$ independently
	across $i=1,2$. Hence
	\[
	\hat\T-\T_\xi(\mu)
	=
	\xi_1(\hat\mu_1^{\mathrm{exp}}-\mu_1)
	+\xi_2(\hat\mu_2^{\mathrm{exp}}-\mu_2)
	\sim
	\cN\Big(0,\;\sigma^2\tfrac{\xi_1^2+\xi_2^2}{n_0}\Big)
	=
	\cN\Big(0,\;\tfrac{\sigma^2}{n_0}\Big),
	\]
	since $\|\xi\|_2=1$. The reported interval is the exact Wald interval for
	this Gaussian law, so its coverage equals $1-\alpha$ and its length equals
	$2z_{1-\alpha/2}\sigma/\sqrt{n_0}$, which is at most $\Lmax$ by the
	definition of $n_0$. Note that the sample sizes $N_i^{\mathrm{exp}}=n_0$ are
	nonrandom, so no conditioning issue arises. This proves (i).

	\medskip
	\noindent
	\emph{Step 2: Phase~I regret.}
	Phase~I lasts exactly $2n_0$ rounds and pulls the suboptimal arm exactly
	$n_0$ times, contributing regret
	\begin{equation}
		\cR^{\mathrm{exp}}
		=
		\Delta_\mu\, n_0
		\;\le\;
		\Delta_\mu\Big(\frac{4z_{1-\alpha/2}^2\sigma^2}{\Lmax^2}+1\Big).
		\label{eq:two-arm-ub-phase1}
	\end{equation}

	\medskip
	\noindent
	\emph{Step 3: Phase~II regret.}
	Let $i_\star$ denote the optimal arm, $i_-$ the suboptimal arm, and for
	$s\ge1$ let $\hat\mu_{i,s}$ denote the average of the first $s$
	observations of arm $i$ (across both phases; this is the running mean
	used by the index). Define the good event $G=G_1\cap G_2$, where
	\[
	G_1=\bigg\{\hat\mu_{i_\star,s}
	+\sigma\sqrt{\tfrac{4\log T}{s}}\ge\mu_{i_\star}
	\text{ for all }1\le s\le T\bigg\},
	\quad
	G_2=\bigg\{\hat\mu_{i_-,s}
	\le\mu_{i_-}+\sigma\sqrt{\tfrac{4\log T}{s}}
	\text{ for all }1\le s\le T\bigg\}.
	\]
	Since $\hat\mu_{i,s}-\mu_i\sim\cN(0,\sigma^2/s)$ and
	$\Phi(-x)\le\tfrac12e^{-x^2/2}$ for $x\ge0$, a union bound over
	$s\in\{1,\ldots,T\}$ gives
	\[
	\PP(G_1^c)\;\le\;
	\sum_{s=1}^{T}\tfrac12\exp(-2\log T)
	=\tfrac{1}{2T},
	\qquad
	\PP(G_2^c)\;\le\;\tfrac{1}{2T},
	\qquad\text{so}\qquad
	\PP(G^c)\le\tfrac1T .
	\]
	Set $u=\lfloor 16\sigma^2\log T/\Delta_\mu^2\rfloor+1$, so that
	$2\sigma\sqrt{4\log T/u}<\Delta_\mu$ strictly. We claim that on $G$ the
	suboptimal arm is never pulled once $N_{i_-}\ge u$. Indeed, if arm $i_-$
	is pulled at a round where $N_{i_-}=s\ge u$ and $N_{i_\star}=s'$, then
	its index dominates, and on $G$,
	\[
	\hat\mu_{i_\star,s'}+\sigma\sqrt{\tfrac{4\log T}{s'}}
	\;\ge\;\mu_{i_\star}
	=
	\mu_{i_-}+\Delta_\mu
	\;>\;
	\mu_{i_-}+2\sigma\sqrt{\tfrac{4\log T}{u}}
	\;\ge\;
	\hat\mu_{i_-,s}+\sigma\sqrt{\tfrac{4\log T}{s}},
	\]
	using $G_2$ and $s\ge u$ in the last inequality --- a contradiction.
	Hence $N_{i_-}(T)\le\max\{n_0,u\}$ on $G$, while $N_{i_-}(T)\le T$
	always, so
	\[
	\E\big[N_{i_-}(T)\big]
	\;\le\;
	\max\{n_0,u\}+T\cdot\PP(G^c)
	\;\le\;
	n_0+u+1
	\;\le\;
	n_0+\frac{16\sigma^2\log T}{\Delta_\mu^2}+2 .
	\]
	Multiplying by $\Delta_\mu$ and bounding $\Delta_\mu n_0$ by
	\eqref{eq:two-arm-ub-phase1},
	we obtain
	\[
	\cR_\mu(\cA)
	=
	\Delta_\mu\,\E\big[N_{i_-}(T)\big]
	\;\le\;
	\frac{4z_{1-\alpha/2}^2\sigma^2\Delta_\mu}{\Lmax^2}
	+\frac{16\sigma^2\log T}{\Delta_\mu}
	+3\Delta_\mu,
	\]
	which is \eqref{eq:two-arm-ub-regret}.

	\medskip
	\noindent
	\emph{Step 4: the tradeoff.}
	By (i), $\Len_\mu(\CI_\alpha)\le \Lmax$, so
	\[
	\cR_\mu(\cA)\cdot\Len_\mu(\CI_\alpha)^2
	\;\le\;
	4z_{1-\alpha/2}^2\sigma^2\Delta_\mu
	+\Lmax^2\Big(\frac{16\sigma^2\log T}{\Delta_\mu}+3\Delta_\mu\Big).
	\]
	Under \eqref{eq:two-arm-ub-Lmax-cond}, the first constraint
	$\Lmax^2\le z_{1-\alpha/2}^2\Delta_\mu^2/(8\log T)$ gives
	$\Lmax^2\cdot16\sigma^2\log T/\Delta_\mu\le
	2z_{1-\alpha/2}^2\sigma^2\Delta_\mu$, and the second constraint
	$\Lmax\le z_{1-\alpha/2}\sigma$ gives
	$3\Lmax^2\Delta_\mu\le3z_{1-\alpha/2}^2\sigma^2\Delta_\mu$. Hence
	\[
	\cR_\mu(\cA)\cdot\Len_\mu(\CI_\alpha)^2
	\;\le\;
	(4+2+3)\,z_{1-\alpha/2}^2\sigma^2\Delta_\mu
	=
	9\,z_{1-\alpha/2}^2\sigma^2\Delta_\mu,
	\]
	and taking square roots yields part~(iii).
\end{proof}

\subsubsection{The constrained two-arm frontier}
\label{subsec:two-arm-constrained}

Choosing a target length is a design decision: at some point, accepting a longer interval no longer improves the order of regret. The product lower bound does not locate that point. For a target expected length $\ell>0$, define the constrained minimax regret
\begin{equation}
	\mathfrak R_\alpha(\ell;\cF,\Xi)
	=
	\inf_{\substack{\cA,\CI_\alpha\ \text{valid}\\
	\sup_{f\in\cF,\xi\in\Xi}\Len_f(\CI_\alpha(\cA,\T_\xi))\le\ell}}
	\ \sup_{f\in\cF}\cR_f(\cA),
	\label{eq:constrained-minimax-regret}
\end{equation}
with the infimum of an empty set taken to be $+\infty$. Both worst cases are taken over the indicated classes and need not be achieved at the same instance. A product lower bound implies a lower bound on \eqref{eq:constrained-minimax-regret}, but need not capture the regret required even without a length constraint. The next theorem identifies both terms for each fixed unit loading on the gap class $\cF_\Delta$ of Section~\ref{subsec:two-arm-lb}.

\begin{Theorem}[Constrained minimax regret for two arms]
	\label{thm:two-arm-constrained}
	Fix $\alpha\in(0,\tfrac12)$, a unit loading $\xi\in\R^2$,
	and $0<\Delta\le\tfrac12$. Suppose $T\ge2$ and
	$\Gamma:=T\Delta^2/\sigma^2\ge C_0$ for a sufficiently large universal
	constant $C_0$. For every
	$\ell\ge 2z_{1-\alpha/2}\sigma/\sqrt{\lfloor T/2\rfloor}$,
	\begin{equation}
		\mathfrak R_\alpha(\ell;\cF_\Delta,\{\xi\})
		\;\asymp_\alpha\;
		\underbrace{\Delta+\frac{\sigma^2}{\Delta}\log(1+\Gamma)}
			_{\text{regret without an inference constraint}}
		\;+\;
		\underbrace{\frac{\sigma^2\Delta}{\ell^2}}
			_{\text{regret required for inference}} .
		\label{eq:two-arm-constrained-frontier}
	\end{equation}
	The constants in $\asymp_\alpha$ depend only on $\alpha$.
	Also, every valid interval has worst-case expected length at least
	$c_\alpha\sigma/\sqrt T$. The theorem does not identify the
	exact feasibility threshold between this lower bound and the
	balanced-design length above.
\end{Theorem}

The first two terms in \eqref{eq:two-arm-constrained-frontier} remain even
when no interval is required. The $\Delta$ term accounts for the cost of
the first pull, which cannot be discarded uniformly over small noise
levels. The length constraint increases the order of the optimal regret
only once $\ell$ falls below a constant multiple of
$\sigma\sqrt{\Delta/[\Delta+(\sigma^2/\Delta)\log(1+\Gamma)]}$.
When $\sigma^2\log(1+\Gamma)\gg\Delta^2$, this transition is of order
$\Delta/\sqrt{\log(1+\Gamma)}$. The attaining policy uses the nominal gap scale
$\Delta$, not the actual gap or the identity of the better arm.
This is permitted for the minimax benchmark on $\cF_\Delta$;
Algorithm~\ref{alg:two-arm-balanced-ucb-ci} instead does not use $\Delta$
in its sampling rule for a supplied length target.

\begin{proof}
	Let $R=\sup_{\mu\in\cF_\Delta}\cR_\mu(\cA)$. Compare the two
	instances $\mu=(1/2,1/2-\Delta)$ and
	$\mu'=(1/2,1/2+\Delta)$, so the better arm is different in the
	two instances. The first action has the same law under both, giving
	$R\ge\Delta/2$. Write $N_2=N_2(T)$ and $E=\{N_2>T/2\}$.
	The regret at $\mu$ is at least
	$(\Delta T/2)\PP_{\mu,\cA}(E)$ and that at $\mu'$ is at least
	$(\Delta T/2)\PP_{\mu',\cA}(E^c)$. By the adaptive Gaussian KL
	identity \eqref{eq:kl-design-energy-general},
	\[
		\KL(\cP_{\mu,\cA},\cP_{\mu',\cA})
		=\frac{2\Delta^2}{\sigma^2}\E_{\mu,\cA}N_2
		=\frac{2\Delta}{\sigma^2}\cR_{\mu}(\cA).
	\]
	The Bretagnolle--Huber inequality therefore gives
	$R\ge(\Delta T/8)\exp(-2\Delta R/\sigma^2)$.
	For $x=2\Delta R/\sigma^2$ this reads $xe^x\ge \Gamma/4$.
	For any $u\ge0$ and $y=\frac12\log(1+u)$, one has
	$ye^y=t\log t\le t(t-1)\le u$, where $t=\sqrt{1+u}$.
	Applying this inequality at $u=\Gamma/4$ gives
	$x\ge\frac12\log(1+\Gamma/4)\ge\frac18\log(1+\Gamma)$.
	This proves the unconstrained lower bound. Under the length
	constraint, Theorem~\ref{thm:tab-inst-dep-lb} also gives
	$\sqrt R\,\ell\gtrsim_\alpha\sigma\sqrt{\Delta}$.
	Taking the maximum of the lower bounds proves the lower rate in
	\eqref{eq:two-arm-constrained-frontier}.

	For the upper bound, set $z=z_{1-\alpha/2}$ and
	\[
	q=\lceil4z^2\sigma^2/\ell^2\rceil,
	\qquad
	p=\lceil16(\sigma^2/\Delta^2)\log(1+\Gamma)\rceil,
	\qquad
	n=\min\{\lfloor T/2\rfloor,\max\{q,p\}\}.
	\]
	Pull each arm $n$ times, construct the Gaussian interval from
	these samples, and play the arm with the larger initial sample
	mean thereafter. Since $\ell\ge2z\sigma/\sqrt{\lfloor T/2\rfloor}$ gives $q\le\lfloor T/2\rfloor$, we have $n\ge q$, so the interval has exact coverage
	$1-\alpha$ and length at most $\ell$. Its deterministic design
	incurs regret at most $\Delta n\le\Delta(q+p)$.
	If $n=\lfloor T/2\rfloor$, at most one further pull incurs regret.
	Otherwise $n\ge p$, and the difference of the two exploration
	means is Gaussian with variance $2\sigma^2/n$ and absolute mean
	at least $\Delta/2$. Its probability of the wrong sign is at most
	$\exp(-n\Delta^2/(16\sigma^2))\le(1+\Gamma)^{-1}$.
	The remaining regret is then bounded by
	$T\Delta/(1+\Gamma)\le\sigma^2/\Delta$. These bounds give
	\eqref{eq:two-arm-constrained-frontier}.

	Finally, to bound the smallest feasible length, place the larger
	absolute loading on the suboptimal arm of an instance with means
	$1/2$ and $1/2-\Delta$. Raise the suboptimal mean by
	$h=(1-2\alpha)\sigma/\sqrt T\le\Delta/2$, which stays in
	$\cF_\Delta$. The KL divergence is at most $Th^2/(2\sigma^2)$
	for any policy. Pinsker's inequality gives total variation at
	most $(1-2\alpha)/2$, and the target separation is at least
	$h/\sqrt2$. Lemma~\ref{lem:two-point-ci} yields the claimed length
	lower bound.
\end{proof}

\subsection{Proofs for Section~\ref{sec:fixed-action-eval}: fixed-action evaluation}
\label{app:proofs-fixed-action}

The fixed-action result needs alternatives that change the value at the query action without revealing that change cheaply elsewhere. We first verify this condition in concrete models; the remaining proofs show how it leads to a lower bound and how direct sampling matches it.

\subsubsection{Examples satisfying Assumption~\ref{assump:fixed-action-gap}}
\label{app:fixed-action-examples}

We verify the three examples given after
Assumption~\ref{assump:fixed-action-gap}.

\paragraph{(a) $K$-armed bandits.}
Let $\cF=[0,1]^K$ with $K\ge3$, let $x_0=e_a$, and fix $\Delta\in(0,\tfrac12]$.
Let $f_1$ have mean $\tfrac12$ at an arm $b\ne a$ and mean $\tfrac12-\Delta$ at
every other arm, and take $g=e_a$. For Part~\ref{cond:fa-pair}, $g(x_0)=1$,
and $f_1(x)\ge f_1^\star-\Delta/2$ holds only at $x=e_b$, where $g$ vanishes;
moreover, $f_1+\phi g\in[0,1]^K$ for $0<\phi\le\Delta$, since the mean of arm
$a$ stays in $[\tfrac12-\Delta,\tfrac12]$. For Part~\ref{cond:fa-switch}, let
$f_3$ be obtained from $f_1$ by raising the mean of an arm $c\notin\{a,b\}$ to
$\tfrac12+\tfrac\Delta2$. Then $U=\{e_c\}$, $f_1(e_c)=\tfrac12-\Delta<
f_1^\star-\Delta/2$, $g\equiv0$ on $U$, and $\|f_3-f_1\|_\infty=3\Delta/2\le
2\Delta$. Moreover, $f_3^\star=\tfrac12+\tfrac\Delta2=f_1^\star+\Delta/2$ is
attained only at $e_c\in U$, and $f_3+\phi g\in[0,1]^K$ for $0<\phi\le\Delta$.
Since $\Delta\le\tfrac12$, all means lie in $[0,\tfrac34]$.

\paragraph{(b) Linear bandits with linearly independent actions.}
Let $\cX=\{x_1,\ldots,x_n\}\subset\R^d$ consist of $n\ge3$ linearly
independent actions, let $f_\theta(x)=\langle x,\theta\rangle$, and let
$\Theta=\R^d$. By linear independence, the map
$\theta\mapsto(\langle x_i,\theta\rangle)_{i\in[n]}$ from $\R^d$ to $\R^n$ is
surjective. Hence the instances $f_1$ and $f_3$ of (a), with $n$ arms, are
realized by some $\theta_1,\theta_3\in\R^d$, and the direction $g$ is induced
by some $v\in\R^d$ with $\langle x_i,v\rangle=g(x_i)$. Since
$f_\theta+\phi g=f_{\theta+\phi v}$, all perturbed instances belong to $\cF$,
and the verification in (a) applies verbatim.

\paragraph{(c) Lipschitz bandits.}
Let $\cF=\cH(1,L)$ on $\cX=[0,1]$; see Definition~\ref{def:holder-ball}. Write
$\tau_{c,h}(x)=(1-|x-c|/h)_+$ for the triangular bump of height one and half-width $h$
centered at $c$, set $h=3\Delta/(2L)$, and assume $\Delta\le L/9$, so that
$h\le\tfrac16$. Choose $b$, $x_0$, and $c$ in $[h,1-h]$ at pairwise distance
at least $2h$, for instance $b=h$, $x_0=3h$, and $c=5h$, and take
\[
f_1=\Delta\,\tau_{b,h},
\qquad
g=\tau_{x_0,h},
\qquad
f_3=f_1+\tfrac32\Delta\,\tau_{c,h},
\qquad
U=(c-h,c+h).
\]
Every function below is a continuous piecewise-linear combination of triangular bumps
with disjoint supports, so its Lipschitz constant is its largest slope.

For Part~\ref{cond:fa-pair}, $f_1^\star=\Delta$ is attained at $b$, and
$f_1(x_0)=0=f_1^\star-\Delta$. The set $\{f_1\ge f_1^\star-\Delta/2\}$ lies in
the support of $\tau_{b,h}$, on which $g$ vanishes, and $g(x_0)=1$. For
$0<\phi\le\Delta$, the function $f_1+\phi g$ has slopes at most
$\Delta/h=2L/3\le L$ and sup-norm at most $\Delta\le L$, so it belongs to
$\cH(1,L)$.

For Part~\ref{cond:fa-switch}, the disagreement region of $f_3$ and $f_1$ is
$U$, on which $f_1=0<f_1^\star-\Delta/2$ and $g\equiv0$. Moreover,
$\|f_3-f_1\|_\infty=\tfrac32\Delta\le2\Delta$, and
$f_3^\star=\tfrac32\Delta=f_1^\star+\Delta/2$ is attained only at $c\in U$,
since $f_3=f_1\le\Delta$ outside $U$. Finally, $f_3$ and $f_3+\phi g$ for
$0<\phi\le\Delta$ have slopes at most $\tfrac32\Delta/h=L$ and sup-norm at
most $\tfrac32\Delta\le L$, so they belong to $\cH(1,L)$.

For $\cH(\beta,L)$ on $[0,1]^d$, the same construction applies with the triangular bumps
replaced by $\psi((x-c)/h)$ for a fixed smooth bump $\psi$ and
$h\asymp(\Delta/L)^{1/\beta}$, provided $\Delta$ is small enough that three
disjoint supports fit in $[0,1]^d$.

\subsubsection{Proof of Theorem~\ref{thm:fix-action-lb}}
\label{app:fixed-action-assumption}

\paragraph{Role of the assumption.}
Both parts are needed. Without Part~\ref{cond:fa-switch} the conclusion below
is false: if $\cF$ consists of instances sharing one known optimal action, a
policy may play that action at every round, incur zero regret at every
instance, and report the fixed range of $f(x_0)$ over $\cF$ as a valid
interval, making the product vanish. The requirement $g\equiv0$ on $U$ is
equally essential; were the optimum displaced onto the target action itself,
Condition~\ref{cond:optimal-preservation} would force every admissible
perturbation to vanish at $x_0$, the separation at $f_3$ would be zero, and
one would have to fall back on a direct two-point comparison at the Wald
scale, as the two-armed bound of Section~\ref{sec:two-arm} does. In particular
Part~\ref{cond:fa-switch} needs an action to displace the optimum onto, so
$|\cX|\ge3$.

\begin{proof}
	We apply Theorem~\ref{thm:minimax-master} with $J=2$ and the two pairs
	$(f_1,\cG)$ and $(f_3,\cG')$, where $\cG=\cG'=\{g\}$ for the single
	direction $g$ of Assumption~\ref{assump:fixed-action-gap}. Set
	$C_0=24e^{4}$ in \eqref{eq:fa-horizon}.

	\medskip
	\noindent
	\emph{Step 1: The pair at $f_1$.}
	As computed in the proof ideas of Theorem~\ref{thm:fix-action-lb} (see \eqref{eq:fa-pointwise-budget}), the
	family $\cG=\{g\}$ with $c_\cG=\Delta$ is regret-incurring at $f_1$ with
	$M(\cG)=1$ and $\Lambda(\cG)=1$. Its price is bounded on both
	sides: \eqref{eq:fa-pointwise-budget} gives
	$\kappa_{f_1}(\cG)\le2/\Delta$, while evaluating the ratio in
	\eqref{eq:price-def} at $x=x_0$, where $g(x_0)=1$ and
	$r_{f_1}(x_0)=\Delta$, gives $\kappa_{f_1}(\cG)\ge1/\Delta$. Hence
	\begin{equation}
		\frac{1}{\Delta}
		\;\le\;
		\kappa_{f_1}(\cG)
		\;\le\;
		\frac{2}{\Delta},
		\qquad
		\Omega_{f_1}(\cG)
		=
		\frac{1}{\sqrt{\kappa_{f_1}(\cG)}}
		\;\ge\;
		\sqrt{\frac{\Delta}{2}} .
		\label{eq:fixed-action-kappa-two-sided}
	\end{equation}
	The threshold attached to this pair by Theorem~\ref{thm:minimax-master} is
	\begin{equation}
		r_1
		=
		\frac{(1-2\alpha)^2\sigma^2}{c_\cG^2}
		\frac{M(\cG)}{\kappa_{f_1}(\cG)}
		=
		\frac{(1-2\alpha)^2\sigma^2}{\Delta^2\,\kappa_{f_1}(\cG)}
		\;\le\;
		\frac{(1-2\alpha)^2\sigma^2}{\Delta},
		\label{eq:fixed-action-floor-threshold}
	\end{equation}
	the last step by the lower bound in
	\eqref{eq:fixed-action-kappa-two-sided}. The upper bound on $r_1$ is what
	Step~3 uses; the lower bound on $\kappa_{f_1}(\cG)$ is what makes it
	available.

	\medskip
	\noindent
	\emph{Step 2: The pair at $f_3$.}
	Take $\cG'=\{g\}$ at the base instance $f_3$, again with
	$c_{\cG'}=\Delta$. Admissibility is the last clause of
	Part~\ref{cond:fa-switch}. For Condition~\ref{cond:optimal-preservation},
	$\argmax f_3\subseteq U$ by Part~\ref{cond:fa-switch} and $g\equiv0$ on $U$
	by \eqref{eq:fa-switch}, so $g$ vanishes on $\argmax f_3$. For the price,
	let $x$ be any action with $g(x)\ne0$. Then $x\notin U$, so
	$f_3(x)=f_1(x)$, and $f_1(x)<f_1^\star-\tfrac{\Delta}{2}$ by
	\eqref{eq:fa-pair-target}; combined with
	$f_3^\star=f_1^\star+\tfrac{\Delta}{2}$ this gives
	\begin{equation}
		r_{f_3}(x)
		=
		f_3^\star-f_1(x)
		\;>\;
		\Big(f_1^\star+\frac{\Delta}{2}\Big)
		-
		\Big(f_1^\star-\frac{\Delta}{2}\Big)
		=
		\Delta .
		\label{eq:fixed-action-f3-price}
	\end{equation}
	Hence $g(x)^2\le\idc\{g(x)\ne0\}\le r_{f_3}(x)/\Delta$ for every $x$, so
	$\kappa_{f_3}(\cG')\le1/\Delta$ and $M(\cG')=1$. Since $x_0\notin U$ we
	have $f_3(x_0)=f_1(x_0)$, so $r_{f_3}(x_0)=\tfrac32\Delta$; evaluating
	\eqref{eq:price-def} there gives the matching lower bound
	$\kappa_{f_3}(\cG')\ge2/(3\Delta)$. The target loading is unchanged,
	$\Lambda(\cG')=|g(x_0)|=1$. Therefore
	\[
	\Omega_{f_3}(\cG')
	=
	\frac{1}{\sqrt{\kappa_{f_3}(\cG')}}
	\;\ge\;
	\sqrt{\Delta},
	\qquad
	r_2
	=
	\frac{(1-2\alpha)^2\sigma^2}{\Delta^2\,\kappa_{f_3}(\cG')}
	\;\le\;
	\frac{3(1-2\alpha)^2\sigma^2}{2\Delta} .
	\]

	\medskip
	\noindent
	\emph{Step 3: Verification of the regret condition
		\eqref{eq:multi-base-regret-condition}.}
	Let $\cA$ be any nonanticipating policy and suppose
	$\cR_{f_1}(\cA)<r_1$; we show $\cR_{f_3}(\cA)\ge r_2$. By
	\eqref{eq:fa-switch}, every $x\in U$ satisfies
	$f_1(x)<f_1^\star-\tfrac{\Delta}{2}$, that is,
	$r_{f_1}(x)>\tfrac{\Delta}{2}$. Writing
	$N_U=\sum_{t=1}^T\idc\{X_t\in U\}$, we therefore have
	$\tfrac{\Delta}{2}\,\E_{f_1,\cA}[N_U]\le\cR_{f_1}(\cA)<r_1$, so that, by
	the bound on $r_1$ in \eqref{eq:fixed-action-floor-threshold},
	\begin{equation}
		\E_{f_1,\cA}[N_U]
		\;<\;
		\frac{2r_1}{\Delta}
		\;\le\;
		\frac{2(1-2\alpha)^2\sigma^2}{\Delta^2}
		\;\le\;
		\frac{2\sigma^2}{\Delta^2}.
		\label{eq:fixed-action-switch-starved}
	\end{equation}
	Since $f_3-f_1$ vanishes off $U$ and $\|f_3-f_1\|_\infty\le2\Delta$, the
	adaptive Gaussian KL identity \eqref{eq:kl-design-energy-general} applied
	to the perturbation $f_3-f_1$ gives
	\begin{equation}
		\KL\big(\cP_{f_1,\cA},\cP_{f_3,\cA}\big)
		=
		\frac{1}{2\sigma^2}
		\E_{f_1,\cA}\sum_{t=1}^T\big(f_3-f_1\big)(X_t)^2
		\;\le\;
		\frac{(2\Delta)^2}{2\sigma^2}\,\E_{f_1,\cA}[N_U]
		\;<\;
		4 .
		\label{eq:fixed-action-switch-kl}
	\end{equation}
	Let $E=\{N_U\le T/2\}$. By Markov's inequality and
	\eqref{eq:fixed-action-switch-starved},
	$\cP_{f_1,\cA}(E^c)\le2\,\E_{f_1,\cA}[N_U]/T<4\sigma^2/(\Delta^2T)$, while
	the Bretagnolle--Huber inequality \citep{tsybakov2009introduction} and
	\eqref{eq:fixed-action-switch-kl} give
	$\cP_{f_1,\cA}(E^c)+\cP_{f_3,\cA}(E)\ge\tfrac12e^{-4}$. Hence, using
	$T\ge16e^{4}\sigma^2/\Delta^2$ from \eqref{eq:fa-horizon},
	\begin{equation}
		\cP_{f_3,\cA}(E)
		\;\ge\;
		\frac{e^{-4}}{2}-\frac{4\sigma^2}{\Delta^2T}
		\;\ge\;
		\frac{e^{-4}}{4}.
		\label{eq:fixed-action-switch-event}
	\end{equation}
	On $E$, at least $T/2$ rounds play actions outside $U$, where
	$f_3=f_1\le f_1^\star=f_3^\star-\tfrac{\Delta}{2}$, so each such round
	incurs regret at least $\tfrac{\Delta}{2}$ under $f_3$. Therefore
	\begin{equation}
		\cR_{f_3}(\cA)
		\;\ge\;
		\frac{\Delta}{2}\cdot\frac{T}{2}\cdot\cP_{f_3,\cA}(E)
		\;\ge\;
		\frac{e^{-4}}{16}\,\Delta T
		\;\ge\;
		\frac{3(1-2\alpha)^2\sigma^2}{2\Delta}
		\;\ge\;
		r_2 ,
		\label{eq:fixed-action-switch-regret}
	\end{equation}
	the second-to-last inequality holding because
	$T\ge24e^{4}\sigma^2/\Delta^2\ge24e^{4}(1-2\alpha)^2\sigma^2/\Delta^2$.
	Thus every policy satisfies $\cR_{f_1}(\cA)\ge r_1$ or
	$\cR_{f_3}(\cA)\ge r_2$, which is
	\eqref{eq:multi-base-regret-condition} for $J=2$.

	\medskip
	\noindent
	\emph{Step 4: Conclusion.}
	The collection $\{(f_1,\cG),(f_3,\cG')\}$ satisfies the hypotheses of
	Theorem~\ref{thm:minimax-master}, with
	\[
	\min\{\Omega_{f_1}(\cG),\Omega_{f_3}(\cG')\}\ge\sqrt{\Delta/2}.
	\]
	Since the
	loading class is the singleton $\Xi=\{\delta_{x_0}\}$, the conclusion
	\eqref{eq:minimax-fixed-collection} reads
	\[
	\inf_{\cA,\CI_\alpha}
	\sup_{f\in\cF}
	\sqrt{\cR_f(\cA)}\,
	\Len_f\big(\CI_\alpha(\cA,\T)\big)
	\;\ge\;
	\frac{(1-2\alpha)^2}{2}\,\sigma\sqrt{\frac{\Delta}{2}}
	=
	\frac{(1-2\alpha)^2}{2\sqrt2}\,\sigma\sqrt{\Delta},
	\]
	which is \eqref{eq:fixed-action-lb}.
\end{proof}

\subsubsection{Proof of Theorem~\ref{thm:action-eva-ub}}
\begin{proof}
	Fix $f\in\cF$. By construction, Phase~I samples $x_0$ exactly $n_0$
	times on a deterministic schedule. Hence $N^{\exp}=n_0$ is nonrandom.
	During Phase~I,
	\[
	Y_t=f(x_0)+\varepsilon_t,
	\qquad
	\varepsilon_t\stackrel{\mathrm{i.i.d.}}{\sim}\cN(0,\sigma^2),
	\]
	so the Phase-I average satisfies
	\begin{equation}
		\widehat\T^{\exp}-f(x_0)
		\sim
		\cN\left(0,\frac{\sigma^2}{n_0}\right).
		\label{eq:fixed-action-upper-gaussian}
	\end{equation}
	The reported interval is therefore the exact two-sided Gaussian Wald
	interval, so it has coverage exactly $1-\alpha$. Its length is
	deterministic:
	\begin{equation}
		\Len_f(\CI_\alpha)
		=
		\frac{2z_{1-\alpha/2}\sigma}{\sqrt{n_0}}.
		\label{eq:fixed-action-proof-upper-length}
	\end{equation}
	By \eqref{eq:fixed-action-n0},
	\[
	n_0
	\ge
	\frac{4z_{1-\alpha/2}^2\sigma^2}{\Lmax^2},
	\]
	and hence
	\[
	\frac{2z_{1-\alpha/2}\sigma}{\sqrt{n_0}}
	\le
	\Lmax.
	\]
	This proves part~(i).

	We next bound regret. Decompose the regret into the forced-exploration
	part and the regret-control part:
	\begin{equation}
		\cR_f(\cA)
		=
		\cR_f^{\exp}(\cA)
		+
		\cR_f^{\rm ctrl}(\cA).
		\label{eq:fixed-action-regret-decomp}
	\end{equation}
	During Phase~I, the algorithm always samples $x_0$. By
	Assumption~\ref{assump:fixed-action-upper-gap}, each such pull incurs
	instantaneous regret at most $C_{\rm up}\Delta$. Therefore
	\begin{equation}
		\cR_f^{\exp}(\cA)
		\le
		C_{\rm up}\Delta n_0 .
		\label{eq:fixed-action-proof-phase1-regret}
	\end{equation}
	During Phase~II, the algorithm runs $\cA_{\cF}$ for at most $T$ rounds.
	By the definition of $\cR_{\rm ctrl}(T)$,
	\begin{equation}
		\cR_f^{\rm ctrl}(\cA)
		\le
		\cR_{\rm ctrl}(T).
		\label{eq:fixed-action-proof-phase2-regret}
	\end{equation}
	Combining \eqref{eq:fixed-action-regret-decomp},
	\eqref{eq:fixed-action-proof-phase1-regret}, and
	\eqref{eq:fixed-action-proof-phase2-regret}, we obtain
	\begin{equation}
		\cR_f(\cA)
		\le
		C_{\rm up}\Delta n_0+\cR_{\rm ctrl}(T).
		\label{eq:fixed-action-regret-before-product}
	\end{equation}

	Since $n_0\le4z_{1-\alpha/2}^2\sigma^2/\Lmax^2+1$, this gives \eqref{eq:fixed-action-upper-regret} and proves part~(ii). Now multiply the regret bound by the exact squared length. Using
	\eqref{eq:fixed-action-proof-upper-length} and
	\eqref{eq:fixed-action-regret-before-product},
	\begin{align}
		\cR_f(\cA)\Len_f(\CI_\alpha)^2
		&\le
		\left(
		C_{\rm up}\Delta n_0+\cR_{\rm ctrl}(T)
		\right)
		\frac{4z_{1-\alpha/2}^2\sigma^2}{n_0}
		\nonumber \\
		&=
		4C_{\rm up}z_{1-\alpha/2}^2\sigma^2\Delta
		+
		\frac{4z_{1-\alpha/2}^2\sigma^2}{n_0}
		\cR_{\rm ctrl}(T).
		\label{eq:fixed-action-product-before-ceiling}
	\end{align}
	Again by \eqref{eq:fixed-action-n0},
	\[
	\frac{4z_{1-\alpha/2}^2\sigma^2}{n_0}
	\le
	\Lmax^2 .
	\]
	Therefore,
	\begin{equation}
		\cR_f(\cA)\Len_f(\CI_\alpha)^2
		\le
		4C_{\rm up}z_{1-\alpha/2}^2\sigma^2\Delta
		+
		\Lmax^2\cR_{\rm ctrl}(T).
		\label{eq:fixed-action-product-square}
	\end{equation}
	This holds for every $f\in\cF$.

	Finally, under \eqref{eq:fixed-action-Lmax-condition},
	\[
	\Lmax^2\cR_{\rm ctrl}(T)
	\le
	z_{1-\alpha/2}^2\sigma^2\Delta.
	\]
	Substituting this into the upper bound yields
	\[
	\sup_{f\in\cF}
	\sqrt{\cR_f(\cA)}
	\cdot
	\Len_f(\CI_\alpha)
	\le
	\left(
	4C_{\rm up}z_{1-\alpha/2}^2\sigma^2\Delta
	+
	z_{1-\alpha/2}^2\sigma^2\Delta
	\right)^{1/2},
	\]
	which is exactly
	\[
	z_{1-\alpha/2}\sigma\sqrt{\Delta}\,
	\sqrt{4C_{\rm up}+1}.
	\]
	This proves part~(iii).
\end{proof}

\subsubsection{Proof of Corollary~\ref{cor:sparse-fixed-action-functional}}

\begin{proof}
	We prove the lower and upper bounds separately.

	\medskip
	\noindent
	\emph{Lower bound.}
	Let
	\[
	\ell^\star\in\argmax_{1\le \ell\le s}|\xi_\ell|.
	\]
	Since $\sum_{\ell=1}^{s}\xi_\ell^2=1$, we have
	\begin{equation}
		|\xi_{\ell^\star}|
		\ge
		\frac{1}{\sqrt{s}} .
		\label{eq:sparse-max-coeff}
	\end{equation}
	Apply Assumption~\ref{assump:fixed-action-gap} at the action
	$x_{\ell^\star}$, let $f_1$, $g$ and $f_3$ be the instances and the
	direction that it provides, and set $f_0=f_1$. We run the same
	two-instance dichotomy as in the proof of Theorem~\ref{thm:fix-action-lb}
	with threshold $R_\star=\sigma^2/\Delta$. Consider first the case
	$\cR_{f_1}(\cA)\ge R_\star$. For $0<\phi\le\Delta$,
	Part~\ref{cond:fa-pair} of the assumption gives
	$f_2:=f_0+\phi g\in\cF$. As in the proof of
	Theorem~\ref{thm:fix-action-lb},
	\[
	g(x)^2
	\le
	\frac{2}{\Delta}r_{f_0}(x),
	\qquad x\in\cX.
	\]
	Hence, for any nonanticipating policy $\cA$,
	\begin{equation}
		\cI_\cA(g)
		=
		\E_{f_0,\cA}\sum_{t=1}^T g(X_t)^2
		\le
		\frac{2}{\Delta}\cR_{f_0}(\cA).
		\label{eq:sparse-lb-energy}
	\end{equation}
	Since $g(x_{\ell^\star})=1$ and, by the hypothesis of
	Corollary~\ref{cor:sparse-fixed-action-functional}, $g(x_j)=0$ for
	$j\ne\ell^\star$, the target separation for the sparse functional is
	\begin{equation}
		|\T(f_2)-\T(f_0)|
		=
		\phi\,\Bigl|\sum_{\ell=1}^{s}\xi_\ell\,g(x_\ell)\Bigr|
		=
		|\xi_{\ell^\star}|\phi
		\ge
		\frac{\phi}{\sqrt{s}} .
		\label{eq:sparse-lb-separation}
	\end{equation}

	By the adaptive Gaussian KL identity \eqref{eq:kl-design-energy-general} and \eqref{eq:sparse-lb-energy},
	\begin{equation}
		\KL(\cP_{f_0,\cA},\cP_{f_2,\cA})
		=
		\frac{\phi^2}{2\sigma^2}\cI_\cA(g)
		\le
		\frac{\phi^2}{\sigma^2\Delta}\cR_{f_0}(\cA).
		\label{eq:sparse-lb-kl}
	\end{equation}
	Choose
	\[
	\phi
	=
	c_\alpha\sigma
	\sqrt{
		\frac{\Delta}{\cR_{f_0}(\cA)}
	},
	\]
	with $c_\alpha\in(0,1]$ small enough depending only on $\alpha$. Since
	$\cR_{f_0}(\cA)\ge R_\star=\sigma^2/\Delta$, this choice satisfies
	$\phi\le\Delta$, so $f_2\in\cF$ at this amplitude. Then Pinsker's
	inequality gives
	\[
	\TV(\cP_{f_0,\cA},\cP_{f_2,\cA})
	\le
	\frac{1-2\alpha}{2}.
	\]
	The two-point confidence-interval inequality
	\eqref{eq:CI-lb-1}, together with
	\eqref{eq:sparse-lb-separation}, gives
	\begin{equation}
		\Len_{f_0}\big(\CI_\alpha(\cA,\T)\big)
		\ge
		c
		\frac{\phi}{\sqrt{s}},
		\label{eq:sparse-lb-length}
	\end{equation}
	for a constant $c>0$ depending only on $\alpha$. Multiplying by
	$\sqrt{\cR_{f_0}(\cA)}$ yields
	\[
	\sqrt{\cR_{f_0}(\cA)}
	\Len_{f_0}\big(\CI_\alpha(\cA,\T)\big)
	\ge
	c_s\sigma\sqrt{\Delta},
	\]
	where $c_s>0$ depends only on $s$ and $\alpha$.

	In the complementary case $\cR_{f_1}(\cA)<R_\star$, Steps~2 and~3 of the
	proof of Theorem~\ref{thm:fix-action-lb} apply verbatim at
	$x_{\ell^\star}$: the displaced instance $f_3$ satisfies
	$\cR_{f_3}(\cA)\ge r_2$ by \eqref{eq:fixed-action-switch-regret}, and the
	family $\{g\}$ is regret-incurring at $f_3$ with
	$M=1$, $\kappa_{f_3}\le1/\Delta$ and, since $g$ vanishes at the other
	target actions, separation
	$\Lambda(\{g\})=|\xi_{\ell^\star}|\ge1/\sqrt s$. Hence
	$\Omega_{f_3}(\{g\})\ge\sqrt{\Delta/s}$, and applying
	Theorem~\ref{thm:geometric-local} at $f_3$ gives
	\[
	\sqrt{\cR_{f_3}(\cA)}\,
	\Len_{f_3}\big(\CI_\alpha(\cA,\T)\big)
	\ge
	\frac{(1-2\alpha)^2}{2}\,\sigma\sqrt{\frac{\Delta}{s}}.
	\]
	Since $f_1,f_3\in\cF$, taking the supremum over
	$f\in\cF$ and then the infimum over $\cA$ and $\CI_\alpha$ proves the
	lower bound in \eqref{eq:sparse-fixed-action-rate} in either case.
	Equivalently, the two pairs $(f_1,\{g\})$ and $(f_3,\{g\})$ form a
	collection to which Theorem~\ref{thm:minimax-master} applies, with
	$\min_j\Omega\ge\sqrt{\Delta/(2s)}$.

	\medskip
	\noindent
	\emph{Upper bound.}
	We use a direct extension of
	Algorithm~\ref{alg:balanced-fixed-action}. Set
	\begin{equation}
		n_0
		=
		\left\lceil
		\frac{4z_{1-\alpha/2}^2\sigma^2}{\Lmax^2}
		\right\rceil,
		\label{eq:sparse-fixed-action-n0}
	\end{equation}
	and suppose $sn_0\le T$. In Phase I, sample each target action
	$x_\ell$, $\ell=1,\ldots,s$, exactly $n_0$ times. Let
	$\widehat f_\ell^{\exp}$ be the corresponding sample average, and output
	\[
	\widehat\T
	=
	\sum_{\ell=1}^{s}\xi_\ell\widehat f_\ell^{\exp}.
	\]
	Because the Phase-I allocation is deterministic,
	\[
	\widehat f_\ell^{\exp}-f(x_\ell)
	\sim
	\cN\left(0,\frac{\sigma^2}{n_0}\right),
	\qquad
	\ell=1,\ldots,s,
	\]
	independently across $\ell$. Therefore
	\[
	\widehat\T-\T(f)
	\sim
	\cN\left(
	0,
	\frac{\sigma^2}{n_0}
	\sum_{\ell=1}^{s}\xi_\ell^2
	\right)
	=
	\cN\left(0,\frac{\sigma^2}{n_0}\right).
	\]
	Hence the Wald interval
	\[
	\CI_\alpha
	=
	\left[
	\widehat\T
	\pm
	\frac{z_{1-\alpha/2}\sigma}{\sqrt{n_0}}
	\right]
	\]
	has exact coverage $1-\alpha$ and deterministic length
	\[
	\Len_f(\CI_\alpha)
	=
	\frac{2z_{1-\alpha/2}\sigma}{\sqrt{n_0}}
	\le
	\Lmax.
	\]

	It remains to bound regret. During Phase I, each action $x_\ell$ is sampled
	$n_0$ times. By Assumption~\ref{assump:fixed-action-upper-gap}, each pull
	of any $x_\ell$ incurs regret at most $C_{\rm up}\Delta$. Therefore
	\[
	\cR_f^{\exp}(\cA)
	\le
	sC_{\rm up}\Delta n_0.
	\]
	After Phase I, run the regret-control algorithm $\cA_{\cF}$ for the
	remaining rounds. Its regret contribution is at most
	$\cR_{\rm ctrl}(T)$. Thus
	\[
	\cR_f(\cA)
	\le
	sC_{\rm up}\Delta n_0+\cR_{\rm ctrl}(T).
	\]
	Multiplying by the exact squared interval length,
	\begin{align}
		\cR_f(\cA)\Len_f(\CI_\alpha)^2
		&\le
		\left(
		sC_{\rm up}\Delta n_0+\cR_{\rm ctrl}(T)
		\right)
		\frac{4z_{1-\alpha/2}^2\sigma^2}{n_0}
		\nonumber \\
		&=
		4sC_{\rm up}z_{1-\alpha/2}^2\sigma^2\Delta
		+
		\frac{4z_{1-\alpha/2}^2\sigma^2}{n_0}
		\cR_{\rm ctrl}(T)
		\nonumber \\
		&\le
		4sC_{\rm up}z_{1-\alpha/2}^2\sigma^2\Delta
		+
		\Lmax^2\cR_{\rm ctrl}(T),
		\label{eq:sparse-upper-product-sharp}
	\end{align}
	where the last step uses
	$n_0\ge4z_{1-\alpha/2}^2\sigma^2/\Lmax^2$. If
	\[
	\Lmax
	\le
	z_{1-\alpha/2}\sigma
	\sqrt{
		\frac{\Delta}{\cR_{\rm ctrl}(T)}
	},
	\]
	then
	\[
	\Lmax^2\cR_{\rm ctrl}(T)
	\le
	z_{1-\alpha/2}^2\sigma^2\Delta.
	\]
	Substituting into \eqref{eq:sparse-upper-product-sharp} gives
	\[
	\sup_{f\in\cF}
	\sqrt{\cR_f(\cA)}
	\Len_f(\CI_\alpha)
	\le
	z_{1-\alpha/2}\sigma\sqrt{\Delta}
	\sqrt{4sC_{\rm up}+1}.
	\]
	Since $s=O(1)$, this proves the upper bound in
	\eqref{eq:sparse-fixed-action-rate}.
\end{proof}

\subsection{Proofs for Section~\ref{sec:mab}: \texorpdfstring{$K$}{K}-armed bandits}
\label{app:proofs-mab}

The proofs distinguish the geometry of a supplied contrast from the cost of supporting all fixed contrasts. For a supplied contrast, the lower bound uses a weighted perturbation and the upper bound accounts separately for gap certification, the inference block, and UCB. Maximizing over loadings gives the second lower bound, which is matched by balanced sampling.

\subsubsection{Proof of Theorem~\ref{thm:mab-inst-dep-lb-a}}\label{app:proof-mab-inst-dep-lb-a}

\begin{proof}
	Write $S=\sum_{k=1}^{K-1}|\xi|_{(k+1)}\sqrt{\Delta_k}$. For $K=2$ the
	claim follows from the proof of Theorem~\ref{thm:tab-inst-dep-lb} with
	$\Delta=\Delta_1\le4/9<\tfrac12$: every instance used there lies in
	$[0,1]^2$ and has gap in $[\Delta_1/2,\Delta_1]$, and hence lies in
	$\cP(\{\Delta_1\})$.
	Assume $K\ge3$ throughout. To keep the notation light, the instances
	below are written before a common shift: every instance is translated by
	$\tfrac32\Delta_{K-1}$ in all coordinates. The shift changes neither gaps,
	nor KL divergences, nor differences of target values, and the last
	paragraph of the proof checks that the shifted instances lie in
	$[0,1]^K$; membership in $\cP(\{\Delta_k\})$ below refers to the shifted
	instances.
	We apply Theorem~\ref{thm:minimax-master} with $J=2$. Steps~1 and~2
	construct the two pairs $(\mu,\cG)$ and $(\mu',\cG')$ and compute their
	thresholds $r_1,r_2$ and coefficients
	$\Omega_{\mu}(\cG),\Omega_{\mu'}(\cG')$; Step~3 verifies the regret
	condition \eqref{eq:multi-base-regret-condition} for this collection by a
	Bretagnolle--Huber change-of-measure argument, showing that a policy whose regret at
	$\mu$ falls below $r_1$ has acquired negligible design energy on the
	smallest-gap arm and must therefore pay regret of order $\Delta_1T$ at
	$\mu'$. Step~4 collects the constants.

	\medskip
	\noindent
	\emph{Step 1: Base instance and family, and their geometry.}
	Let $i^\star$ be an index with $|\xi_{i^\star}|=|\xi|_{(1)}$, and let
	$j_1,\ldots,j_{K-1}$ denote the remaining arms, ordered so that
	$|\xi_{j_k}|=|\xi|_{(k+1)}$ for $k=1,\ldots,K-1$. Define
	\[
	\mu_{i^\star}=0,
	\qquad
	\mu_{j_k}=-\Delta_k,
	\qquad k=1,\ldots,K-1,
	\]
	so that $i^\star$ is the unique optimal arm, $r_{\mu}(e_{j_k})=\Delta_k$,
	and $\mu\in\cP(\{\Delta_k\})$. Take the singleton family
	\[
	g=\sum_{k=1}^{K-1}\operatorname{sgn}(\xi_{j_k})\sqrt{\Delta_k}\,e_{j_k},
	\qquad
	\cG=\{g\},
	\qquad
	c_\cG=\tfrac12\sqrt{\Delta_1}.
	\]
	We verify Definition~\ref{def:family-price}. \emph{Admissibility:} for
	$0<\phi\le c_\cG$ and every $k$, the perturbation moves arm $j_k$ by
	$|\phi\,g(e_{j_k})|\le\tfrac12\sqrt{\Delta_1\Delta_k}\le\tfrac12\Delta_k$,
	in the direction $\operatorname{sgn}(\xi_{j_k})$, so
	\[
	\mu_{j_k}+\phi\,g(e_{j_k})
	\;\le\;
	-\Delta_k+\tfrac12\Delta_k
	\;=\;
	-\tfrac12\Delta_k
	\;<\;0=\mu_{i^\star},
	\]
	and the gap of arm $j_k$ under $\mu+\phi g$ lies in
	$[\tfrac12\Delta_k,\tfrac32\Delta_k]\subseteq[\tfrac12\Delta_k,2\Delta_k]$;
	hence $\mu+\phi g\in\cP(\{\Delta_k\})$ with $i^\star$ still uniquely
	optimal. (The perturbation may change the order of the suboptimal arms,
	but not membership in the class: if $\gamma_k\in[\tfrac12\Delta_k,2\Delta_k]$
	for each $k$, then, because $\Delta_1\le\cdots\le\Delta_{K-1}$, at most
	$k-1$ of the $\gamma_j$ lie below $\tfrac12\Delta_k$ and at least $k$ of
	them lie at or below $2\Delta_k$, so the $k$-th smallest of
	$\gamma_1,\ldots,\gamma_{K-1}$ also lies in
	$[\tfrac12\Delta_k,2\Delta_k]$.)
	\emph{Vanishing at the optimum:} $g(e_{i^\star})=0$. \emph{Price:} for
	each suboptimal arm, $g(e_{j_k})^2/r_{\mu}(e_{j_k})=\Delta_k/\Delta_k=1$,
	so the pointwise budget \eqref{eq:pointwise-budget} holds with equality and
	\[
	\kappa_{\mu}(\cG)=1,
	\qquad
	M(\cG)=1 .
	\]
	With the singleton loading class $\Xi=\{\xi\}$, the sign alignment gives
	\[
	\Lambda(\cG)
	=
	|\langle\xi,g\rangle|
	=
	\sum_{k=1}^{K-1}|\xi_{j_k}|\sqrt{\Delta_k}
	=
	S,
	\qquad
	\Omega_{\mu}(\cG)=S .
	\]
	With $c_\cG=\tfrac12\sqrt{\Delta_1}$ and $M(\cG)/\kappa_{\mu}(\cG)=1$,
	the threshold attached to this pair by
	Theorem~\ref{thm:minimax-master} is
	\begin{equation}
		r_1
		=
		\frac{(1-2\alpha)^2\sigma^2}{c_\cG^2}
		\frac{M(\cG)}{\kappa_{\mu}(\cG)}
		=
		\frac{4(1-2\alpha)^2\sigma^2}{\Delta_1}.
		\label{eq:mab-fixed-dir-floor}
	\end{equation}

	\medskip
	\noindent
	\emph{Step 2: The second instance and its family.}
	Define the second instance $\mu'$ by raising only arm $j_1$:
	\[
	\mu'_{j_1}=\tfrac34\Delta_1,
	\qquad
	\mu'_{a}=\mu_{a}
	\ \text{ for } a\ne j_1 .
	\]
	Under $\mu'$ the unique optimal arm is $j_1$; its gap to $i^\star$ is
	$\tfrac34\Delta_1\in[\tfrac12\Delta_1,2\Delta_1]$ and to $j_k$ ($k\ge2$) is
	$\tfrac34\Delta_1+\Delta_k$, which lies in
	$[\Delta_k,\tfrac74\Delta_k]\subseteq[\tfrac12\Delta_k,2\Delta_k]$ because
	$\Delta_1\le\Delta_k$; the ordering of the gaps is preserved, so
	$\mu'\in\cP(\{\Delta_k\})$. The height $\tfrac34\Delta_1$ is chosen
	strictly below $\Delta_1$ so that the perturbed instances built at $\mu'$
	below remain inside the class with room to spare.

	We now build the analogous family at $\mu'$. The suboptimal arms of
	$\mu'$ are $i^\star$, with gap $\tfrac34\Delta_1$, and
	$j_2,\ldots,j_{K-1}$, with gaps $\tfrac34\Delta_1+\Delta_k\ge\Delta_k$.
	Take
	\[
	g'
	=
	\operatorname{sgn}(\xi_{i^\star})\sqrt{\Delta_1}\,e_{i^\star}
	+
	\sum_{k=2}^{K-1}\operatorname{sgn}(\xi_{j_k})\sqrt{\Delta_k}\,e_{j_k},
	\qquad
	\cG'=\{g'\},
	\qquad
	c_{\cG'}=\tfrac18\sqrt{\Delta_1}.
	\]
	The verification of Definition~\ref{def:family-price} is as in Step~1,
	with the smaller admissible amplitude providing the slack that the
	boundary of $\cP(\{\Delta_k\})$ requires. First, $g'$ vanishes at the
	optimal arm $j_1$. Next, for $0<\phi\le c_{\cG'}$ the perturbation moves
	arm $i^\star$ by at most $\tfrac18\Delta_1$ and arm $j_k$ by at most
	$\tfrac18\sqrt{\Delta_1\Delta_k}\le\tfrac18\Delta_k$, in either direction,
	so the perturbed gaps satisfy
	\[
	\tfrac58\Delta_1
	\;\le\;
	\tfrac34\Delta_1\pm\tfrac18\Delta_1
	\;\le\;
	\tfrac78\Delta_1,
	\qquad
	\tfrac58\Delta_k
	\;\le\;
	\tfrac34\Delta_1+\Delta_k\pm\tfrac18\Delta_k
	\;\le\;
	\tfrac{15}{8}\Delta_k,
	\]
	the last inequality using $\Delta_1\le\Delta_k$. All perturbed gaps
	therefore lie in $[\tfrac12\Delta_k,2\Delta_k]$ and remain positive, so,
	by the ordering argument of Step~1,
	$\mu'+\phi g'\in\cP(\{\Delta_k\})$ with $j_1$ still uniquely optimal.
	Finally the price ratios are
	$g'(e_{i^\star})^2/r_{\mu'}(e_{i^\star})
	=\Delta_1/(\tfrac34\Delta_1)=\tfrac43$ and
	$g'(e_{j_k})^2/r_{\mu'}(e_{j_k})
	=\Delta_k/(\tfrac34\Delta_1+\Delta_k)\le1$, so
	$\kappa_{\mu'}(\cG')=\tfrac43$ and $M(\cG')=1$. The separation is
	\[
	\Lambda(\cG')
	=
	|\xi_{i^\star}|\sqrt{\Delta_1}
	+
	\sum_{k=2}^{K-1}|\xi_{j_k}|\sqrt{\Delta_k}
	\;\ge\;
	\sum_{k=2}^{K-1}|\xi|_{(k+1)}\sqrt{\Delta_k}
	=:
	S' .
	\]
	Since $K\ge3$ and both sequences $\{|\xi|_{(k)}\}$ and
	$\{\sqrt{\Delta_k}\}$ are nondecreasing, the term lost in passing from
	$S$ to $S'$ is dominated by a retained term,
	$|\xi|_{(2)}\sqrt{\Delta_1}\le|\xi|_{(3)}\sqrt{\Delta_2}\le S'$, whence
	\begin{equation}
		S'\;\ge\;\frac{S}{2}.
		\label{eq:mab-fixed-dir-Sprime}
	\end{equation}
	With $c_{\cG'}=\tfrac18\sqrt{\Delta_1}$ and
	$M(\cG')/\kappa_{\mu'}(\cG')=\tfrac34$, the threshold attached to the
	second pair is
	\begin{equation}
		r_2
		=
		\frac{(1-2\alpha)^2\sigma^2}{c_{\cG'}^2}
		\frac{M(\cG')}{\kappa_{\mu'}(\cG')}
		=
		48(1-2\alpha)^2\frac{\sigma^2}{\Delta_1},
		\label{eq:mab-fixed-dir-floor-two}
	\end{equation}
	and the coefficient is
	$\Omega_{\mu'}(\cG')=\tfrac{\sqrt3}{2}\,\Lambda(\cG')
	\ge\tfrac{\sqrt3}{2}S'\ge\tfrac{\sqrt3}{4}S$ by
	\eqref{eq:mab-fixed-dir-Sprime}.

	\medskip
	\noindent
	\emph{Step 3: Verification of the regret condition
		\eqref{eq:multi-base-regret-condition}.}
	Let $\cA$ be any nonanticipating policy and suppose
	$\cR_{\mu}(\cA)<r_1$; we show $\cR_{\mu'}(\cA)\ge r_2$. In this regime
	the smallest-gap arm is sampled only rarely:
	\begin{equation}
		\E_{\mu}\big[N_{j_1}(T)\big]
		\;\le\;
		\frac{\cR_{\mu}(\cA)}{\Delta_1}
		\;<\;
		\frac{4(1-2\alpha)^2\sigma^2}{\Delta_1^2}
		\;\le\;
		\frac{4\sigma^2}{\Delta_1^2}.
		\label{eq:mab-fixed-dir-starved-swap}
	\end{equation}
	By Lemma~\ref{lem:kl-two-arm} (the
	design-weighted KL identity, which holds verbatim for $K$ arms) and
	\eqref{eq:mab-fixed-dir-starved-swap}, since $\mu$ and $\mu'$ differ
	only in coordinate $j_1$, by $\tfrac74\Delta_1$,
	\[
	\KL\big(\cP_{\mu,\cA},\cP_{\mu',\cA}\big)
	=
	\E_{\mu}\big[N_{j_1}(T)\big]\,
	\frac{(\tfrac74\Delta_1)^2}{2\sigma^2}
	\;<\;
	\frac{49}{8}(1-2\alpha)^2
	\;\le\;
	8 .
	\]
	Let $A=\{N_{j_1}(T)>T/2\}$. Markov's inequality and
	\eqref{eq:mab-fixed-dir-starved-swap} give
	$\cP_{\mu,\cA}(A)\le2\,\E_{\mu}[N_{j_1}(T)]/T\le8\sigma^2/(\Delta_1^2T)$,
	and the Bretagnolle--Huber inequality
	\citep{tsybakov2009introduction} gives
	$\cP_{\mu,\cA}(A)+\cP_{\mu',\cA}(A^c)\ge\tfrac12e^{-8}$. Hence,
	provided $T\ge32e^{8}\sigma^2/\Delta_1^2$,
	\[
	\cP_{\mu',\cA}\big(N_{j_1}(T)\le T/2\big)
	\;\ge\;
	\tfrac12e^{-8}-\frac{8\sigma^2}{\Delta_1^2T}
	\;\ge\;
	\tfrac14e^{-8}.
	\]
	On this event, at least $T/2$ pulls land on arms whose gap under $\mu'$
	is at least $\tfrac34\Delta_1$, so
	\begin{equation}
		\cR_{\mu'}(\cA)
		\;\ge\;
		\frac34\Delta_1\cdot\frac{T}{2}\cdot
		\cP_{\mu',\cA}\big(N_{j_1}(T)\le T/2\big)
		\;\ge\;
		\frac{3e^{-8}}{32}\,\Delta_1T .
		\label{eq:mab-fixed-dir-swap-regret}
	\end{equation}
	Comparing \eqref{eq:mab-fixed-dir-swap-regret} with
	\eqref{eq:mab-fixed-dir-floor-two}, we get $\cR_{\mu'}(\cA)\ge r_2$ as
	soon as $T\ge512\,e^{8}(1-2\alpha)^2\sigma^2/\Delta_1^2$. Taking
	$C_0=512\,e^{8}$ in the horizon condition covers this and the requirement
	$T\ge32e^{8}\sigma^2/\Delta_1^2$ used above. Hence every policy satisfies
	$\cR_{\mu}(\cA)\ge r_1$ or $\cR_{\mu'}(\cA)\ge r_2$, which is
	\eqref{eq:multi-base-regret-condition} for $J=2$.

	\medskip
	\noindent
	\emph{Step 4: Conclusion.}
	The collection $\{(\mu,\cG),(\mu',\cG')\}$ satisfies the hypotheses of
	Theorem~\ref{thm:minimax-master} with
	\[
	\min\{\Omega_{\mu}(\cG),\Omega_{\mu'}(\cG')\}
	\ge\tfrac{\sqrt3}{4}S.
	\]
	Since the loading class is the singleton
	$\Xi=\{\xi\}$ and $\cF=\cP(\{\Delta_k\})$, the conclusion
	\eqref{eq:minimax-fixed-collection} reads
	\[
	\inf_{\cA,\CI_\alpha}
	\sup_{\mu\in\cP(\{\Delta_k\})}
	\sqrt{\cR_\mu(\cA)}\cdot
	\Len_\mu\big(\CI_\alpha(\cA,\T_\xi)\big)
	\;\ge\;
	\frac{(1-2\alpha)^2}{2}\,\sigma\cdot\frac{\sqrt3}{4}S
	=
	\frac{\sqrt3\,(1-2\alpha)^2}{8}\,\sigma S,
	\]
	which is \eqref{eq:mab-fixed-dir-lb}.

	It remains to check the range of the shifted instances. With
	$M=\Delta_{K-1}$, the coordinates of both base instances and of all their
	perturbations in Steps~1 and~2 lie in $[-\tfrac32M,\tfrac34M]$ before the
	shift, hence in $[0,\tfrac94M]\subseteq[0,1]$ after it, since $M\le4/9$.
\end{proof}

\subsubsection{Proof of Theorem~\ref{thm:adaptive-ci-stopping-arm-floor}}

\begin{proof}
	Couple each arm $i$ with an i.i.d.\ stream
	$(Z_{i,s})_{s\ge1}\sim\cN(\mu_i,\sigma^2)$, the $s$-th pull of arm $i$
	revealing $Z_{i,s}$. Write $L=\log(2KT/\delta)=\log(2KT^3)$ and
	$r(n)=\sigma\sqrt{2L/n}$, and define the concentration event
	\begin{equation*}
		\cE
		=
		\Big\{
		\Big|\tfrac1s\textstyle\sum_{u\le s}Z_{i,u}-\mu_i\Big|
		\le r(s)
		\ \ \forall i\in[K],\ \forall\,1\le s\le T
		\Big\}.
	\end{equation*}
	For each $(i,s)$, the Gaussian tail bound gives failure probability at most
	$2e^{-L}=\delta/(KT)$; a union bound over $KT$ pairs yields
	$\PP(\cE^c)\le\delta=T^{-2}$.

	\medskip\noindent
	\textbf{Step 1: Phase I.}
	\begin{Lemma}[Certified gap estimation]
		\label{lem:certified-gap-resolution}
		On $\cE$: (i) $i^\star$ is never eliminated, and Phase~I terminates with
		$\widehat i=i^\star$; (ii) each $j_k$ is eliminated no later than the
		round in which $N_{j_k}$ first reaches $n_k^\circ$, so it is pulled at
		most $n_k^\circ$ times; (iii) the total number of Phase-I rounds is at
		most $2\sum_kn_k^\circ+1$, and the Phase-I regret is at most
		$\sum_k\Delta_kn_k^\circ$; (iv) the stored gap estimates satisfy
		$\tfrac12\Delta_k<\widehat\Delta_{j_k}<\tfrac32\Delta_k$ for every $k$,
		and consequently
		$\tfrac12\bar\Delta_i<\widetilde\Delta_i<\tfrac32\bar\Delta_i$ for every
		$i$.
	\end{Lemma}

	\begin{proof}
		Throughout, note that the rule ``pull the least-sampled active arm''
		keeps the counts of active arms within one of each other, and eliminated
		arms never return.

		\emph{(i)} While $i^\star\in\cS$, for any $\widehat i_t$ we have, on
		$\cE$,
		$\underline\Delta_{i^\star}
		=\widehat\mu_{\widehat i_t}-{\rm rad}_{\widehat i_t}
		-\widehat\mu_{i^\star}-{\rm rad}_{i^\star}
		\le\mu_{\widehat i_t}-\mu_{i^\star}\le0$,
		so the elimination test $\underline\Delta_{i^\star}>0$ never fires.

		\emph{(ii)} Consider the round in which $N_{j_k}$ first equals
		$n_k^\circ$ (if $j_k$ survives that long). All active arms then have
		count at least $n_k^\circ-1\ge162\sigma^2L/\Delta_k^2$, so every active
		radius is at most $r(n_k^\circ-1)\le\Delta_k/9$. On $\cE$,
		$\widehat\mu_{i^\star}-{\rm rad}_{i^\star}
		\ge\mu_{i^\star}-2{\rm rad}_{i^\star}
		\ge\mu_{i^\star}-\tfrac29\Delta_k
		>\mu_{j_k}
		\ge\widehat\mu_{j_k}-{\rm rad}_{j_k}$,
		so $j_k\ne\widehat i_t$ and $j_k$ is tested this round. Moreover,
		$\underline\Delta_{j_k}
		\ge\widehat\mu_{i^\star}-{\rm rad}_{i^\star}
		-\widehat\mu_{j_k}-{\rm rad}_{j_k}
		\ge\Delta_k-2{\rm rad}_{i^\star}-2{\rm rad}_{j_k}
		\ge\tfrac59\Delta_k>0$,
		and ${\rm rad}_{j_k}\le\Delta_k/9\le\tfrac15\cdot\tfrac59\Delta_k
		\le\underline\Delta_{j_k}/5$, so the test fires and $j_k$ is
		eliminated.

		\emph{(iii)} Suboptimal pulls total at most $\sum_kn_k^\circ$ by (ii),
		and $i^\star$'s count exceeds that of the last-eliminated arm by at most
		one, hence is at most $n_1^\circ+1$ (as $n_k^\circ$ is decreasing in
		$\Delta_k$). Only suboptimal pulls incur regret, giving the two bounds. Finally,
		since $2\sum_kn_k^\circ+1<T$ by
		\eqref{eq:horizon-condition-fixed-direction}, the round cap of Phase~I
		is never reached; hence, by (ii), every $j_k$ is eliminated, and by (i)
		the surviving arm is $\widehat i=i^\star$.

		\emph{(iv)} At the elimination time $\tau_k$ of $j_k$, on $\cE$,
		$\underline\Delta_{j_k}(\tau_k)
		\le\mu_{\widehat i_{\tau_k}}-\mu_{j_k}\le\Delta_k$, so the fired test
		gives ${\rm rad}_{j_k,\tau_k}\le\Delta_k/5$; hence
		$|\bar\mu_{j_k}-\mu_{j_k}|\le\Delta_k/5$. For $i^\star$: while $j_1$ was
		active, $N_{i^\star}\ge\max\{N_{j_1}(\tau_1)-1,1\}\ge\tfrac12N_{j_1}(\tau_1)$
		(each arm is pulled once at initialization, so all counts are at least
		one), whence at termination
		${\rm rad}_{i^\star}\le\sqrt2\,r\big(N_{j_1}(\tau_1)\big)
		=\sqrt2\,{\rm rad}_{j_1,\tau_1}\le\sqrt2\,\Delta_1/5$, and
		$|\bar\mu_{i^\star}-\mu_{i^\star}|\le\sqrt2\Delta_1/5$. Therefore
		\[
		|\widehat\Delta_{j_k}-\Delta_k|
		\le
		|\bar\mu_{i^\star}-\mu_{i^\star}|+|\bar\mu_{j_k}-\mu_{j_k}|
		\le
		\frac{\sqrt2\,\Delta_1+\Delta_k}{5}
		\le
		\frac{1+\sqrt2}{5}\,\Delta_k
		<
		\frac{\Delta_k}{2}.
		\]
		In particular $\widehat\Delta_{\min}\in(\tfrac12\Delta_1,\tfrac32\Delta_1)$,
		which gives the statement for $\widetilde\Delta$.
	\end{proof}

	\medskip\noindent
	\textbf{Step 2: Phase II completes on $\cE$.}
	By Lemma~\ref{lem:certified-gap-resolution}(iv), $\widehat\Delta_{\min}>0$
	on $\cE$, and
	$\widetilde S\le\sqrt{3/2}\,S_+$,
	$\widetilde W:=\sum_i|\xi_i|/\sqrt{\widetilde\Delta_i}\le\sqrt2\,W_+$.
	Hence the Phase-II budget satisfies
	\begin{equation}
		\sum_in_i
		\le
		\frac{4z_{1-\alpha/2}^2\sigma^2}{\Lmax^2}\,\widetilde S\widetilde W+K
		\le
		\frac{4\sqrt3\,z_{1-\alpha/2}^2\sigma^2\,W_+S_+}{\Lmax^2}+K,
		\label{eq:phase2-budget}
	\end{equation}
	which together with Lemma~\ref{lem:certified-gap-resolution}(iii) and the
	horizon condition \eqref{eq:horizon-condition-fixed-direction} shows that
	Phase~II completes within the horizon on $\cE$.

	\medskip\noindent
	\textbf{Step 3: Coverage and length.}
	The sample sizes $(n_i)$ and the completion indicator are measurable with
	respect to the Phase-I data, and the Phase-II schedule is deterministic
	given Phase~I. Moreover, let $N^{\rm I}=(N^{\rm I}_1,\ldots,N^{\rm I}_K)$
	denote the arm counts at the end of Phase~I. For each fixed
	$m\in\mathbb N^K$, the event $\{N^{\rm I}=m\}$ and the Phase-I data on it
	are functions of $(Z_{i,s})_{s\le m_i,\,i\in[K]}$ (and of any independent
	tie-breaking randomization), which are independent of
	$(Z_{i,m_i+s})_{s\ge1,\,i\in[K]}$. Hence, conditional on the Phase-I data
	and on completion, the Phase-II observations
	$Z_{i,N^{\rm I}_i+1},\ldots,Z_{i,N^{\rm I}_i+n_i}$ are independent
	$\cN(\mu_i,\sigma^2)$ draws with fixed counts, so
	\[
	\widehat\T_\xi-\T_\xi(\mu)
	\;\Big|\;\text{Phase I}
	\;\sim\;
	\cN\Big(0,\ \sigma^2\!\!\sum_{i:\xi_i\ne0}\frac{\xi_i^2}{n_i}\Big),
	\]
	and the reported interval is the exact Wald interval: conditional coverage
	is exactly $1-\alpha$. Its length is deterministic given Phase~I and, since
	$n_i\ge(4z_{1-\alpha/2}^2\sigma^2/\Lmax^2)\,\widetilde S\,
	|\xi_i|/\sqrt{\widetilde\Delta_i}$,
	\[
	\sum_{i:\xi_i\ne0}\frac{\xi_i^2}{n_i}
	\le
	\frac{\Lmax^2}{4z_{1-\alpha/2}^2\sigma^2\,\widetilde S}
	\sum_i|\xi_i|\sqrt{\widetilde\Delta_i}
	=
	\frac{\Lmax^2}{4z_{1-\alpha/2}^2\sigma^2},
	\qquad\text{so}\qquad
	\Len(\CI_\alpha)\le \Lmax.
	\]
	On the fallback branch, $\mu\in[0,1]^K$ gives
	$|\T_\xi(\mu)|\le\|\xi\|_1$, so $[-\|\xi\|_1,\|\xi\|_1]$ always covers;
	overall coverage is therefore at least $1-\alpha$. The fallback is reached
	on three branches: the Phase-I horizon cutoff, $\widehat\Delta_{\min}\le0$,
	and insufficient remaining rounds. On $\cE$ none of them occurs. Indeed, on
	$\cE$ Lemma~\ref{lem:certified-gap-resolution} shows that Phase~I certifies
	every gap within $2\sum_k n_k^\circ+1$ rounds, so the cutoff in the
	\textbf{while} loop is not reached and $\widehat\Delta_{\min}>0$; and the
	horizon condition \eqref{eq:horizon-condition-fixed-direction} leaves at
	least $\sum_in_i$ rounds for Phase~II. Since the fallback can therefore
	occur only on $\cE^c$, and $\|\xi\|_1\le\sqrt K$,
	\[
	\Len_\mu(\CI_\alpha)
	\le
	\Lmax+2\sqrt K\,\PP(\cE^c)
	\le
	\Lmax+2\sqrt K\,T^{-2},
	\]
	proving (i).

	\medskip\noindent
	\textbf{Step 4: Regret.}
	Since the ordered gaps of $\mu$ are $\Delta_1\le\cdots\le\Delta_{K-1}$,
	every per-round regret is at most $\mu_{(1)}-\mu_{(K)}=\Delta_{K-1}$. We
	bound the three phases on $\cE$ and add
	$\Delta_{K-1}T\cdot\PP(\cE^c)\le\Delta_{K-1}T^{-1}$ for $\cE^c$.

	\emph{Phase I:} by Lemma~\ref{lem:certified-gap-resolution}(iii) and
	$n_k^\circ\le162\sigma^2L/\Delta_k^2+2$,
	\[
	\cR_{\rm I}
	\le
	\sum_k\Delta_kn_k^\circ
	\le
	162\sum_k\frac{\sigma^2L}{\Delta_k}+2\sum_k\Delta_k .
	\]

	\emph{Phase II:} write $z=z_{1-\alpha/2}$. Using
	$n_{j_k}\le(4z^2\sigma^2/\Lmax^2)\widetilde S\,
	|\xi_{j_k}|/\sqrt{\widetilde\Delta_{j_k}}+1$,
	$\widetilde\Delta_{j_k}>\Delta_k/2$ (so
	$\Delta_k/\sqrt{\widetilde\Delta_{j_k}}<\sqrt{2\Delta_k}$),
	$\widetilde S\le\sqrt{3/2}\,S_+$, and
	$\sum_k|\xi_{j_k}|\sqrt{\Delta_k}\le S_+$,
	\[
	\cR_{\rm II}
	\le
	\sum_kn_{j_k}\Delta_k
	\le
	\frac{4z^2\sigma^2}{\Lmax^2}\sqrt{\tfrac32}\,S_+\cdot
	\sqrt2\sum_k|\xi_{j_k}|\sqrt{\Delta_k}
	+\sum_k\Delta_k
	\le
	\frac{4\sqrt3\,z^2\sigma^2S_+^2}{\Lmax^2}
	+\sum_k\Delta_k .
	\]

	\emph{Phase III:} let $G$ be the event that, for all $s\le T$, the $s$-sample
	mean of $i^\star$ plus $\sigma\sqrt{4\log T/s}$ is at least
	$\mu_{i^\star}$, and each suboptimal $s$-sample mean is at most its mean
	plus $\sigma\sqrt{4\log T/s}$. Each $s$-sample mean minus its mean is
	$\cN(0,\sigma^2/s)$ and $\Phi(-x)\le\tfrac12e^{-x^2/2}$ for $x\ge0$, so
	each of these $KT$ events fails with probability at most $\tfrac12T^{-2}$,
	and $\PP(G^c)\le K/(2T)$. Set
	$u_k=\lfloor16\sigma^2\log T/\Delta_k^2\rfloor+1$, so that
	$2\sigma\sqrt{4\log T/u_k}<\Delta_k$ strictly. On $G$, if
	$N_{j_k}\ge u_k$, the UCB index of $j_k$ is at most
	$\mu_{j_k}+2\sigma\sqrt{4\log T/N_{j_k}}<\mu_{j_k}+\Delta_k=\mu_{i^\star}$,
	whereas the index of $i^\star$ is at least $\mu_{i^\star}$. Hence $j_k$ is
	not pulled by the UCB rule once its total count reaches $u_k$, so its
	Phase-III pulls are at most $u_k$, and
	\[
	\cR_{\rm III}
	\le
	\sum_k\Delta_ku_k+\Delta_{K-1}T\,\PP(G^c)
	\le
	16\sum_k\frac{\sigma^2\log T}{\Delta_k}
	+\sum_k\Delta_k+\tfrac K2\Delta_{K-1}.
	\]

	Summing, using $\log T\le L$, $\sum_k\Delta_k\le(K-1)\Delta_{K-1}$, and
	collecting the constant-order terms
	($4\sum_k\Delta_k+\tfrac K2\Delta_{K-1}+\Delta_{K-1}T^{-1}\le6K\Delta_{K-1}$),
	\[
	\cR_\mu(\cA)
	\le
	\frac{4\sqrt3\,z^2\sigma^2S_+^2}{\Lmax^2}
	+178\sum_k\frac{\sigma^2L}{\Delta_k}
	+6K\Delta_{K-1},
	\]
	which is \eqref{eq:fixed-dir-regret-explicit}.

	\medskip\noindent
	\textbf{Step 5: Tradeoff.}
	Under the first condition in \eqref{eq:fixed-dir-domination}, the last two
	terms of \eqref{eq:fixed-dir-regret-explicit} are at most
	$z^2\sigma^2S_+^2/\Lmax^2$, so
	$\cR_\mu(\cA)\le(4\sqrt3+1)z^2\sigma^2S_+^2/\Lmax^2
	\le8z^2\sigma^2S_+^2/\Lmax^2$, and
	$\sqrt{\cR_\mu(\cA)}\le2\sqrt2\,z\sigma S_+/\Lmax$. Combining with (i),
	\[
	\sqrt{\cR_\mu(\cA)}\cdot\Len_\mu(\CI_\alpha)
	\le
	2\sqrt2\,z\sigma S_+
	\Big(1+\frac{2\sqrt K}{T^2\Lmax}\Big).
	\]
	The horizon condition gives $T\ge2K$, so $2\sqrt K/T\le\sqrt{2/T}\le\sqrt2$,
	and with $T\Lmax\ge34$,
	$2\sqrt K/(T^2\Lmax)\le\sqrt2/34$; hence the product is at most
	$2\sqrt2\,(1+\sqrt2/34)\,z\sigma S_+\le3\,z\sigma S_+$, proving (iii).
\end{proof}

\subsubsection{Proof of Proposition~\ref{prop:fixed-dir-matching}}
\begin{proof}
	Fix a labeling with the optimal arm carrying $|\xi|_{(m)}$. The remaining
	coordinates, sorted increasingly, are dominated termwise by
	$(|\xi|_{(2)},\ldots,|\xi|_{(K)})$, since deleting one entry from a sorted
	list can only shift smaller values into each position. By the rearrangement
	inequality, $\sum_k|\xi_{j_k}|\sqrt{\Delta_k}$ is maximized by the sorted
	pairing and hence is at most $S(\xi,\Delta)$. For the optimal-arm term,
	$|\xi_{i^\star}|\sqrt{\Delta_1}\le|\xi|_{(K)}\sqrt{\Delta_{K-1}}
	\le S(\xi,\Delta)$. Adding the two gives
	$S_+(\xi,\Delta)\le 2S(\xi,\Delta)$ for any labeling of the nominal gaps.
		For each actual instance, compare $D_k$ with $\Delta_k$ under the same
	labeling. The definition of $S_+$ gives
	$S_+(\xi,D)\le\sqrt2\,S_+(\xi,\Delta)$ because $D_k\le2\Delta_k$ for
	every $k$, including $k=1$ for the optimal-arm contribution. Hence $S_+(\xi,D)\le2\sqrt2\,S(\xi,\Delta)$.
	Theorem~\ref{thm:adaptive-ci-stopping-arm-floor}(i) and~(iii) now
	apply at every instance with the same target $\Lmax$. Taking the
	supremum proves the claim.
\end{proof}

\subsubsection{Proof of Theorem~\ref{thm:mab-uniform-dir-lb}}\label{app:proof-mab-uniform-dir-lb}

\begin{proof}
	The hypotheses of Theorem~\ref{thm:mab-inst-dep-lb-a} hold for every fixed
	loading, since its horizon condition $T\ge C_0\sigma^2/\Delta_1^2$ and its
	confidence-level restriction $\alpha\in(0,\tfrac12)$ do not depend on
	$\xi$. Note also that the two base instances $\mu,\mu'$ constructed
	there do depend on $\xi$, through the assignment of loadings to arms; this
	is harmless, because the supremum over $\mu$ is taken inside the supremum
	over $\xi$. By Theorem~\ref{thm:mab-inst-dep-lb-a}, then, for every fixed
	$\xi\in\bbS^{K-1}$,
	\[
	\inf_{\cA,\CI_\alpha}
	\sup_{\mu\in\cP(\{\Delta_k\}_{k=1}^{K-1})}
	\sqrt{\cR_\mu(\cA)}
	\Len_\mu\big(\CI_\alpha(\cA,\T_\xi)\big)
	\gtrsim
	\sigma
	\sum_{k=1}^{K-1}|\xi|_{(k+1)}\sqrt{\Delta_k}.
	\]
	Therefore,
	\[
	\inf_{\cA,\CI_\alpha}
	\sup_{\xi\in\bbS^{K-1}}
	\sup_{\mu\in\cP(\{\Delta_k\}_{k=1}^{K-1})}
	\sqrt{\cR_\mu(\cA)}
	\Len_\mu\big(\CI_\alpha(\cA,\T_\xi)\big)
	\gtrsim
	\sigma
	\sup_{\xi\in\bbS^{K-1}}
	\sum_{k=1}^{K-1}|\xi|_{(k+1)}\sqrt{\Delta_k}.
	\]
	Let $a_k=|\xi|_{(k)}$. Then
	\(0\le a_1\le\cdots\le a_K\) and \(\sum_{k=1}^K a_k^2=1\). By
	Cauchy--Schwarz,
	\[
	\sum_{k=1}^{K-1}a_{k+1}\sqrt{\Delta_k}
	\le
	\left(\sum_{k=1}^{K-1}a_{k+1}^2\right)^{1/2}
	\left(\sum_{k=1}^{K-1}\Delta_k\right)^{1/2}
	\le
	\sqrt{\sum_{k=1}^{K-1}\Delta_k}.
	\]
	Equality is attained by taking
	\[
	a_1=0,
	\qquad
	a_{k+1}
	=
	\frac{\sqrt{\Delta_k}}
	{\sqrt{\sum_{\ell=1}^{K-1}\Delta_\ell}},
	\qquad
	k=1,\ldots,K-1,
	\]
	which is ordered because
	\(\Delta_1\le\cdots\le\Delta_{K-1}\). Hence
	\[
	\sup_{\xi\in\bbS^{K-1}}
	\sum_{k=1}^{K-1}|\xi|_{(k+1)}\sqrt{\Delta_k}
	=
	\sqrt{\sum_{k=1}^{K-1}\Delta_k}.
	\]
	Substituting this into the preceding display proves
	\eqref{eq:mab-uniform-dir-lb}.
\end{proof}

\subsubsection{Proof of Corollary~\ref{cor:mab-instance-indep}}
\label{app:proof-mab-instance-indep}

\begin{proof}
	For $K=2$ the claim follows from Theorem~\ref{thm:tab-inst-dep-lb} with
	$\Delta=\tfrac14$, because $\cF_{1/4}\subset[0,1]^2$: a procedure valid over
	$[0,1]^2$ is valid over $\cF_{1/4}$, and the supremum over $[0,1]^2$
	dominates the supremum over $\cF_{1/4}$. Assume $K\ge3$, set
	$\Delta_1=\cdots=\Delta_{K-1}=\tfrac14$, and fix $\xi\in\bbS^{K-1}$. Let
	$(\mu,\cG)$ and $(\mu',\cG')$ be the two pairs constructed for this
	$\xi$ in Steps~1 and~2 of the proof of
	Theorem~\ref{thm:mab-inst-dep-lb-a}, write $\mathbf 1=(1,\ldots,1)^\top$,
	and set $\tilde\mu_j=\mu_j+\tfrac12\mathbf 1$, $j=0,1$. We apply
	Theorem~\ref{thm:minimax-master} with $\cF=[0,1]^K$, $\Xi=\{\xi\}$, and
	the collection $\{(\tilde\mu,\cG),(\tilde\mu',\cG')\}$.

	Adding a common constant to all means changes neither the optimal arm nor
	the gaps $r_\mu(e_i)=\max_a\mu_a-\mu_i$, and it leaves the perturbation
	directions unchanged. Hence vanishing at the optimum, the prices, the
	separations, the coefficients, and the thresholds $r_1,r_2$ computed in
	Steps~1 and~2 carry over to the translated pairs. For admissibility, the
	coordinates of $\mu$ and $\mu'$ lie in $\{-\tfrac14,0,\tfrac3{16}\}$,
	and the admissible amplitudes move each coordinate by at most
	$\tfrac12\sqrt{\Delta_1\Delta_k}=\tfrac18$ at $\mu$ and
	$\tfrac18\sqrt{\Delta_1\Delta_k}=\tfrac1{32}$ at $\mu'$. Therefore
	$\tilde\mu,\tilde\mu'$, and all instances $\tilde\mu+\phi g$ with
	$0<\phi\le c_\cG$ and $\tilde\mu'+\phi g'$ with $0<\phi\le c_{\cG'}$,
	have coordinates in $[\tfrac18,\tfrac{11}{16}]\subset[0,1]$.

	It remains to verify the regret condition
	\eqref{eq:multi-base-regret-condition}. Step~3 of the proof of
	Theorem~\ref{thm:mab-inst-dep-lb-a} applies verbatim to the pair
	$(\tilde\mu,\tilde\mu')$ and an arbitrary policy, because it uses the
	two instances only through their gaps and through their difference
	$\tilde\mu'-\tilde\mu=\mu'-\mu$, which determines the divergence in
	Lemma~\ref{lem:kl-two-arm}. Its horizon requirement
	$T\ge C_0\sigma^2/\Delta_1^2=16C_0\sigma^2$ holds once $C_1\ge16C_0$.
	Theorem~\ref{thm:minimax-master} and the coefficient bounds of Step~4
	of that proof therefore give
	\begin{equation*}
		\inf_{\cA,\CI_\alpha}
		\sup_{\mu\in[0,1]^K}
		\sqrt{\cR_\mu(\cA)}\cdot
		\Len_\mu\big(\CI_\alpha(\cA,\T_\xi)\big)
		\;\ge\;
		\frac{\sqrt3\,(1-2\alpha)^2}{8}\,\sigma
		\sum_{k=1}^{K-1}|\xi|_{(k+1)}\sqrt{\Delta_k}
		=
		\frac{\sqrt3\,(1-2\alpha)^2}{16}\,\sigma
		\sum_{k=1}^{K-1}|\xi|_{(k+1)},
	\end{equation*}
	where the infimum is over all policies and all procedures valid over
	$[0,1]^K$. The left-hand side of \eqref{eq:mab-instance-indep} is at least
	the supremum over $\xi\in\bbS^{K-1}$ of the left-hand side above. By
	Cauchy--Schwarz,
	$\sup_{\xi\in\bbS^{K-1}}\sum_{k=1}^{K-1}|\xi|_{(k+1)}=\sqrt{K-1}$, attained
	when $K-1$ entries of $\xi$ equal $(K-1)^{-1/2}$ and the remaining entry is
	zero. Since $\sqrt{K-1}\ge\sqrt{K/2}$ for $K\ge2$, this gives
	\eqref{eq:mab-instance-indep}.
\end{proof}

\subsubsection{Proof of Theorem~\ref{thm:any-direction-upper-mab}}

\begin{proof}
	\emph{Step 1: coverage and length.}
	Phase~I pulls each arm on a deterministic round-robin schedule until every
	arm has exactly $n_0$ exploration pulls; since $T\ge Kn_0$, Phase~I
	completes, and $N_i^{\exp}=n_0$ for all $i$ is nonrandom. Hence, for every
	fixed $\xi\in\bbS^{K-1}$, the exploration means are independent with
	$\widehat\mu_i^{\exp}-\mu_i\sim\cN(0,\sigma^2/n_0)$, so
	\[
	\widehat\T_\xi-\T_\xi(\mu)
	=
	\sum_{i=1}^K\xi_i\big(\widehat\mu_i^{\exp}-\mu_i\big)
	\sim
	\cN\Big(0,\ \frac{\sigma^2}{n_0}\sum_{i=1}^K\xi_i^2\Big)
	=
	\cN\Big(0,\ \frac{\sigma^2}{n_0}\Big).
	\]
	The reported interval is the exact Wald interval for this law: coverage is
	exactly $1-\alpha$ for each fixed $\xi$, and the length equals
	$2z_{1-\alpha/2}\sigma\|\xi\|_2/\sqrt{n_0}=2z_{1-\alpha/2}\sigma/\sqrt{n_0}
	\le \Lmax$ by the definition of $n_0$, uniformly over
	$\xi\in\bbS^{K-1}$. Since the exploration counts are nonrandom, no
	conditioning issue arises, and the Phase-II data, which the estimator does
	not use, cannot affect coverage. This proves (i). (Coverage is pointwise
	in $\xi$; a simultaneous band over all $\xi\in\bbS^{K-1}$ would require
	widening by the usual $\chi^2_K$ factor and is not claimed.)

	\medskip\noindent
	\emph{Step 2: Phase-I regret.}
	Phase~I lasts exactly $Kn_0$ rounds and pulls each suboptimal arm exactly
	$n_0$ times, so
	\begin{equation}
		\cR_{\rm I}
		=
		n_0\sum_{k=1}^{K-1}\Delta_k
		\;\le\;
		\frac{4z_{1-\alpha/2}^2\sigma^2}{\Lmax^2}
		\sum_{k=1}^{K-1}\Delta_k
		\;+\;
		\sum_{k=1}^{K-1}\Delta_k,
		\label{eq:mab-uniform-phase1}
	\end{equation}
	using $n_0\le 4z_{1-\alpha/2}^2\sigma^2/\Lmax^2+1$.

	\medskip\noindent
	\emph{Step 3: Phase-II regret.}
	For $s\ge1$, let $\widehat\mu_{i,s}$ denote the average of the first $s$
	observations of arm $i$ (across both phases; this is the running mean used
	by the UCB index). Define the good event $G=\bigcap_{i=1}^K G_i$, where
	\[
	G_{i^\star}
	=
	\Big\{\widehat\mu_{i^\star,s}+\sigma\sqrt{\tfrac{4\log T}{s}}
	\ge\mu_{i^\star}\ \ \forall\,1\le s\le T\Big\},
	\qquad
	G_{j_k}
	=
	\Big\{\widehat\mu_{j_k,s}
	\le\mu_{j_k}+\sigma\sqrt{\tfrac{4\log T}{s}}\ \ \forall\,1\le s\le T\Big\}.
	\]
	Since $\widehat\mu_{i,s}-\mu_i\sim\cN(0,\sigma^2/s)$ and
	$\Phi(-x)\le\tfrac12e^{-x^2/2}$, a union bound over $s\in\{1,\ldots,T\}$
	gives $\PP(G_i^c)\le\sum_{s=1}^T\tfrac12e^{-2\log T}\le\tfrac{1}{2T}$ for
	each $i$, so $\PP(G^c)\le K/(2T)$.

	Set $u_k=\lfloor16\sigma^2\log T/\Delta_k^2\rfloor+1$, so that
	$2\sigma\sqrt{4\log T/u_k}<\Delta_k$ strictly. We claim that on $G$, arm
	$j_k$ is never pulled by the UCB rule once $N_{j_k}\ge u_k$. Indeed, if
	$j_k$ is pulled at a round where $N_{j_k}=s\ge u_k$ and
	$N_{i^\star}=s'$, its index weakly dominates that of $i^\star$; but on
	$G$,
	\[
	\widehat\mu_{i^\star,s'}+\sigma\sqrt{\tfrac{4\log T}{s'}}
	\;\ge\;
	\mu_{i^\star}
	=
	\mu_{j_k}+\Delta_k
	\;>\;
	\mu_{j_k}+2\sigma\sqrt{\tfrac{4\log T}{u_k}}
	\;\ge\;
	\widehat\mu_{j_k,s}+\sigma\sqrt{\tfrac{4\log T}{s}},
	\]
	using $G_{j_k}$ and $s\ge u_k$ in the last step --- a contradiction. Hence
	on $G$ the total pulls of $j_k$ satisfy
	$N_{j_k}(T)\le\max\{n_0,u_k\}\le n_0+u_k$, of which $n_0$ are already
	charged to Phase~I, so the Phase-II pulls of $j_k$ are at most $u_k$ on
	$G$. On $G^c$ we use the trivial per-round bound: every instantaneous
	regret is at most $\Delta_{K-1}$. Therefore
	\begin{equation}
		\cR_{\rm II}
		\;\le\;
		\sum_{k=1}^{K-1}\Delta_ku_k
		+\Delta_{K-1}\,T\,\PP(G^c)
		\;\le\;
		16\sum_{k=1}^{K-1}\frac{\sigma^2\log T}{\Delta_k}
		+\sum_{k=1}^{K-1}\Delta_k
		+\frac{K\Delta_{K-1}}{2},
		\label{eq:mab-uniform-phase2}
	\end{equation}
	using $u_k\le16\sigma^2\log T/\Delta_k^2+1$.

	\medskip\noindent
	\emph{Step 4: combining.}
	Adding \eqref{eq:mab-uniform-phase1} and \eqref{eq:mab-uniform-phase2},
	and bounding
	$2\sum_k\Delta_k+\tfrac{K}{2}\Delta_{K-1}
	\le(2(K-1)+\tfrac K2)\Delta_{K-1}\le3K\Delta_{K-1}$
	(since $\Delta_k\le\Delta_{K-1}$), we obtain
	\eqref{eq:mab-uniform-ub-regret}.

	\medskip\noindent
	\emph{Step 5: the tradeoff.}
	Under \eqref{eq:mab-uniform-ub-Lmax-cond}, the last two terms of
	\eqref{eq:mab-uniform-ub-regret} are at most
	$z_{1-\alpha/2}^2\sigma^2\sum_k\Delta_k/\Lmax^2$, so
	\[
	\cR_\mu(\cA)
	\;\le\;
	\frac{5z_{1-\alpha/2}^2\sigma^2}{\Lmax^2}
	\sum_{k=1}^{K-1}\Delta_k .
	\]
	Combining with (i),
	\[
	\begin{aligned}
	&\sqrt{\cR_\mu(\cA)}\cdot
	\sup_{\xi\in\bbS^{K-1}}\Len_\mu\big(\CI_\alpha(\xi)\big)
	\;\le\;
	\sqrt5\,\frac{z_{1-\alpha/2}\sigma}{\Lmax}
	\sqrt{\sum_{k}\Delta_k}\;\cdot \Lmax\\
	&\qquad=\;
	\sqrt5\,z_{1-\alpha/2}\sigma\sqrt{\sum_{k}\Delta_k}
	\;\le\;
	3\,z_{1-\alpha/2}\sigma\sqrt{\sum_{k}\Delta_k},
	\end{aligned}
	\]
	which is part~(iii).
\end{proof}

\subsection{Proofs for Section~\ref{sec:linear-bandits-sparsity}: linear bandits}
\label{app:proofs-linear}

On the unit ball, the lower bound uses tangent directions at the optimum, while the upper bound gives each coordinate the same precision with an explicit design. The proofs verify the information budget and the sampling calculation separately.

\subsubsection{Proof of Theorem~\ref{thm:linear-uniform-direction-lb}}\label{app:proof-linear-lb}

\begin{proof}
	Fix a nonanticipating policy $\cA$ and a valid procedure. Write
	\begin{equation*}
		\varepsilon_\alpha=1-2\alpha .
	\end{equation*}
	Set
	\begin{equation*}
		\theta_0=\frac12 e_1.
	\end{equation*}
	Under $\theta_0$, the optimal action is $e_1$, the optimal value is
	$1/2$, and
	\begin{equation}
		r_{\theta_0}(x)
		=
		\frac12(1-x_1),
		\qquad x\in\bbB_2^d .
		\label{eq:linear-base-regret}
	\end{equation}

	\medskip
	\noindent
	\emph{Step 1: The tangent family and its geometry.}
	For $j=2,\ldots,d$, the parameter direction $e_j$ induces the reward
	perturbation
	\begin{equation*}
		g_j(x)=\langle x,e_j\rangle=x_j .
	\end{equation*}
	Take
	\begin{equation*}
		\cG=\{g_2,\ldots,g_d\}.
	\end{equation*}
	The key pointwise budget is
	\begin{align}
		\sum_{j=2}^{d}g_j(x)^2
		&=
		\sum_{j=2}^{d}x_j^2
		\nonumber \\
		&\le
		1-x_1^2
		=
		(1-x_1)(1+x_1)
		\nonumber \\
		&\le
		2(1-x_1)
		=
		4r_{\theta_0}(x).
		\label{eq:linear-pointwise-budget}
	\end{align}
	Thus tangent information is acquired at constant regret price. Also,
	for each $j\ge2$, the loading $\xi=e_j$ gives
	\begin{equation*}
		\T_{e_j}(g_j)=1.
	\end{equation*}
	Hence this family has cardinality $d-1$, constant price, and unit
	separation. We verify Definition~\ref{def:family-price} with
	$c_\cG=\tfrac12$. \emph{Admissibility:} for $0<\phi\le\tfrac12$,
	$\|\theta_0+\phi e_j\|_2^2=\tfrac14+\phi^2\le\tfrac12<1$, so
	$\theta_0+\phi e_j\in\Theta$. \emph{Vanishing at the optimum:} the optimal
	action of $f_{\theta_0}$ is $e_1$ and $g_j(e_1)=0$ for $j\ge2$. Note that
	the perturbed instance does \emph{not} have the same optimal action, its
	optimum being $(\theta_0+\phi e_j)/\|\theta_0+\phi e_j\|_2$; as discussed
	after \eqref{eq:pointwise-budget}, only vanishing at the optimum of the
	base instance is required. \emph{Price:}
	\eqref{eq:linear-pointwise-budget} gives $\kappa_{\theta_0}(\cG)\le4$, and
	we use the upper bound $4$ in place of the price, as permitted by the
	remark at the end of the proof of Theorem~\ref{thm:geometric-local}.
	Consequently
	\[
	\Omega_{\theta_0}(\cG)
	=
	\sqrt{\frac{d-1}{4}},
	\qquad
	r_1
	:=
	\frac{\varepsilon_\alpha^2\sigma^2}{c_\cG^2}
	\frac{M(\cG)}{\kappa_{\theta_0}(\cG)}
	=
	\varepsilon_\alpha^2\sigma^2(d-1).
	\]
	Summing \eqref{eq:linear-pointwise-budget} along the trajectory under
	$\theta_0$ also gives the energy budget
	\begin{equation}
		\sum_{j=2}^{d}
		\E_{\theta_0,\cA}
		\sum_{t=1}^{T}X_{t,j}^2
		\le
		4R_0,
		\qquad
		R_0:=\cR_{\theta_0}(\cA).
		\label{eq:linear-energy-budget}
	\end{equation}

	\medskip
	\noindent
	\emph{Step 2: The case of sufficiently large regret at $\theta_0$.}
	Suppose first that
	\begin{equation}
		R_0
		\ge
		R_\star
		:=
		4\varepsilon_\alpha^2\sigma^2(d-1).
		\label{eq:linear-floor}
	\end{equation}
	Since $R_\star\ge r_1$, the first pair $(\theta_0,\cG)$ meets its threshold:
	$\cR_{\theta_0}(\cA)=R_0\ge r_1$.

	\medskip
	\noindent
	\emph{Step 3: The low-regret case.}
	Now suppose
	\begin{equation}
		R_0<R_\star.
		\label{eq:linear-low-regret-case}
	\end{equation}
	Combining \eqref{eq:linear-energy-budget} with
	\eqref{eq:linear-low-regret-case}, we obtain
	\begin{equation}
		\sum_{j=2}^{d}
		\E_{\theta_0,\cA}
		\sum_{t=1}^{T}X_{t,j}^2
		<
		16\varepsilon_\alpha^2\sigma^2(d-1).
		\label{eq:linear-low-energy-total}
	\end{equation}
	Hence there exists $j^\star\in\{2,\ldots,d\}$ such that
	\begin{equation}
		I_{j^\star}
		:=
		\E_{\theta_0,\cA}
		\sum_{t=1}^{T}X_{t,j^\star}^2
		\le
		16\varepsilon_\alpha^2\sigma^2
		\le
		16\sigma^2.
		\label{eq:linear-starved-low-regret}
	\end{equation}

	For each $j\in\{2,\ldots,d\}$ let $\bar\theta^{(j)}=\theta_0+\tfrac14e_j$.
	These $d-1$ tilted instances are fixed in advance and do not depend on
	the policy; we work with the one selected by
	\eqref{eq:linear-starved-low-regret},
	\begin{equation}
		\bar\theta
		=
		\bar\theta^{(j^\star)}
		=
		\theta_0+\frac14 e_{j^\star}
		=
		\frac12e_1+\frac14e_{j^\star}.
		\label{eq:linear-tilted-instance}
	\end{equation}
	Then
	\begin{equation*}
		\|\bar\theta\|_2
		=
		\frac{\sqrt5}{4}
		<1,
	\end{equation*}
	so $\bar\theta\in\Theta$. The KL divergence between the data laws under
	$\theta_0$ and $\bar\theta$ is
	\begin{align}
		\KL\big(
		\cP_{\theta_0,\cA},
		\cP_{\bar\theta,\cA}
		\big)
		&=
		\frac{1}{32\sigma^2}
		\E_{\theta_0,\cA}
		\sum_{t=1}^{T}X_{t,j^\star}^2
		\nonumber \\
		&\le
		\frac{\varepsilon_\alpha^2}{2}
		\le
		\frac12.
		\label{eq:linear-tilt-kl}
	\end{align}

	We next show that the regret of $\cA$ at $\bar\theta$ is of order $T$.
	Let
	\begin{equation}
		A
		=
		\left\{
		\sum_{t=1}^{T}X_{t,j^\star}^2>\frac{T}{16}
		\right\}.
		\label{eq:linear-event-A}
	\end{equation}
	By Markov's inequality and \eqref{eq:linear-starved-low-regret},
	\begin{equation}
		\PP_{\theta_0,\cA}(A)
		\le
		\frac{16 I_{j^\star}}{T}
		\le
		\frac{256\sigma^2}{T}.
		\label{eq:linear-event-A-theta0}
	\end{equation}
	By the Bretagnolle--Huber inequality and \eqref{eq:linear-tilt-kl},
	\begin{equation}
		\PP_{\theta_0,\cA}(A)
		+
		\PP_{\bar\theta,\cA}(A^c)
		\ge
		\frac12
		\exp\left\{
		-\KL\big(\cP_{\theta_0,\cA},\cP_{\bar\theta,\cA}\big)
		\right\}
		\ge
		\frac{1}{2e}.
		\label{eq:linear-BH}
	\end{equation}
	Thus, for $T\ge 1024e\,\sigma^2$,
	\begin{equation}
		\PP_{\bar\theta,\cA}(A^c)
		\ge
		\frac{1}{4e}.
		\label{eq:linear-event-Ac-bartheta}
	\end{equation}

	On $A^c$, the policy has small total squared projection in the direction
	$e_{j^\star}$. We lower bound the regret at $\bar\theta$ on this event.
	Write
	\begin{equation*}
		r_0=\|\bar\theta\|_2=\frac{\sqrt5}{4},
		\qquad
		u=\frac{\bar\theta}{\|\bar\theta\|_2},
		\qquad
		u_{j^\star}=\frac{1}{\sqrt5}.
	\end{equation*}
	For any $x\in\bbB_2^d$,
	\begin{align}
		r_{\bar\theta}(x)
		&=
		\|\bar\theta\|_2-\langle x,\bar\theta\rangle
		\nonumber \\
		&=
		r_0(1-\langle x,u\rangle)
		\nonumber \\
		&\ge
		\frac{r_0}{2}\|x-u\|_2^2
		\nonumber \\
		&\ge
		\frac{r_0}{2}
		\left(x_{j^\star}-\frac{1}{\sqrt5}\right)^2.
		\label{eq:linear-regret-lower-by-coordinate}
	\end{align}
	On $A^c$, let
	\begin{equation*}
		m
		=
		\frac1T
		\sum_{t=1}^{T}X_{t,j^\star}^2
		\le
		\frac{1}{16}.
	\end{equation*}
	By the Cauchy--Schwarz inequality,
	\begin{equation*}
		\frac1T
		\sum_{t=1}^{T}X_{t,j^\star}
		\le
		\sqrt m
		\le
		\frac14.
	\end{equation*}
	Therefore
	\begin{align}
		\frac1T
		\sum_{t=1}^{T}
		\left(
		X_{t,j^\star}
		-
		\frac{1}{\sqrt5}
		\right)^2
		&=
		m
		-
		\frac{2}{\sqrt5}
		\frac1T
		\sum_{t=1}^{T}X_{t,j^\star}
		+
		\frac15
		\nonumber \\
		&\ge
		\left(
		\frac{1}{\sqrt5}
		-
		\frac14
		\right)^2 .
		\label{eq:linear-coordinate-gap}
	\end{align}
	Combining \eqref{eq:linear-regret-lower-by-coordinate} and
	\eqref{eq:linear-coordinate-gap}, we have on $A^c$,
	\begin{equation}
		\sum_{t=1}^{T}
		r_{\bar\theta}(X_t)
		\ge
		c_{\rm r}T,
		\label{eq:linear-regret-on-Ac}
	\end{equation}
	where
	\begin{equation}
		c_{\rm r}
		=
		\frac{\sqrt5}{8}
		\left(
		\frac{1}{\sqrt5}
		-
		\frac14
		\right)^2
		>0.
		\label{eq:linear-cr}
	\end{equation}
	Using \eqref{eq:linear-event-Ac-bartheta}, we obtain
	\begin{equation}
		\cR_{\bar\theta}(\cA)
		\ge
		c_{\rm r}T\,
		\PP_{\bar\theta,\cA}(A^c)
		\ge
		\frac{c_{\rm r}}{4e}T.
		\label{eq:linear-bartheta-regret}
	\end{equation}

	It remains to exhibit a regret-incurring family at $\bar\theta$ with a
	comparable coefficient. The construction below applies verbatim at every
	$\bar\theta^{(j)}$; we denote the resulting family by $\cG'_j$, so that
	$\cG'=\cG'_{j^\star}$, and by symmetry in the coordinates $2,\ldots,d$ the
	constants computed below do not depend on $j$. Write
	\[
	u=\frac{\bar\theta}{\|\bar\theta\|_2},
	\qquad
	\|\bar\theta\|_2=\frac{\sqrt5}{4},
	\]
	and let $v_1,\ldots,v_{d-1}$ be an orthonormal basis of $u^{\perp}$. Take
	the tangent family at $\bar\theta$,
	\begin{equation}
		\cG'=\{g'_1,\ldots,g'_{d-1}\},
		\qquad
		g'_m(x)=\langle x,v_m\rangle,
		\qquad
		c_{\cG'}=\tfrac12 .
		\label{eq:linear-tangent-family-bartheta}
	\end{equation}
	We verify Definition~\ref{def:family-price}. \emph{Admissibility:} for
	$0<\phi\le\tfrac12$ and each $m$, orthogonality gives
	$\|\bar\theta+\phi v_m\|_2^2=\tfrac5{16}+\phi^2\le\tfrac9{16}<1$, so
	$\bar\theta+\phi v_m\in\Theta$. \emph{Vanishing at the optimum:} the
	optimal action of $f_{\bar\theta}$ on $\bbB_2^d$ is $u$, and
	$g'_m(u)=\langle u,v_m\rangle=0$. \emph{Price:} for every
	$x\in\bbB_2^d$,
	\begin{equation}
		\sum_{m=1}^{d-1}g'_m(x)^2
		=
		\big\|P_{u^{\perp}}x\big\|_2^2
		\le
		1-\langle x,u\rangle^2
		\le
		2\big(1-\langle x,u\rangle\big)
		=
		\frac{2}{\|\bar\theta\|_2}\,r_{\bar\theta}(x)
		=
		\frac{8}{\sqrt5}\,r_{\bar\theta}(x),
		\label{eq:linear-bartheta-price}
	\end{equation}
	so $\kappa_{\bar\theta}(\cG')\le8/\sqrt5$ and $M(\cG')=d-1$; as at
	$\theta_0$, we use this upper bound in place of the price. Finally, for
	each $m$ the loading $\xi=v_m\in\bbS^{d-1}$ gives
	$\T_{v_m}(g'_m)=\langle v_m,v_m\rangle=1$, so
	$\Lambda(\cG')=1$. Therefore
	\begin{equation}
		\Omega_{\bar\theta}(\cG')
		=
		\sqrt{\frac{M(\cG')}{\kappa_{\bar\theta}(\cG')}}
		=
		\sqrt{\frac{\sqrt5\,(d-1)}{8}},
		\qquad
		r_2
		:=
		\frac{\varepsilon_\alpha^2\sigma^2}{c_{\cG'}^2}
		\frac{M(\cG')}{\kappa_{\bar\theta}(\cG')}
		=
		\frac{\sqrt5}{2}\,\varepsilon_\alpha^2\sigma^2(d-1).
		\label{eq:linear-bartheta-omega}
	\end{equation}
	By \eqref{eq:linear-bartheta-regret}, $\cR_{\bar\theta}(\cA)\ge
	c_{\rm r}T/(4e)$, so $\cR_{\bar\theta}(\cA)\ge r_2$ as soon as
	\begin{equation}
		T
		\;\ge\;
		\frac{2\sqrt5\,e}{c_{\rm r}}\,\varepsilon_\alpha^2\sigma^2(d-1),
		\label{eq:linear-bartheta-threshold}
	\end{equation}
	which holds under $T\ge C_0\sigma^2d$ for $C_0$ large enough. Hence in this
	case the pair $(\bar\theta^{(j^\star)},\cG'_{j^\star})$ meets its
	threshold.

	\medskip
	\noindent
	\emph{Step 4: Conclusion.}
	Steps~2 and~3 together show that every nonanticipating policy satisfies
	$\cR_{\theta_0}(\cA)\ge r_1$ or $\cR_{\bar\theta^{(j)}}(\cA)\ge r_2$ for
	some $j\in\{2,\ldots,d\}$, which is the regret condition
	\eqref{eq:multi-base-regret-condition} for the fixed collection
	$\{(\theta_0,\cG)\}\cup\{(\bar\theta^{(j)},\cG'_j)\}_{j=2}^{d}$ with $J=d$;
	taking $C_0$ large enough covers the horizon requirements used above. All
	members lie in $\Theta$, and by \eqref{eq:linear-bartheta-omega} and
	Step~1,
	\[
	\min\Big\{
	\Omega_{\theta_0}(\cG),\,
	\min_{2\le j\le d}\Omega_{\bar\theta^{(j)}}(\cG'_j)
	\Big\}
	\;\ge\;
	\sqrt{\frac{d-1}{4}}
	\;\ge\;
	\frac{\sqrt d}{4}
	\qquad (d\ge2).
	\]
	Since the loading class is $\Xi=\bbS^{d-1}$,
	Theorem~\ref{thm:minimax-master} gives
	\begin{equation*}
		\inf_{\cA,\CI_\alpha}
		\sup_{\xi\in\bbS^{d-1}}
		\sup_{\theta\in\Theta}
		\sqrt{\cR_\theta(\cA)}
		\Len_\theta\big(\CI_\alpha(\cA,\T_\xi)\big)
		\ge
		\frac{\varepsilon_\alpha^2}{8}\,\sigma\sqrt d .
	\end{equation*}
	Since $\varepsilon_\alpha=1-2\alpha$, this is the minimax bound of Theorem~\ref{thm:linear-uniform-direction-lb}, and the same bound holds for every fixed
	policy and procedure, which is \eqref{eq:linear-lb-pointwise}.
\end{proof}

\subsubsection{Proof of Theorem~\ref{thm:linear-balanced-upper}}
\begin{proof}
	Conditional on the signs, the observations on axis $j$ satisfy
	$sY=\theta_j+s\varepsilon$. Thus the vector of averages has
	distribution $\cN(\theta,\sigma^2 q^{-1}I_d)$; this law does not depend
	on the signs. For each fixed unit loading, its scalar projection is
	therefore exactly Gaussian with variance $\sigma^2/q$, which proves
	the coverage and length assertions. Each exploration action has
	mean zero, so its expected regret is $\|\theta\|_2$, yielding the
	first inequality of \eqref{eq:linear-ub-regret} after adding the
	regret-control bound. The second follows from the ceiling in $q$.
	Under \eqref{eq:linear-ub-Lmax-cap}, the resulting regret is at most
	$5z_{1-\alpha/2}^2\sigma^2d/\Lmax^2$. Multiply its square root by the
	length bound to conclude.
\end{proof}

\subsection{Proofs for Section~\ref{sec:nonparametric-bandits}: nonparametric bandits}
\label{app:proofs-np}

The scale of the alternatives matters for smooth rewards. We first prove the general scale-dependent bound and then construct the H\"older alternatives. The final proof treats the two design grids separately: one controls interval width, the other regret.

\subsubsection{Proof of Theorem~\ref{thm:np-scale-geometric-lb}}\label{app:proof-np-scale-lb}

\begin{proof}
	Write
	\begin{equation*}
		R_0=\cR_{f_0}(\cA),
		\qquad
		\bar L_0
		=
		\sup_{\xi\in\Xi}
		\Len_{f_0}\big(\CI_\alpha(\cA,\T_\xi)\big).
	\end{equation*}
	We first use the following unconditional form of the master argument. For
	any regret-incurring family $\cG$ at $f_0$,
	\begin{equation}
		\bar L_0
		\ge
		\frac{1-2\alpha}{2}\,
		\Lambda(\cG)
		\min\left\{
		c_\cG,\,
		(1-2\alpha)\sigma
		\sqrt{
			\frac{M(\cG)}
			{\kappa_{f_0}(\cG)R_0}
		}
		\right\}.
		\label{eq:np-scale-lb}
	\end{equation}
	Indeed, this is the proof of Theorem~\ref{thm:geometric-local} without
	imposing the regret floor. The energy budget gives an index $m^\star$
	such that
	\begin{equation*}
		\cI_\cA(g_{m^\star})
		\le
		\frac{\kappa_{f_0}(\cG)R_0}{M(\cG)}.
	\end{equation*}
	Choosing the amplitude as in \eqref{eq:amplitude} makes the two
	experiments have total variation distance at most $(1-2\alpha)/2$. The
	two-point confidence-interval inequality then gives
	\eqref{eq:np-scale-lb}, after optimizing over the loading and letting the
	usual approximation error in the separation tend to zero.

	We now choose the family whose admissible amplitude is matched to the
	regret level. Set
	\begin{equation}
		a_\star
		=
		\left(
		\frac{(1-2\alpha)^2b_0\sigma^2}{R_0}
		\right)^\rho.
		\label{eq:a-star}
	\end{equation}
	Since $\rho=1/(2+\nu)$, this choice satisfies
	\begin{equation}
		a_\star
		=
		(1-2\alpha)\sigma
		\sqrt{
			\frac{b_0a_\star^{-\nu}}{R_0}
		}.
		\label{eq:a-star-balance}
	\end{equation}
	Choose $C_1\ge b_0a_0^{-(2+\nu)}$. Then
	$R_0\ge C_1\sigma^2$ implies $a_\star\le a_0$, so
	Definition~\ref{def:amp-mult} provides a family $\cG_{a_\star}$ with
	\begin{equation*}
		c_{\cG_{a_\star}}\ge a_\star,
		\qquad
		\Lambda(\cG_{a_\star})\ge s_0,
		\qquad
		\frac{M(\cG_{a_\star})}
		{\kappa_{f_0}(\cG_{a_\star})}
		\ge
		b_0a_\star^{-\nu}.
	\end{equation*}
	Substituting this family into \eqref{eq:np-scale-lb} and using
	\eqref{eq:a-star-balance}, both terms inside the minimum are at least
	$a_\star$. Hence
	\begin{align}
		\bar L_0
		&\ge
		\frac{1-2\alpha}{2}s_0a_\star
		\nonumber \\
		&=
		\frac{s_0b_0^\rho}{2}
		(1-2\alpha)^{1+2\rho}
		\left(\frac{\sigma^2}{R_0}\right)^\rho .
		\label{eq:rho-proof-before-final}
	\end{align}
	Because $0<\rho\le1/2$ and $0<1-2\alpha<1$, we have
	$(1-2\alpha)^{1+2\rho}\ge (1-2\alpha)^2$. Therefore
	\begin{equation*}
		\bar L_0
		\ge
		c(1-2\alpha)^2
		\left(\frac{\sigma^2}{R_0}\right)^\rho
	\end{equation*}
	for a constant $c>0$ depending only on $(s_0,b_0,\nu)$. Multiplying by
	$R_0^\rho$ proves \eqref{eq:np-rho-invariant}.
\end{proof}

\subsubsection{Proof of Theorem~\ref{thm:holder-scale-optimized-lb}}\label{app:proof-holder-lb}

\begin{proof}[Proof of Theorem~\ref{thm:holder-scale-optimized-lb}]
	We verify that the H\"older class satisfies
	Definition~\ref{def:amp-mult} with exponent
	\begin{equation}
		\nu=\frac{d}{\beta}.
		\label{eq:holder-proof-nu}
	\end{equation}
	Steps~1--4 establish \eqref{eq:holder-rho-product} at a single base
	instance via Theorem~\ref{thm:np-scale-geometric-lb}; Step~5 produces two
	base instances $f^{(1)},f^{(2)}$ with common constants and verifies the multi-instance
	regret condition \eqref{eq:np-multi-base-condition}, so that
	Corollary~\ref{cor:np-scale-minimax} gives
	\eqref{eq:holder-scale-length-lb}.

	\medskip
	\noindent
	\emph{Step 1: construction of a base instance.}
	Let $B=[1/8,3/8]^d$. Choose a fixed smooth function
	$f_0\in\cH(\beta,L/4)$ such that
	\begin{equation}
		f_0^\star-f_0(x)
		\ge
		c_\star
		\qquad
		\text{for all }x\in B,
		\qquad
		\argmax_{x\in[0,1]^d}f_0(x)\subseteq [1/2,1]^d,
		\label{eq:holder-base-suboptimal}
	\end{equation}
	for some constant $c_\star=c_\star(\beta,L,d)>0$. We require in addition
	that $f_0$ attain its maximum at two prescribed points
	\begin{equation}
		p_1,p_2\in[1/2,1]^d,
		\qquad
		\|p_1-p_2\|_\infty\ge\tfrac18,
		\qquad
		f_0(p_1)=f_0(p_2)=f_0^\star .
		\label{eq:holder-two-maximizers}
	\end{equation}
	For instance, one may
	take $f_0=-b+b_1+b_2$, where $b$ is a nonnegative smooth bump
	supported in $[0,1/2]^d$, equal to a positive constant on $B$, and
	$b_1,b_2$ are identical nonnegative smooth bumps peaked at $p_1$ and
	$p_2$ with disjoint supports contained in $[1/2,1]^d$, all with amplitudes
	small enough that $\|f_0\|_{\cH(\beta)}\le L/4$; here $\|f\|_{\cH(\beta)}=\max\{\|f\|_\infty,\sup_{x\ne y}|f(x)-f(y)|/\|x-y\|_\infty^\beta\}$, so that $f\in\cH(\beta,L)$ if and only if $\|f\|_{\cH(\beta)}\le L$. We reserve the remaining
	H\"older budget $L/4$ for Step~5; up to Step~4 only
	$f_0\in\cH(\beta,L/2)$ is used, and \eqref{eq:holder-two-maximizers} is
	used only in Step~5.

	\medskip
	\noindent
	\emph{Step 2: local bump families at amplitude level $a$.}
	Fix an amplitude level $a\in(0,a_0]$, where $a_0>0$ will be chosen small
	enough. Set
	\begin{equation}
		h
		=
		\left(\frac{a}{c_{\rm adm}}\right)^{1/\beta},
		\label{eq:holder-h-from-a}
	\end{equation}
	where $c_{\rm adm}=c_{\rm adm}(\beta,L,d)>0$ is a small constant to be
	specified below. Pack disjoint cubes of side length $h$
	inside $B$, and let
	\begin{equation}
		x_{1},\ldots,x_{M}
		\label{eq:holder-bump-centers}
	\end{equation}
	denote their centers. For $a_0$ small enough, equivalently for $h$ small
	enough, the packing can be chosen so that
	\begin{equation}
		M
		\ge
		c_M h^{-d}
		=
		c_M c_{\rm adm}^{d/\beta} a^{-d/\beta},
		\label{eq:holder-packing-number}
	\end{equation}
	for a constant $c_M=c_M(d)>0$.

	Let $\psi\in C_c^\infty(\mathbb R)$ satisfy
	\begin{equation*}
		0\le \psi\le 1,
		\qquad
		\psi(0)=1,
		\qquad
		\supp(\psi)\subseteq[-1/2,1/2].
	\end{equation*}
	Define the tensor-product bumps
	\begin{equation}
		g_m(x)
		=
		\prod_{\ell=1}^{d}
		\psi\left(\frac{x_\ell-x_{m,\ell}}{h}\right),
		\qquad
		m=1,\ldots,M.
		\label{eq:holder-local-bumps}
	\end{equation}
	Then the supports of the $g_m$'s are disjoint, are contained in $B$, and
	\begin{equation}
		0\le g_m\le1,
		\qquad
		g_m(x_m)=1.
		\label{eq:holder-bump-basic-properties}
	\end{equation}
	Moreover, by the usual scaling of H\"older norms, there is a constant
	$C_{\beta,d,\psi}>0$ such that
	\begin{equation}
		\|g_m\|_{\cH(\beta)}
		\le
		C_{\beta,d,\psi}h^{-\beta},
		\qquad
		m=1,\ldots,M.
		\label{eq:holder-bump-norm}
	\end{equation}
	Choose
	\begin{equation}
		c_{\rm adm}
		\le
		\frac{L}{2C_{\beta,d,\psi}}.
		\label{eq:holder-cadm-holder}
	\end{equation}
	Then for every $0<\phi\le a=c_{\rm adm}h^\beta$,
	\begin{equation}
		\|\phi g_m\|_{\cH(\beta)}
		\le
		\frac{L}{2}.
		\label{eq:holder-bump-admissible-norm}
	\end{equation}
	Since $f_0\in\cH(\beta,L/2)$, this gives
	\begin{equation}
		f_0+\phi g_m\in\cH(\beta,L).
		\label{eq:holder-admissibility}
	\end{equation}
	After decreasing $a_0$ if necessary, we may also ensure
	\begin{equation}
		a_0\le \frac{c_\star}{2}.
		\label{eq:holder-a0-cstar}
	\end{equation}
	Thus, for all $0<\phi\le a\le a_0$, the perturbation cannot create a new
	maximizer inside $B$, because $B$ is at least $c_\star$ below the maximum
	of $f_0$ and $\phi g_m\le a_0\le c_\star/2$. Therefore
	\begin{equation}
		\argmax f_0
		\subseteq
		\argmax(f_0+\phi g_m),
		\qquad
		g_m(x)=0\quad\text{for all }x\in\argmax f_0.
		\label{eq:holder-opt-preserve}
	\end{equation}

	\medskip
	\noindent
	\emph{Step 3: price and separation.}
	Let
	\begin{equation}
		\cG_a=\{g_1,\ldots,g_M\}.
		\label{eq:holder-Ga}
	\end{equation}
	Because the supports are disjoint and contained in $B$, for every
	$x\in[0,1]^d$,
	\begin{equation}
		\sum_{m=1}^{M}g_m(x)^2
		\le
		\idc\{x\in B\}.
		\label{eq:holder-disjoint-budget}
	\end{equation}
	By \eqref{eq:holder-base-suboptimal},
	\begin{equation}
		\idc\{x\in B\}
		\le
		\frac{1}{c_\star}
		\big(f_0^\star-f_0(x)\big)
		=
		\frac{1}{c_\star}r_{f_0}(x).
		\label{eq:holder-price-budget}
	\end{equation}
	Thus the pointwise budget holds with
	\begin{equation}
		\kappa_{f_0}(\cG_a)
		\le
		\frac{1}{c_\star}.
		\label{eq:holder-price}
	\end{equation}
	For pointwise inference, the loading class is
	\begin{equation*}
		\Xi=\{\delta_{x_0}:x_0\in[0,1]^d\}.
	\end{equation*}
	For each $m$, taking $x_0=x_m$ gives
	\begin{equation}
		\T_{\delta_{x_m}}(g_m)=g_m(x_m)=1.
		\label{eq:holder-sep-one}
	\end{equation}
	Hence
	\begin{equation}
		\Lambda(\cG_a)
		=
		\min_m\sup_{x_0\in[0,1]^d}|g_m(x_0)|
		\ge
		1.
		\label{eq:holder-separation}
	\end{equation}

	Combining \eqref{eq:holder-packing-number} and
	\eqref{eq:holder-price}, we obtain
	\begin{equation}
		\frac{M(\cG_a)}{\kappa_{f_0}(\cG_a)}
		\ge
		c_\star c_M c_{\rm adm}^{d/\beta}a^{-d/\beta}.
		\label{eq:holder-effective-size}
	\end{equation}
	Therefore Definition~\ref{def:amp-mult} holds at $f_0$ with
	\begin{equation}
		\nu=\frac{d}{\beta},
		\qquad
		s_0=1,
		\qquad
		b_0=c_\star c_M c_{\rm adm}^{d/\beta}.
		\label{eq:holder-def-constants}
	\end{equation}

	\medskip
	\noindent
	\emph{Step 4: apply the generalized geometric lower bound.}
	By Theorem~\ref{thm:np-scale-geometric-lb}, with
	\begin{equation}
		\rho
		=
		\frac{1}{2+\nu}
		=
		\frac{1}{2+d/\beta}
		=
		\frac{\beta}{2\beta+d},
		\label{eq:holder-proof-rho}
	\end{equation}
	there exist constants $c,C>0$, depending only on
	$(\alpha,\beta,L,d)$, such that whenever
	\begin{equation*}
		\cR_{f_0}(\cA)\ge C\sigma^2,
	\end{equation*}
	every valid $(1-\alpha)$-level confidence interval procedure satisfies
	\begin{equation}
		\cR_{f_0}(\cA)^\rho
		\sup_{x_0\in[0,1]^d}
		\Len_{f_0}\big(\CI_\alpha(\cA,x_0)\big)
		\ge
		c\sigma^{2\rho}.
		\label{eq:holder-proof-general-result}
	\end{equation}
	Substituting $\rho=\beta/(2\beta+d)$ gives
	\begin{equation}
		\cR_{f_0}(\cA)^{\frac{\beta}{2\beta+d}}
		\sup_{x_0\in[0,1]^d}
		\Len_{f_0}\big(\CI_\alpha(\cA,x_0)\big)
		\ge
		c\sigma^{\frac{2\beta}{2\beta+d}},
		\label{eq:holder-proof-final}
	\end{equation}
	which proves \eqref{eq:holder-rho-product}.

	\medskip
	\noindent
	\emph{Step 5: two base instances and removal of the regret
		condition.}
	It remains to produce a finite collection of base instances satisfying
	\eqref{eq:np-multi-base-condition}. Let $p_1,p_2$ be the two maximizers of
	$f_0$ fixed in \eqref{eq:holder-two-maximizers}, and let
	$\chi_1,\chi_2:[0,1]^d\to[0,1]$ be smooth bumps with
	$\chi_i(p_i)=1$, $\|\chi_i\|_{\cH(\beta)}\le C_\chi$, and disjoint
	supports $U_1,U_2$ contained in $[1/2,1]^d$; such supports exist because
	$\|p_1-p_2\|_\infty\ge1/8$. In particular
	$U_i\cap B=\emptyset$. Set
	\begin{equation}
		\varepsilon
		=
		\frac{\sigma}{\sqrt T},
		\qquad
		f^{(i)}
		=
		f_0+\varepsilon\,\chi_i,
		\qquad i=1,2 .
		\label{eq:holder-two-peaks}
	\end{equation}
	We enlarge $C'$ so that $T\ge C'\sigma^2$ forces
	$\varepsilon\le L/(4C_\chi)$; then
	$f^{(i)}\in\cH(\beta,L/2)$, and $\|f^{(i)}-f_0\|_\infty\le\varepsilon$.
	Because $U_i\cap B=\emptyset$, we have $f^{(i)}=f_0$ on $B$, and
	$(f^{(i)})^\star=f_0^\star+\varepsilon$ by
	\eqref{eq:holder-two-maximizers}. Hence
	$(f^{(i)})^\star-f^{(i)}(x)=f_0^\star+\varepsilon-f_0(x)\ge c_\star$ for
	$x\in B$, so each $f^{(i)}$ satisfies \eqref{eq:holder-base-suboptimal}
	with the same constant $c_\star$ and with $\argmax f^{(i)}=\{p_i\}
	\subseteq U_i\subseteq[1/2,1]^d$. Steps~2--3 therefore apply verbatim at $f^{(i)}$: the
	bump families $\cG_a$ of \eqref{eq:holder-Ga} are supported in $B$,
	unchanged, and \eqref{eq:holder-admissibility} still holds because
	$\|\phi g_m\|_{\cH(\beta)}\le L/2$. Hence both $f^{(1)}$ and $f^{(2)}$
	have scale exponent $\nu=d/\beta$ with the same constants
	$(s_0,b_0,a_0)$ of \eqref{eq:holder-def-constants} as $f_0$.

	We verify \eqref{eq:np-multi-base-condition} for the pair
	$\{f^{(1)},f^{(2)}\}$. Fix a policy $\cA$ and let
	$N_i=\sum_{t=1}^T\idc\{X_t\in U_i\}$. Every $x\notin U_1$ has
	$\chi_1(x)=0$ and hence $f^{(1)}(x)=f_0(x)\le f_0^\star$, whereas
	$(f^{(1)})^\star=f_0^\star+\varepsilon$, so $r_{f^{(1)}}(x)\ge\varepsilon$;
	the same holds at $f^{(2)}$ with $U_2$. Therefore
	\begin{equation}
		\cR_{f^{(1)}}(\cA)
		\ge
		\varepsilon\,\E_{f^{(1)},\cA}\big[T-N_1\big],
		\qquad
		\cR_{f^{(2)}}(\cA)
		\ge
		\varepsilon\,\E_{f^{(2)},\cA}\big[T-N_2\big]
		\ge
		\varepsilon\,\E_{f^{(2)},\cA}\big[N_1\big],
		\label{eq:holder-peak-regret}
	\end{equation}
	the last step because $U_1$ and $U_2$ are disjoint. Let
	$E=\{N_1\le T/2\}$. Since $\|f^{(1)}-f^{(2)}\|_\infty\le\varepsilon$, the
	adaptive KL identity \eqref{eq:kl-design-energy-general} gives
	$\KL(\cP_{f^{(1)},\cA},\cP_{f^{(2)},\cA})\le T\varepsilon^2/(2\sigma^2)
	=1/2$, and the Bretagnolle--Huber inequality
	\citep{tsybakov2009introduction} yields
	$\cP_{f^{(1)},\cA}(E)+\cP_{f^{(2)},\cA}(E^c)\ge\tfrac12e^{-1/2}$. On $E$
	we have $T-N_1\ge T/2$, while on $E^c$ we have $N_1>T/2$, so
	\eqref{eq:holder-peak-regret} gives
	\[
	\max_{i\in\{1,2\}}\cR_{f^{(i)}}(\cA)
	\;\ge\;
	\frac{\varepsilon T}{2}\cdot
	\frac{\cP_{f^{(1)},\cA}(E)+\cP_{f^{(2)},\cA}(E^c)}{2}
	\;\ge\;
	\frac{e^{-1/2}}{8}\,\varepsilon T
	=
	\frac{e^{-1/2}}{8}\,\sigma\sqrt T .
	\]
	Enlarging $C'$ once more so that
	$e^{-1/2}\sqrt T/8\ge C\sigma$, i.e., $T\ge64e\,C^2\sigma^2$, we conclude
	that $\max_i\cR_{f^{(i)}}(\cA)\ge C\sigma^2$ for every policy $\cA$. Thus
	\eqref{eq:np-multi-base-condition} holds with $J=2$, and
	Corollary~\ref{cor:np-scale-minimax} gives
	\eqref{eq:holder-scale-length-lb}.
\end{proof}

\subsubsection{Proof of Theorem~\ref{thm:holder-balanced-upper}}
The following lemma is the usual regret bound for UCB run on a regular
discretization of a H\"older class.

\begin{Lemma}[Grid UCB regret bound]
	\label{lem:np-grid-ucb}
	Let $\beta\in(0,1]$ and $f\in\cH(\beta,L)$. Over any $T'\le T$ rounds,
	Phase II of Algorithm~\ref{alg:balanced-ucb-holder} has expected regret
	at most
	\begin{equation}
		\cR_{\rm ctrl}(T)
		=
		8\sigma\sqrt{M_cT\log T}
		+
		3LM_c
		+
		LT\left(\frac{h_c}{2}\right)^\beta .
		\label{eq:np-Rctrl-exact}
	\end{equation}
	In particular, since $h_c=T^{-1/(2\beta+d)}$ and
	$M_c\le 2^dT^{d/(2\beta+d)}$ for $T\ge1$,
	\begin{equation}
		\cR_{\rm ctrl}(T)
		\le
		C_{\rm ctrl}
		\big(\sigma\sqrt{\log T}+L\big)
		T^{\frac{\beta+d}{2\beta+d}},
		\label{eq:np-Rctrl}
	\end{equation}
	where
	\begin{equation*}
		C_{\rm ctrl}
		=
		8\cdot2^{d/2}
		+
		3\cdot2^d
		+
		1 .
	\end{equation*}
\end{Lemma}

\begin{proof}
	Let $\mu_k=f(y^{(k)})$ and
	$\mu_c^\star=\max_{1\le k\le M_c}\mu_k$. For each grid point, define
	$\Delta_k=\mu_c^\star-\mu_k$. Since every $x\in[0,1]^d$ is within
	$\ell_\infty$-distance at most $h_c/2$ of some control-grid center,
	the H\"older condition gives
	\begin{equation}
		f^\star
		\le
		\mu_c^\star
		+
		L\left(\frac{h_c}{2}\right)^\beta .
		\label{eq:grid-approx-error}
	\end{equation}
	Hence, if Phase II pulls $y^{(K_t)}$, its instantaneous regret is bounded
	by
	\begin{equation}
		f^\star-f(y^{(K_t)})
		\le
		L\left(\frac{h_c}{2}\right)^\beta
		+
		\Delta_{K_t}.
		\label{eq:grid-regret-decomp}
	\end{equation}
	Summing the first term in \eqref{eq:grid-regret-decomp} over at most
	$T$ rounds gives the discretization term
	$LT(h_c/2)^\beta$.

	It remains to bound the regret relative to the best grid point. The
	standard UCB argument with bonus
	$\sigma\sqrt{4\log T/N_k}$ gives, for each suboptimal grid point $k$,
	\begin{equation}
		\E N_k(T)
		\le
		\frac{16\sigma^2\log T}{\Delta_k^2}
		+
		3.
		\label{eq:grid-ucb-count}
	\end{equation}
	To obtain a gap-free bound, fix a threshold $\Delta>0$. Grid points with
	$\Delta_k\le\Delta$ contribute at most $T\Delta$ in total. Grid points
	with $\Delta_k>\Delta$ contribute at most
	\begin{equation*}
		M_c
		\left(
		\frac{16\sigma^2\log T}{\Delta}
		+
		3L
		\right),
	\end{equation*}
	where we used $\Delta_k\le L$ under the H\"older condition on
	$[0,1]^d$. Taking
	\begin{equation*}
		\Delta
		=
		4\sigma\sqrt{\frac{M_c\log T}{T}}
	\end{equation*}
	gives
	\begin{equation}
		\sum_{k=1}^{M_c}
		\Delta_k\,\E N_k(T)
		\le
		8\sigma\sqrt{M_cT\log T}
		+
		3LM_c .
		\label{eq:grid-ucb-gap-free}
	\end{equation}
	Combining \eqref{eq:grid-approx-error}--\eqref{eq:grid-ucb-gap-free}
	proves \eqref{eq:np-Rctrl-exact}. The simplified bound
	\eqref{eq:np-Rctrl} follows from
	$M_c\le2^dT^{d/(2\beta+d)}$ and
	$T(h_c/2)^\beta\le T^{(\beta+d)/(2\beta+d)}$.
\end{proof}

We now give the proof of Theorem~\ref{thm:holder-balanced-upper}.

\begin{proof}
	Write $z=z_{1-\alpha/2}$. We first record a few consequences of the choice of $h$ and $n_0$. The
	upper bound $\Lmax\le2^{2-\beta}L$ implies $h\le1$, and hence
	\begin{equation}
		M
		=
		\lceil h^{-1}\rceil^d
		\le
		\left(\frac{2}{h}\right)^d
		=
		\left(\frac{4L}{\Lmax}\right)^{d/\beta}.
		\label{eq:holder-grid-size-bound}
	\end{equation}
	The bound $\Lmax\le4z\sigma$ implies
	$16z^2\sigma^2/\Lmax^2\ge1$, and therefore
	\begin{equation}
		n_0
		\le
		\frac{32z^2\sigma^2}{\Lmax^2}.
		\label{eq:holder-n0-bound}
	\end{equation}
	Combining \eqref{eq:holder-grid-size-bound} and
	\eqref{eq:holder-n0-bound},
	\begin{equation}
		L\,Mn_0
		\le
		L
		\left(\frac{4L}{\Lmax}\right)^{d/\beta}
		\frac{32z^2\sigma^2}{\Lmax^2}
		=
		C_{\beta,L,d}z^2\sigma^2
		\Lmax^{-\frac{2\beta+d}{\beta}} .
		\label{eq:holder-ub-budget}
	\end{equation}
	The lower bound on $\Lmax$ in \eqref{eq:holder-ub-window} gives
	\begin{equation*}
		C_{\beta,L,d}z^2\sigma^2
		\Lmax^{-\frac{2\beta+d}{\beta}}
		\le
		\frac{LT}{4}.
	\end{equation*}
	Thus \eqref{eq:holder-ub-budget} implies $Mn_0\le T/4$, so Phase I fits
	within the horizon.

	We now prove the three claims.

	\medskip
	\noindent
	\emph{Proof of (i).}
	Fix $x_0\in[0,1]^d$, and let $x^{(j)}$ be the center of the inference
	grid cell containing $x_0$. Then
	\begin{equation}
		\|x_0-x^{(j)}\|_\infty
		\le
		\frac{h}{2},
		\qquad
		|f(x_0)-f(x^{(j)})|
		\le
		L\left(\frac{h}{2}\right)^\beta .
		\label{eq:holder-bias-bound}
	\end{equation}
	Because Phase I samples $x^{(j)}$ exactly $n_0$ times on a deterministic
	schedule,
	\begin{equation}
		\widehat\mu_j^{\exp}-f(x^{(j)})
		\sim
		\cN\left(0,\frac{\sigma^2}{n_0}\right).
		\label{eq:holder-normality}
	\end{equation}
	Therefore
	\begin{equation*}
		\PP_f
		\left(
		\left|\widehat\mu_j^{\exp}-f(x^{(j)})\right|
		\le
		\frac{z\sigma}{\sqrt{n_0}}
		\right)
		=
		1-\alpha.
	\end{equation*}
	On this event, \eqref{eq:holder-bias-bound} gives
	\begin{equation*}
		\left|\widehat\mu_j^{\exp}-f(x_0)\right|
		\le
		\frac{z\sigma}{\sqrt{n_0}}
		+
		L\left(\frac{h}{2}\right)^\beta.
	\end{equation*}
	Thus $\CI_\alpha(x_0)$ has coverage at least $1-\alpha$.

	The length is nonrandom and equals
	\begin{equation*}
		\frac{2z\sigma}{\sqrt{n_0}}
		+
		2L\left(\frac{h}{2}\right)^\beta.
	\end{equation*}
	By the definition of $n_0$, the first term is at most $\Lmax/2$.
	By the definition of $h$,
	\begin{equation*}
		L\left(\frac{h}{2}\right)^\beta
		=
		\frac{\Lmax}{4}.
	\end{equation*}
	Hence the second term is also $\Lmax/2$, and
	part~(i) follows.

	\medskip
	\noindent
	\emph{Proof of (ii).}
	During Phase I, the algorithm pulls inference-grid points. For any
	$x\in[0,1]^d$, the H\"older condition implies
	\begin{equation*}
		f^\star-f(x)\le L.
	\end{equation*}
	Hence the Phase I regret is at most $L\,Mn_0$. Phase II regret is bounded
	by Lemma~\ref{lem:np-grid-ucb}. This gives
	\eqref{eq:holder-ub-regret-first}. The more explicit bound
	\eqref{eq:holder-ub-regret} follows from
	\eqref{eq:holder-ub-budget} and \eqref{eq:np-Rctrl}.

	\medskip
	\noindent
	\emph{Proof of (iii).}
	Under condition \eqref{eq:holder-ub-Lmax-cond},
	\begin{equation*}
		\cR_{\rm ctrl}(T)
		\le
		C_{\beta,L,d}z^2\sigma^2
		\Lmax^{-\frac{2\beta+d}{\beta}}.
	\end{equation*}
	Combining this with \eqref{eq:holder-ub-regret-first} and
	\eqref{eq:holder-ub-budget} gives, uniformly over
	$f\in\cH(\beta,L)$,
	\begin{equation}
		\cR_f(\cA)
		\le
		2C_{\beta,L,d}z^2\sigma^2
		\Lmax^{-\frac{2\beta+d}{\beta}}.
		\label{eq:holder-regret-dominated}
	\end{equation}
	Raising both sides to the power
	$\rho=\beta/(2\beta+d)$, we obtain
	\begin{equation}
		\cR_f(\cA)^\rho
		\le
		\big(2C_{\beta,L,d}\big)^\rho
		z^{2\rho}\sigma^{2\rho}
		\Lmax^{-1}.
		\label{eq:holder-regret-rho}
	\end{equation}
	Multiplying \eqref{eq:holder-regret-rho} by the length bound
	$\sup_{x_0}\Len_f(\CI_\alpha(x_0))\le\Lmax$ from part~(i) proves
	\eqref{eq:holder-ub-tradeoff}.
\end{proof}

\section{Finite-Sample Comparison}
\label{sec:simulation}

This appendix illustrates the fixed-direction design of
Section~\ref{subsec:mab-fixed-direction}. Appendix~\ref{app:heterogeneous-example}
compares allocations when the gaps are known, and
Appendix~\ref{app:simulation-unknown-gaps} simulates the implemented
procedure when they are not.

\subsection{Allocation with heterogeneous gaps}
\label{app:heterogeneous-example}

Consider three arms with two suboptimal gaps
$(\Delta_1,\Delta_2)=(1/100,1/4)$ and target
$(\mu_{j_1}-\mu_{j_2})/\sqrt2$. To isolate the effect of allocation,
compare two deterministic designs at the same exploration regret, treating
the gaps and the optimal arm as known for the comparison. An allocation
proportional to $\Delta_k^{-2}$, reflecting the gap dependence of UCB
sampling, takes $(1875,3)$ observations from $(j_1,j_2)$ and incurs
regret $19.5$. The contrast-specific allocation proportional to
$|\xi_{j_k}|/\sqrt{\Delta_k}$ takes $(325,65)$ observations and incurs
the same regret. For either allocation, the Gaussian interval has length
$2z_{1-\alpha/2}\sigma\sqrt{(1/n_{j_1}+1/n_{j_2})/2}$. The ratio of
the lengths is
\[
	\frac{\Len(\CI_{\text{gap-only}})}{\Len(\CI_{\text{contrast}})}
	=\left(\frac{1/1875+1/3}{1/325+1/65}\right)^{1/2}
	\approx 4.25 .
\]
Both designs fit in any horizon $T\ge1878$, with unused rounds assigned
to the optimal arm. The gap-only design spends almost all its regret on
the near-optimal arm and leaves the other mean poorly estimated, although
both means enter the contrast with equal weight. The comparison is between
allocations, not a finite-sample claim about the realized counts of UCB.

\subsection{Simulation with unknown gaps}
\label{app:simulation-unknown-gaps}

A gap-weighted allocation is useful only if its savings exceed the regret spent learning the gaps. The comparison in Appendix~\ref{app:heterogeneous-example} holds the gaps fixed and known to isolate the effect of weighting. This simulation tests the implemented procedure when the gaps are unknown, including a setting in which the pilot cannot certify the better arm within the available rounds.

We simulate three Gaussian arms with $\sigma=0.1$, horizon $T=50{,}000$,
and fixed target $(\mu_2-\mu_3)/\sqrt 2$. The separated and near-tie
settings use means $(0.75,0.68,0.25)$ and $(0.75,0.735,0.25)$, respectively.
For each setting we use $1{,}000$ independent replications, sharing
the arm-specific reward streams across procedures within a replication.
All intervals are constructed at nominal $95\%$ confidence.
We compare the following procedures:
\begin{itemize}
	\item \emph{Contrast-weighted:}
	Algorithm~\ref{alg:resolved-gap-weighted-ci-stopping}, with UCB in
	Phase~III. If the pilot (Phase~I) does not certify the gaps within the horizon,
	the algorithm reports the trivial interval $[-\|\xi\|_1,\|\xi\|_1]$.
	\item \emph{Balanced:} Take $\lceil4z_{1-\alpha/2}^2\sigma^2/\Lmax^2\rceil$
	fresh pulls of each arm in the contrast, and one initial pull of the
	other arm. Form a Wald interval using the fixed contrast sample and
	use the same UCB rule for the remaining rounds.
	\item \emph{UCB with Wald inference:} After one pull of each arm, use
	the same UCB rule throughout and form the Wald interval from all
	arm-specific sample means, with final pull counts in the variance
	formula. This is a low-regret reference motivated by the asymptotic
	UCB inference of \citet{khamaru2024inference}; we do not assert
	finite-sample uniform coverage for this reference.
\end{itemize}

\begin{table}[htbp]
	\centering
	\small
	\setlength{\tabcolsep}{5pt}
	\begin{tabular}{@{}llrrrrr@{}}
		\toprule
		Setting & Procedure & Target & Mean regret & Mean length & Coverage & Trivial \\
		\midrule
		Separated & Contrast-weighted & $0.0035$ & $6467.68$ & $0.00350$ & $94.5\%$ & $0\%$ \\
		          & Balanced          & $0.0035$ & $7150.08$ & $0.00350$ & $94.5\%$ & --- \\
		          & Contrast-weighted & $0.0060$ & $2560.93$ & $0.00600$ & $94.4\%$ & $0\%$ \\
		          & Balanced          & $0.0060$ & $2433.33$ & $0.00600$ & $95.1\%$ & --- \\
		          & UCB with Wald     & ---      & $6.84$    & $0.19224$ & $93.6\%$ & --- \\
		\addlinespace
		Near tie  & Contrast-weighted & $0.0035$ & $441.01$  & $2.82843$ & $100\%$  & $100\%$ \\
		          & Balanced          & $0.0035$ & $6460.16$ & $0.00350$ & $95.2\%$ & --- \\
		          & Contrast-weighted & $0.0060$ & $441.01$  & $2.82843$ & $100\%$  & $100\%$ \\
		          & Balanced          & $0.0060$ & $2198.53$ & $0.00600$ & $96.3\%$ & --- \\
		          & UCB with Wald     & ---      & $21.20$   & $0.18935$ & $95.0\%$ & --- \\
		\bottomrule
	\end{tabular}
	\caption{Three-arm Gaussian simulation. Regret is
		computed from the arm gaps and realized pull counts and then
		averaged over $1{,}000$ replications. Empirical coverage near $95\%$
		has a Monte Carlo standard error of about $0.7$ percentage points.
		Trivial is the percentage of runs in which
		Algorithm~\ref{alg:resolved-gap-weighted-ci-stopping} reported the
		trivial interval. UCB is not tuned to a target length.}
	\label{tab:ci-regret-simulation}
\end{table}

In Table~\ref{tab:ci-regret-simulation}, Algorithm~\ref{alg:resolved-gap-weighted-ci-stopping}
certifies the gaps in every run of the separated setting. Weighting then
reduces regret by $9.5\%$ at the shorter target, with the same length as
balanced exploration. At the longer target, the cost of certification
offsets the allocation advantage, and regret is about $5.2\%$ higher than
for balanced exploration. In the near-tie setting, the two leading arms
differ by $0.015$, and the pilot cannot certify the gaps within the horizon:
the gap-estimation term $2\sum_kn_k^\circ\approx4.9\times10^5$ in \eqref{eq:horizon-condition-fixed-direction} alone exceeds $T$ about tenfold,
and the algorithm reports the trivial interval in every run. Its regret is
small because the pilot samples mostly the two near-optimal arms, but it
does not meet either length target. Balanced exploration does not use the
gaps and attains both targets. The UCB reference incurs much less regret
but gives much longer intervals in both settings. Thus the weighted design
saves regret only when the gaps can be certified at a cost below the
allocation gain.

\putbib
\end{bibunit}
\end{document}